\PassOptionsToPackage{table}{xcolor}
\documentclass{article}
\usepackage{iclr2027_conference,times}

\usepackage{hyperref}
\usepackage{url}
\hypersetup{hidelinks}

\usepackage{enumitem}

\usepackage{fontawesome5}
\usepackage{tikz}
\usepackage{diagbox}
\usepackage{float}
\usepackage{placeins}
\usepackage{needspace}
\usepackage{fvextra}
\usepackage{newunicodechar}
\usepackage{pifont}
\definecolor{InputYes}{HTML}{16734B}
\definecolor{InputNo}{HTML}{B1393C}
\newunicodechar{✓}{\textcolor{InputYes}{\ding{51}}}
\newunicodechar{✗}{\textcolor{InputNo}{\ding{55}}}

\newunicodechar{₂}{\textsubscript{2}}
\newunicodechar{₄}{\textsubscript{4}}

\DefineVerbatimEnvironment{PromptFigureBox}{Verbatim}{fontsize=\scriptsize,
  breaklines=true,
  frame=single,
  framesep=1.5mm}
\DefineVerbatimEnvironment{PromptFigureBoxSmall}{Verbatim}{fontsize=\tiny,
  baselinestretch=0.78,
  breaklines=true,
  frame=single,
  framesep=0.8mm}

\newcommand{\benzeneVerticalOffset}{-0.08em}
\newsavebox{\benzeneCapitalBox}
\newsavebox{\benzeneRingBox}
\DeclareRobustCommand{\benzeneO}{\begingroup
  \sbox{\benzeneCapitalBox}{B}\sbox{\benzeneRingBox}{\resizebox*{!}{\dimexpr1.3\ht\benzeneCapitalBox+1.3\dp\benzeneCapitalBox\relax}{\tikz[baseline=(current bounding box.south),x=1em,y=1em,line width=0.038em,line join=round]{\draw (0.32,0.68) -- (0.6144,0.51) -- (0.6144,0.17)
      -- (0.32,0) -- (0.0256,0.17) -- (0.0256,0.51) -- cycle;
    \draw (0.1106,0.455) -- (0.1106,0.225);
    \draw (0.3251,0.1011) -- (0.5243,0.2161);
    \draw (0.5243,0.4639) -- (0.3251,0.5789);}}}\raisebox{\dimexpr\dp\benzeneRingBox-\dp\benzeneCapitalBox+\benzeneVerticalOffset\relax}{\usebox{\benzeneRingBox}}\endgroup\kern0.03em}

\newcommand{\erroritem}{\par\noindent\textbullet\enspace}

\title{\texorpdfstring{\benzeneO}{O}rganicBench: Can Large Language Models Reason Like Chemists?}

\author{Jiachen Shen$^{1,*}$ \quad Borong Zhang$^{1,2,*,\dagger}$ \quad
  Jiahao Li$^{1}$ \quad Yaodong Yang$^{1,\dagger}$ \\[3pt]
  $^{1}$Institute for Artificial Intelligence, Peking University \quad
  $^{2}$Zhongguancun Academy \\[1pt]
  \small $^{*}$Equal contribution \qquad $^{\dagger}$Corresponding author
}

\iclrfinalcopy
\begin{document}
\fancyfoot{}

\maketitle

\vspace{-19pt}
\noindent\makebox[\linewidth][c]{\small\color[HTML]{3869A0}\href{https://github.com/PKU-Alignment/OrganicBench}{\textcolor[HTML]{24292F}{\faGithub}\enspace GitHub Repository}\hspace{1.6em}\href{https://propellanesjc.github.io/OrganicBench/}{\textcolor[HTML]{245F5C}{\faGlobe}\enspace Project Homepage}\hspace{1.6em}\href{https://huggingface.co/OrganicBench}{\raisebox{-0.22em}{\includegraphics[height=1.16em]{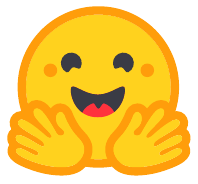}}\enspace Hugging Face Dataset}}\par

\begin{figure}[h]
\centering
\includegraphics[width=\linewidth]{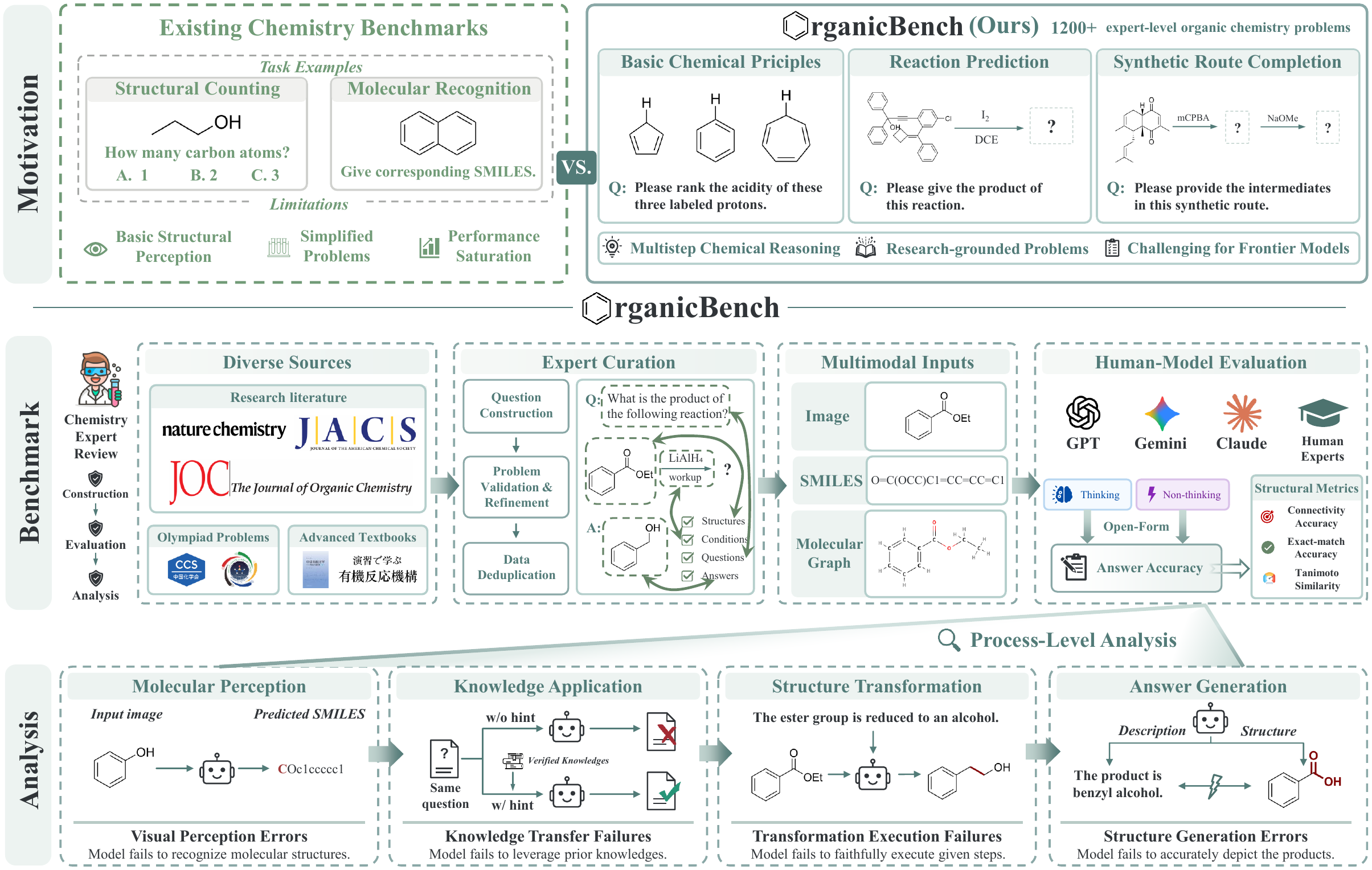}
\caption{\textbf{Overview of OrganicBench.} Motivation, benchmark construction, and process-level analyses.}
\label{fig:overview}
\end{figure}

\begin{abstract}
Large language models have surpassed human experts in coding and mathematical theorem proving. However, they still struggle to tackle natural science problems in the real world, thereby limiting their potential for autonomous scientific discovery. We find that organic chemistry is a rich and challenging testbed grounded in real-world chemistry for evaluating AI chemists. To this end, we introduce OrganicBench, a multimodal benchmark comprising over 1,200 challenging organic chemistry problems grounded in published research literature. Given problem descriptions in images, SMILES strings, or molecular graphs, models are tasked with predicting reaction products, inferring key intermediates, and reasoning about reaction mechanisms. These tasks require models to understand realistic reaction conditions, apply correct knowledge, and perform complex reasoning in multistep synthetic routes, going beyond factual question answering based on memorization. Our evaluation demonstrates that frontier proprietary and open-source models fail to achieve competitive performance on these problems, and they exhibit consistent failure modes. Process-level analyses further reveal failures across multiple stages of problem-solving, exposing the gap between broad chemical knowledge and reliable complex reasoning. Overall, OrganicBench serves as an expert-level benchmark for measuring progress toward capable AI chemists.
\end{abstract}

\section{Introduction}

Large language models have surpassed human experts on specialized tasks such as theorem proving~\citep{hubert2026olympiad}, code generation~\citep{openai2025competitive}, and workflow execution~\citep{hume2026evaluations}, and have begun to exhibit capabilities for autonomous research~\citep{boiko2023autonomous}. In the natural sciences, LLMs have mastered extensive factual knowledge~\citep{mirza2025framework,huang2026chemeval}. However, current models still struggle to achieve automated scientific discovery in these fundamental disciplines. Achieving this requires models to synthesize knowledge and reason logically under the guidance of scientific intuition. We find that organic chemistry is a particularly suitable domain for studying this capability, as broad domain knowledge and deep reasoning are closely intertwined in this field. Advanced organic chemistry problems require reasoning from basic principles about complex reactions, including reactive sites, plausible mechanisms, and synthetic transformations~\citep{clayden2012organic}. Moreover, decades of organic chemistry research have produced a large collection of experimentally validated reactions and synthetic routes~\citep{schwaller2019molecular,li2026rxnbench}, providing abundant realistic and verifiable problems for evaluation. These characteristics make organic chemistry a natural testbed for assessing expert-level scientific reasoning grounded in domain knowledge, the fundamental capability for scientific research, and thereby for evaluating the potential of LLMs to become genuine AI chemists.

Existing LLM benchmarks for chemistry, such as ChemBench~\citep{mirza2025framework}, ChemEval~\citep{huang2026chemeval}, and ChemIQ~\citep{runcie2026assessing}, primarily evaluate models' understanding of chemical knowledge and their basic structural operations (\textit{e.g.,} atom counting and structure drawing). However, they exhibit several limitations: \textbf{(1) Emphasis on shallow perception over deep reasoning.} Many tasks rely heavily on molecular recognition, structural counting, and property prediction~\citep{guo2023can,runcie2026assessing}. While useful for testing basic visual and structural understanding, they are insufficient for assessing expert-level scientific deduction. \textbf{(2) Disconnect from authentic research complexity.} Derived largely from conventional datasets or classical named reactions, and frequently formulated as multiple-choice or fill-in-the-blank questions, these benchmarks fail to mirror the complexity of real-world scientific discovery. \textbf{(3) Performance saturation.} State-of-the-art models already achieve high scores across many of these task categories, making current benchmarks increasingly inadequate for evaluating the frontier LLMs.

To address these limitations, we introduce \textbf{OrganicBench}, an expert-level benchmark of over 1,200 problems manually curated from frontier research, Olympiads, and advanced textbooks, as shown in Figure~\ref{fig:overview}. Provided across three modalities (\textit{i.e.,} images, SMILES~\citep{weininger1988smiles}, and molecular graphs), tasks such as reaction prediction and synthetic route completion demand expert-level contextual reasoning rather than shallow recognition. Evaluations reveal significant capability gaps: even the strongest setting, Gemini 3.1 Pro Preview with SMILES input, achieves only 43.72\% accuracy, while chemistry-specialized LLMs largely fail. Through expert-guided error analysis, we identify two prevalent failure modes: \textbf{(i)} the inability to recognize correct reaction patterns from substrates and conditions, and \textbf{(ii)} the introduction of structural errors unrelated to the actual reaction site. Further experiments disentangling the underlying reasoning process expose distinct weaknesses in molecular interpretation, knowledge application, and structure generation, highlighting the critical capabilities that need to be improved for LLMs to progress toward AI chemists.

Our main contributions are summarized as follows:
\begin{itemize}[left=0.0cm]
\item \textbf{A Benchmark for Open-ended Chemical Reasoning.} OrganicBench is an LLM benchmark containing more than 1,200 problems grounded in real chemical reactions, including over 1,000 open-ended questions and more than 450 reaction problems derived from frontier chemistry literature such as \textit{Nature Chemistry} and \textit{JACS}. Each problem is provided in three input modalities: images, SMILES strings, and molecular graphs.
\item \textbf{Fine-grained Evaluation of Frontier LLMs.} We conduct comprehensive evaluations of frontier and chemistry-specialized LLMs. For representative models, we further perform analytical experiments that systematically reveal the gaps between them and expert-level chemical intelligence.
\item \textbf{Analysis of Scientific Intelligence of Advanced Models.} Through comprehensive benchmarking and analytical studies, we find that current models struggle with complex chemical reasoning, and that this shortcoming stems from capability deficiencies at multiple stages of the reasoning process. These findings identify key directions for advancing LLMs toward capable AI chemists.
\end{itemize}

\section{Related Work}

 \textbf{LLMs for Chemistry.} General LLMs have been adapted for chemistry, progressing from factual knowledge to complex reasoning. Models like ChemLLM~\citep{zhang2024chemllm}, ChemDFM~\citep{zhao2025developing}, and LlaSMol~\citep{yu2024llasmol} enhance domain knowledge via instruction tuning, while ChemDFM-X~\citep{zhao2024chemdfm} and ChemMLLM~\citep{tan2026developing} integrate visual representations to bridge text and molecular structures. To tackle complex problem-solving, ChemDFM-R~\citep{zhao2025chemdfm} and Chem-R~\citep{wang2026chem} leverage expert reasoning trajectories and domain adaptation. However, existing models still lack generalizable chemical understanding. OrganicBench is designed to systematically characterize this limitation.

\textbf{LLM-based Chemistry Agents and AI Chemists.} LLM agents augment models with tools and planning for chemical research. ChemCrow~\citep{m2024augmenting} introduced basic tool-use, while Coscientist~\citep{boiko2023autonomous}, LLM-RDF~\citep{ruan2024automatic}, and ChemAgents~\citep{song2025multiagent} enabled autonomous, feedback-driven research loops via multi-agent coordination. For real-world deployment, systems like ACRA~\citep{pagel2026verification}, RoboChemist~\citep{zhang2025robochemist}, and ChemVLMate~\citep{song2026chemvlmate} integrate multimodal feedback to execute physical experiments. Despite these workflow and automation advances, critical research decisions ranging from hypothesis generation to plan adaptation still rely on the underlying LLM's chemical reasoning capability. A robust pipeline is insufficient without deep domain understanding. OrganicBench specifically evaluates this foundational capability required for more capable AI chemists.

\textbf{Benchmarks for LLMs in Chemistry.} Reliable benchmarks are essential for guiding progress in LLM capabilities. General suites like ChemLLMBench~\citep{guo2023can}, ChemBench~\citep{mirza2025framework}, and ChemEval~\citep{huang2026chemeval} evaluate broad factual knowledge, while targeted datasets (\textit{e.g.,} ChemIQ~\citep{runcie2026assessing}, ChemCoTBench~\citep{hao2026beyond}, QCBench~\citep{xie2025qcbench}, ChemReason-Bench~\citep{zhang2026chemreason}) assess specific structural, editing, or numerical skills. However, they largely focus on basic perception, isolated operations, or simplified questions (\textit{e.g.,} structural recognition, numerical counting, or multiple-choice selection) rather than the exact structural deduction required of an AI chemist. Recent benchmarks such as SUPERChem~\citep{zhao2025superchem}, RxnBench~\citep{li2026rxnbench}, and FukuyamaBench~\citep{dang2026learning} extend evaluation toward complex reasoning and literature comprehension, yet remain confined to simplified task settings, direct information extraction, and single-step reaction deduction. OrganicBench fills this gap with a multimodal, open-ended benchmark curated from real-world multistep reaction routes, requiring exact molecular structure generation while providing fine-grained process-level failure analysis. Figure~\ref{fig:benchmark-comparison} in Appendix~\ref{app:benchmark-comparison} compares task formulations across benchmarks.

\section{OrganicBench}

OrganicBench includes three task types (Appendix~\ref{app:task-definitions}): \textbf{Basic Chemical Principles}, \textbf{Reaction Prediction}, and \textbf{Synthetic Route Completion}. Each problem is also presented in three modalities: molecular structure images, SMILES, and molecular graphs.

\subsection{Task Description}
\label{sec:task-description}

\textbf{Basic Chemical Principles (Basic Principles).} Models are required to compare molecular properties or identify plausible reaction mechanisms by applying chemical principles, including electronic and steric effects.

\textbf{Reaction Prediction.} Models are required to infer missing reactants, products, or intermediates from the available reaction context by reasoning accurately about how molecular structures transform throughout the reaction.

\textbf{Synthetic Route Completion (Route Completion).} Models are required to recover missing structures in partially specified synthetic routes through forward and retrosynthetic reasoning, while maintaining consistency across successive steps.

\begin{figure}[t]
\begin{center}
\includegraphics[width=\linewidth]{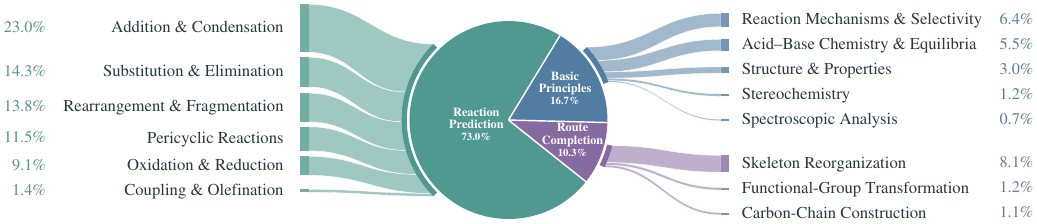}
\end{center}
\caption{\textbf{Task distribution in OrganicBench.} Proportions of task categories and subtypes.}
\label{fig:question_type}
\end{figure}

\definecolor{TableOneRule}{RGB}{190,198,205}
\definecolor{TableOneStrong}{RGB}{77,91,105}
\definecolor{IconGray}{gray}{0.45}
\newcommand{\IcoImg}{\textcolor{IconGray}{\faImage}}
\newcommand{\IcoSMI}{\textcolor{IconGray}{\faCode}}
\newcommand{\IcoGra}{\textcolor{IconGray}{\faProjectDiagram}}

\subsection{Benchmark Construction}

OrganicBench is constructed from existing problems and research literature through systematic collection, annotation, question construction, and quality control.

\subsubsection{Data Collection and Filtering.}
To cover tasks ranging from basic chemical principles to complex synthetic reasoning, OrganicBench draws on both existing problems and research literature. Existing problems are collected from the \textit{Chinese Chemistry Olympiad}, practice problems of comparable difficulty, and \textit{advanced organic chemistry textbooks}. We further collect 200 papers on reaction methodology and total synthesis from journals including \textit{Nature Chemistry} and \textit{JACS}. We apply three filters (Appendix~\ref{app:data-collection}): (1) molecular structures and reaction relationships can be represented unambiguously; (2) sufficient information is provided to construct a well-defined question; and (3) the problem or reaction is chemically valid or supported by a verifiable source.

\subsubsection{Material Annotation and Question Construction.}
To standardize materials from different sources, we process existing problems and research papers with human expert annotation. For existing problems, we annotate the problem information and corresponding answers. For research papers, we annotate the reported reactions and synthetic routes suitable for question construction. The annotated text and molecular structures are then extracted into structured records. Based on these records, we construct questions according to the task definitions in Section~\ref{sec:task-description}, reformulating existing problems when necessary while preserving the information required for solving them. Additional information is included when necessary to make the problem well defined. Appendix~\ref{app:material-annotation} details question construction, and Appendix~\ref{app:annotation-process} shows the annotation interfaces.

\subsubsection{Quality Control.}
To ensure question and ground-truth correctness, all annotated problems underwent two rounds of expert review (Appendix~\ref{app:chemical-validation}). First, each problem was checked against its source for structural and chemical correctness and clarity. Second, Gemini 3.1 Pro Preview was used to solve the curated questions, and experts reviewed discrepancies against the original sources and chemical principles, adding valid alternative answers and revising problematic questions when necessary. Across the benchmark, 106 problems explicitly encode multiple chemically valid outcomes or structural representations, expanding into 212 complete acceptable answer sets. Structure-parsing and consistency checks were further applied to ensure valid and aligned textual and structural records.

\subsubsection{Data Deduplication and Statistics.}
After quality control, potential duplicates were identified by matching molecular structures and manually checking the corresponding questions and answers. Problems assessing the same chemical content were removed. The resulting OrganicBench contains 1,204 problems, with 38\% from research papers, 33\% from chemistry competitions, and 29\% from textbooks. By task type, as shown in Figure~\ref{fig:question_type}, the benchmark includes 17\% problems on basic principles, 73\% on reaction prediction, and 10\% on synthetic route completion (Table~\ref{tab:dataset-statistics}).

\begin{table*}[t]
\centering

\setlength{\abovecaptionskip}{3pt}
\setlength{\belowcaptionskip}{3pt}

\caption{Mean accuracy (\%) by task and input modality. Higher is better. Inputs: \textcolor{IconGray}{\faImage}~Image,
\textcolor{IconGray}{\faCode}~SMILES, and
\textcolor{IconGray}{\faProjectDiagram}~Molecular Graph.}
\label{tab:main_results}

\small
\linespread{0.95}\selectfont
\setlength{\tabcolsep}{2pt}
\setlength{\arrayrulewidth}{0.3pt}
\setlength{\extrarowheight}{0pt}
\renewcommand{\arraystretch}{1.20}

\arrayrulecolor{TableOneRule}
\begin{tabularx}{\textwidth}{@{}
>{\centering\arraybackslash}m{0.22\textwidth}|
*{3}{>{\centering\arraybackslash}X}|
*{3}{>{\centering\arraybackslash}X}|
*{3}{>{\centering\arraybackslash}X}|
*{3}{>{\centering\arraybackslash}X}@{}}

\arrayrulecolor{TableOneStrong}
\specialrule{0.8pt}{0pt}{0pt}
\arrayrulecolor{TableOneRule}

\multirow{2}{=}{\centering\bfseries Model}
& \multicolumn{3}{c|}{\textbf{Basic Principles}}
& \multicolumn{3}{c|}{\textbf{Reaction Prediction}}
& \multicolumn{3}{c|}{\textbf{Route Completion}}
& \multicolumn{3}{c@{}}{\textbf{Overall}} \\
\cline{2-13}
& \IcoImg & \IcoSMI & \IcoGra
& \IcoImg & \IcoSMI & \IcoGra
& \IcoImg & \IcoSMI & \IcoGra
& \IcoImg & \IcoSMI & \IcoGra \\

\arrayrulecolor{TableOneStrong}
\specialrule{0.5pt}{0pt}{0pt}
\arrayrulecolor{TableOneRule}
\multicolumn{13}{@{}c@{}}{\bfseries\itshape Proprietary Models} \\
\arrayrulecolor{TableOneStrong}
\specialrule{0.5pt}{0pt}{0pt}
\arrayrulecolor{TableOneRule}

Claude Opus 5
& 70.65 & \textbf{73.96} & 71.14
& 33.45 & 36.71 & 33.56
& \textbf{32.80} & \textbf{38.98} & \textbf{34.14}
& 39.59 & 43.16 & 39.89 \\
\specialrule{0.3pt}{0pt}{0pt}

Gemini 3.1 Pro Preview
& \textbf{72.47} & 73.80 & \textbf{74.96}
& \textbf{35.38} & \textbf{38.60} & \textbf{34.58}
& 25.00 & 31.18 & 23.39
& \textbf{40.50} & \textbf{43.72} & \textbf{40.17} \\
\specialrule{0.3pt}{0pt}{0pt}

GPT-5.6 Sol
& 71.14 & 67.33 & 71.64
& 29.73 & 30.83 & 31.97
& 27.69 & 32.53 & 29.30
& 36.43 & 37.10 & 38.32 \\
\specialrule{0.3pt}{0pt}{0pt}

Qwen3.8-Max
& 70.32 & \textemdash & \textemdash
& 25.07 & \textemdash & \textemdash
& 17.74 & \textemdash & \textemdash
& 31.87 & \textemdash & \textemdash \\

\arrayrulecolor{TableOneStrong}
\specialrule{0.5pt}{0pt}{0pt}
\arrayrulecolor{TableOneRule}
\multicolumn{13}{@{}c@{}}{\bfseries\itshape Open-Source Models} \\
\arrayrulecolor{TableOneStrong}
\specialrule{0.5pt}{0pt}{0pt}
\arrayrulecolor{TableOneRule}

Qwen3.8-27B
& 58.71 & 62.19 & 63.68
& 10.69 & 16.61 & 16.08
& 6.99 & 15.59 & 10.75
& 18.33 & 24.11 & 23.48 \\
\multicolumn{1}{r|}{\itshape -w/o thinking}
& 40.13 & 37.48 & 37.81
& 2.16 & 1.06 & 0.68
& 0.00 & 0.00 & 0.00
& 8.28 & 7.03 & 6.81 \\
\specialrule{0.3pt}{0pt}{0pt}

Qwen3.8-Flash-Next
& 65.67 & 66.50 & 66.50
& 18.28 & 22.18 & 21.58
& 12.63 & 23.66 & 19.62
& 25.61 & 29.73 & 28.88 \\
\multicolumn{1}{r|}{\itshape -w/o thinking}
& 43.78 & 43.28 & 44.78
& 4.44 & 4.51 & 1.33
& 0.00 & 0.81 & 0.00
& 10.55 & 10.60 & 8.44 \\
\specialrule{0.3pt}{0pt}{0pt}

Qwen3.5-27B
& 60.36 & 60.03 & 62.19
& 11.07 & 10.31 & 9.40
& 5.91 & 6.99 & 4.30
& 18.77 & 18.27 & 17.69 \\
\multicolumn{1}{r|}{\itshape -w/o thinking}
& 41.63 & 41.79 & 36.82
& 1.59 & 1.14 & 0.46
& 0.27 & 0.81 & 0.00
& 8.14 & 7.89 & 6.48 \\
\specialrule{0.3pt}{0pt}{0pt}

Qwen3.5-122B-A10B
& 55.39 & 60.03 & 59.37
& 13.39 & 12.06 & 10.28
& 8.87 & 6.18 & 4.30
& 19.93 & 19.46 & 17.86 \\
\multicolumn{1}{r|}{\itshape -w/o thinking}
& 43.78 & 45.11 & 43.78
& 2.81 & 2.43 & 0.23
& 0.27 & 0.00 & 0.00
& 9.39 & 9.30 & 7.48 \\
\specialrule{0.3pt}{0pt}{0pt}

Gemma 4 31B IT
& 57.55 & 55.06 & 55.06
& 8.23 & 8.61 & 7.05
& 2.42 & 2.15 & 0.81
& 15.86 & 15.70 & 14.42 \\
\multicolumn{1}{r|}{\itshape -w/o thinking}
& 43.28 & 42.45 & 32.17
& 1.93 & 1.44 & 0.53
& 0.00 & 0.00 & 0.00
& 8.64 & 8.14 & 5.76 \\

\specialrule{0.3pt}{0pt}{0pt}
Kimi-K3.1-Pro
& \textbf{71.14} & 69.65 & \textbf{70.48}
& \textbf{30.60} & \textbf{31.51} & \textbf{28.97}
& \textbf{25.00} & 31.99 & \textbf{25.00}
& \textbf{36.79} & \textbf{37.93} & \textbf{35.49} \\

\specialrule{0.3pt}{0pt}{0pt}
DeepSeek-V4.1-Flash
& \textemdash & \textbf{71.14} & 61.69
& \textemdash & 28.59 & 16.53
& \textemdash & \textbf{33.87} & 20.70
& \textemdash & 36.24 & 24.50 \\
\specialrule{0.3pt}{0pt}{0pt}
DeepSeek-V4-Pro
& \textemdash & 64.18 & 64.51
& \textemdash & 26.17 & 24.88
& \textemdash & 25.27 & 18.28
& \textemdash & 32.42 & 30.81 \\

\specialrule{0.3pt}{0pt}{0pt}
GLM-5.3
& \textemdash & 64.34 & \textemdash
& \textemdash & 23.78 & \textemdash
& \textemdash & 19.09 & \textemdash
& \textemdash & 30.07 & \textemdash \\

\arrayrulecolor{TableOneStrong}
\specialrule{0.5pt}{0pt}{0pt}
\arrayrulecolor{TableOneRule}
\multicolumn{13}{@{}c@{}}{\bfseries\itshape Chemistry-Specialized Models} \\
\arrayrulecolor{TableOneStrong}
\specialrule{0.5pt}{0pt}{0pt}
\arrayrulecolor{TableOneRule}

ChemDFM-v2.0-14B
& \textemdash & 21.06 & \textbf{25.21}
& \textemdash & 1.06 & \textbf{0.04}
& \textemdash & 0.00 & 0.00
& \textemdash & \textbf{4.29} & \textbf{4.24} \\
\specialrule{0.3pt}{0pt}{0pt}

ChemDFM-R-14B
& \textemdash & 19.73 & 23.22
& \textemdash & 0.34 & 0.00
& \textemdash & 0.00 & 0.00
& \textemdash & 3.54 & 3.88 \\
\specialrule{0.3pt}{0pt}{0pt}

Chem-R-8B
& \textemdash & 11.11 & 8.96
& \textemdash & 0.00 & 0.00
& \textemdash & 0.00 & 0.00
& \textemdash & 1.85 & 1.50 \\

\specialrule{0.3pt}{0pt}{0pt}
ChemSpark
& \textemdash & \textbf{23.22} & \textemdash
& \textemdash & 0.15 & \textemdash
& \textemdash & 0.00 & \textemdash
& \textemdash & 3.99 & \textemdash \\

\specialrule{0.3pt}{0pt}{0pt}
ether0
& \textemdash & 0.66 & \textemdash
& \textemdash & \textbf{1.25} & \textemdash
& \textemdash & 0.00 & \textemdash
& \textemdash & 1.02 & \textemdash \\

\arrayrulecolor{TableOneStrong}
\specialrule{0.8pt}{0pt}{0pt}
\end{tabularx}
\arrayrulecolor{black}
\end{table*}

\subsection{Input Modalities}
\label{sec:input-modalities}

To decouple reasoning from modality biases, OrganicBench presents each problem in three modalities: images, SMILES, and molecular graphs (see Appendix~\ref{app:representations} for details). By altering only the representations while keeping the text identical, it enables controlled cross-modal comparisons.

\textbf{Image.} Compounds and reaction schemes are rendered as conventional images, requiring models to extract structural information directly from standard chemical imagery.

\textbf{SMILES.} Structures are encoded as isomeric SMILES strings within a JSON-formatted reaction layout, bypassing visual perception to evaluate pure text-based chemical reasoning.

\textbf{Molecular Graph.} Molecules are provided as JSON-formatted graphs specifying atomic connectivity, allowing us to assess whether explicit topological representations facilitate reasoning.

In Appendix~\ref{app:model-settings}, we list the input modalities evaluated for each model.

\section{Experimental Setup}

We evaluate a diverse set of frontier and chemistry-specialized LLMs on OrganicBench under a unified evaluation protocol.

\subsection{Models}

\textbf{General-Purpose Models.} We evaluate frontier proprietary models, including Claude Opus 5~\citep{anthropic2026opus5}, Gemini 3.1 Pro Preview~\citep{google2026gemini31pro}, GPT-5.6 Sol~\citep{openai2026gpt56}, Qwen3.8-Max~\citep{qwen2026qwen38}. For open-source models, we systematically investigate diverse architectures and model scales, including DeepSeek-V4-Pro~\citep{xu2026deepseekv4}, DeepSeek-V4.1-Flash-1017~\citep{xu2026deepseekv41flash}, GLM-5.3~\citep{zeng2026glm,zai2026glm53}, Gemma 4 31B IT~\citep{gemmateam2026gemma4}, Kimi-K3.1-Pro~\citep{moonshot2026kimik31pro}, and several Qwen variants ranging from Qwen3.5-27B and Qwen3.5-122B-A10B~\citep{qwen2026qwen35} to Qwen3.8-27B~\citep{qwen2026qwen3827b} and Qwen3.8-Flash-Next~\citep{qwen2026flashnext}. Where supported, models are tested with both reasoning and non-reasoning configurations.

\textbf{Chemistry-Specialized Models and Agents}. To examine the benefits of domain specialization, we evaluate ChemDFM-v2.0-14B~\citep{zhao2025developing}, its reasoning-enhanced variant ChemDFM-R-14B~\citep{zhao2025chemdfm}, Chem-R-8B~\citep{wang2026chem}, ChemSpark~\citep{iflytek2025sparkchemistry}, and ether0~\citep{narayanan2026training}. Furthermore, to assess whether agent frameworks and chemistry tools can assist models in reasoning, we evaluate the ChemCrow~\citep{m2024augmenting} agentic framework across three diverse backbone models: Gemini 3.1 Pro Preview, DeepSeek-V4.1-Flash, and Qwen3.8-27B.

\subsection{Evaluation and Metrics}

\textbf{Evaluation Protocol.} Standalone models are evaluated using the same English problem statements and response instructions without external retrieval or chemistry tools. Models integrated with the ChemCrow framework are evaluated using the official implementation and selected open-source tools, as detailed in Appendix~\ref{app:chemcrow-setup}. The generation budget is up to 100,000 tokens per problem, with model-specific limits specified in Appendix~\ref{app:model-settings}. We evaluate each problem independently and report mean accuracy and run-to-run standard deviations. Appendix~\ref{app:main-prompts} provides the prompts.

\textbf{Metrics.} Our primary metric is problem-level accuracy, where a problem is counted as correct only if all required answers are correct. For molecular structure predictions, we report connectivity accuracy, which ignores stereochemistry, and exact-match accuracy, which requires full agreement with the reference structure. We report Morgan-fingerprint Tanimoto similarity to measure partial structural agreement between predicted and reference molecules, with structure-level results provided in Appendix~\ref{app:structure-evaluation}. To accommodate reactions admitting multiple valid outcomes or equivalent representations (\textit{e.g.,} tautomers, ionic forms, or unspecified stereocenters), our scorer performs molecular standardization and multi-answer matching against the acceptable reference sets. In Appendix~\ref{app:prompts-scoring}, we detail the complete scoring procedure.

\section{Results and Discussion}

We analyze overall accuracy, and conduct error analyses and controlled experiments to uncover how task types and chemical modalities expose critical weaknesses in models' reasoning processes.

\subsection{Overall Performance}
\label{sec:overall-performance}

In Table~\ref{tab:main_results}, we report accuracy by task and input modality. We report run-to-run standard deviations in Appendix~\ref{app:full-results} and accuracy by problem source in Appendix~\ref{app:source-breakdown}.

\textbf{Performance of general-purpose LLMs.} At their best-performing settings, Gemini 3.1 Pro Preview achieves an overall accuracy of 43.72\%, followed by Claude Opus 5 at 43.16\%, GPT-5.6 Sol at 38.32\%, and Kimi-K3.1-Pro at 37.93\%. Within the Qwen family, the best overall accuracies of Qwen3.8-Max and Qwen3.8-27B differ by 7.75\%. Overall, these results show that current LLMs still lack broad and deep chemical understanding, with substantial headroom remaining even for the strongest models.

\begin{table}[!t]
  \centering
  \caption{\textbf{Human--model comparison on a stratified subset.} Accuracy (\%) is grouped by problem source and task category.}
  \label{tab:source-and-human}
  \small
  \setlength{\tabcolsep}{3pt}
  \renewcommand{\arraystretch}{1.1}
  \resizebox{\textwidth}{!}{\begin{tabular}{@{}l ccc ccc c@{}}
      \toprule
      & \multicolumn{3}{c}{\textbf{By Problem Source}}
      & \multicolumn{3}{c}{\textbf{By Task Category}}
      & \\
      \cmidrule(lr){2-4}
      \cmidrule(lr){5-7}
      Subject & Textbook & Competition & Literature
      & \begin{tabular}[c]{@{}c@{}}Basic\\Principles\end{tabular}
      & \begin{tabular}[c]{@{}c@{}}Reaction\\Prediction\end{tabular}
      & \begin{tabular}[c]{@{}c@{}}Route\\Completion\end{tabular}
      & \textbf{Overall} \\
      \midrule
    GPT-5.6 Sol & \cellcolor[HTML]{B2C8DC}\textbf{89.74} & \cellcolor[HTML]{F8FAFD}66.67 & \cellcolor[HTML]{F8FAFD}1.96 & \cellcolor[HTML]{D1E1D9}75.76 & \cellcolor[HTML]{F7FBF8}48.28 & \cellcolor[HTML]{ECF4F0}30.00 & \cellcolor[HTML]{FBF8FD}50.67 \\
    Gemini 3.1 Pro Preview & \cellcolor[HTML]{F8FAFD}79.49 & \cellcolor[HTML]{F8FAFD}66.67 & \cellcolor[HTML]{DFE8F2}11.76 & \cellcolor[HTML]{B3CDC0}\textbf{81.82} & \cellcolor[HTML]{EEF5F1}49.43 & \cellcolor[HTML]{F7FBF8}23.33 & \cellcolor[HTML]{F8F4FB}51.33 \\
    Claude Opus 5 & \cellcolor[HTML]{E7EEF5}82.05 & \cellcolor[HTML]{DCE6F0}70.00 & \cellcolor[HTML]{E4ECF4}9.80 & \cellcolor[HTML]{E1ECE6}72.73 & \cellcolor[HTML]{E5EFE9}50.57 & \cellcolor[HTML]{E1ECE6}36.67 & \cellcolor[HTML]{F2EDF6}52.67 \\
    \textbf{Human Expert} & \cellcolor[HTML]{EFF4F9}80.77 & \cellcolor[HTML]{B2C8DC}\textbf{75.00} & \cellcolor[HTML]{B2C8DC}\textbf{29.41} & \cellcolor[HTML]{F7FBF8}68.18 & \cellcolor[HTML]{B3CDC0}\textbf{56.90} & \cellcolor[HTML]{B3CDC0}\textbf{65.00} & \cellcolor[HTML]{CBBFD7}\textbf{61.00} \\
      \bottomrule
    \end{tabular}}
\end{table}

\textbf{Performance across task types.} Performance drops markedly from Basic Principles to Reaction Prediction and Route Completion. For example, Gemini 3.1 Pro Preview decreases from 72.47\% on Basic Principles to 35.38\% and 25.00\% on the latter two tasks under image input, with other models showing a similar trend. This gap suggests that performance on basic chemical principles does not fully translate to more complex reaction and synthesis tasks.

\textbf{Effect of reasoning mode.}
Across the five open-source models evaluated in both reasoning modes, disabling reasoning reduces mean accuracy from 20.54\% to 8.19\%. The magnitude of this effect varies substantially across tasks: performance decreases by 32.0\% on Basic Principles, 86.3\% on Reaction Prediction, and 98.4\% on Route Completion. This progressively larger degradation suggests that reasoning plays a greater role in tasks involving more complex chemical transformations.

\textbf{Performance of chemistry-specialized models and agents.} Chemistry-specialized models perform considerably worse than general-purpose models, highlighting the challenges of expert-level reaction and synthesis reasoning. The reasoning-enhanced ChemDFM-R-14B does not outperform ChemDFM-v2.0-14B, suggesting that current domain-specific training and reasoning tuning provide limited transfer to these tasks. Across all three evaluated general-purpose backbones, ChemCrow augmentation reduces overall accuracy by up to 8.75\% (Appendix~\ref{app:chemcrow-results}, Table~\ref{tab:chemcrow-results}). Inspection of reasoning traces shows that conventional reaction and retrosynthesis tools frequently return erroneous structures on complex literature reactions, which can mislead subsequent reasoning.

\textbf{Comparison between models and human experts.} We compared three frontier models with two Chinese Chemistry Olympiad National Training Squad experts on a stratified subset of 50 problems (Table~\ref{tab:source-and-human}, Appendix~\ref{app:human-eval}). Across problem sources, experts perform comparably to frontier models on moderately difficult textbook and competition problems, yet they substantially outperform all tested models on literature-based problems, achieving more than double the best model's accuracy. A similar contrast emerges across task categories, where experts trail slightly on Basic Principles yet outperform all tested models on Reaction Prediction and Route Completion, leading by nearly 30 \% on the latter. Together, these disparities underscore human chemists' clear advantage in complex scientific reasoning: although frontier LLMs have mastered broad foundational principles, a substantial gap remains in synthesizing and applying them to deduce multi-step syntheses and unseen reactions.

Since closed-form basic-principle questions primarily reflect knowledge gaps rather than reasoning deficiencies, our subsequent analyses focus on the open-ended reaction prediction and route completion tasks to evaluate reasoning limitations.

\subsection{Error Analysis}
\label{sec:error-analysis}

To characterize model failures on open-ended questions, we conduct
a fine-grained error attribution analysis. We group the errors into
five categories. Appendices~\ref{app:error-definitions} and~\ref{app:attribution}
detail the definitions and attribution procedure, respectively.

\begin{figure}[!t]
  \centering
  \includegraphics[width=0.32\linewidth]{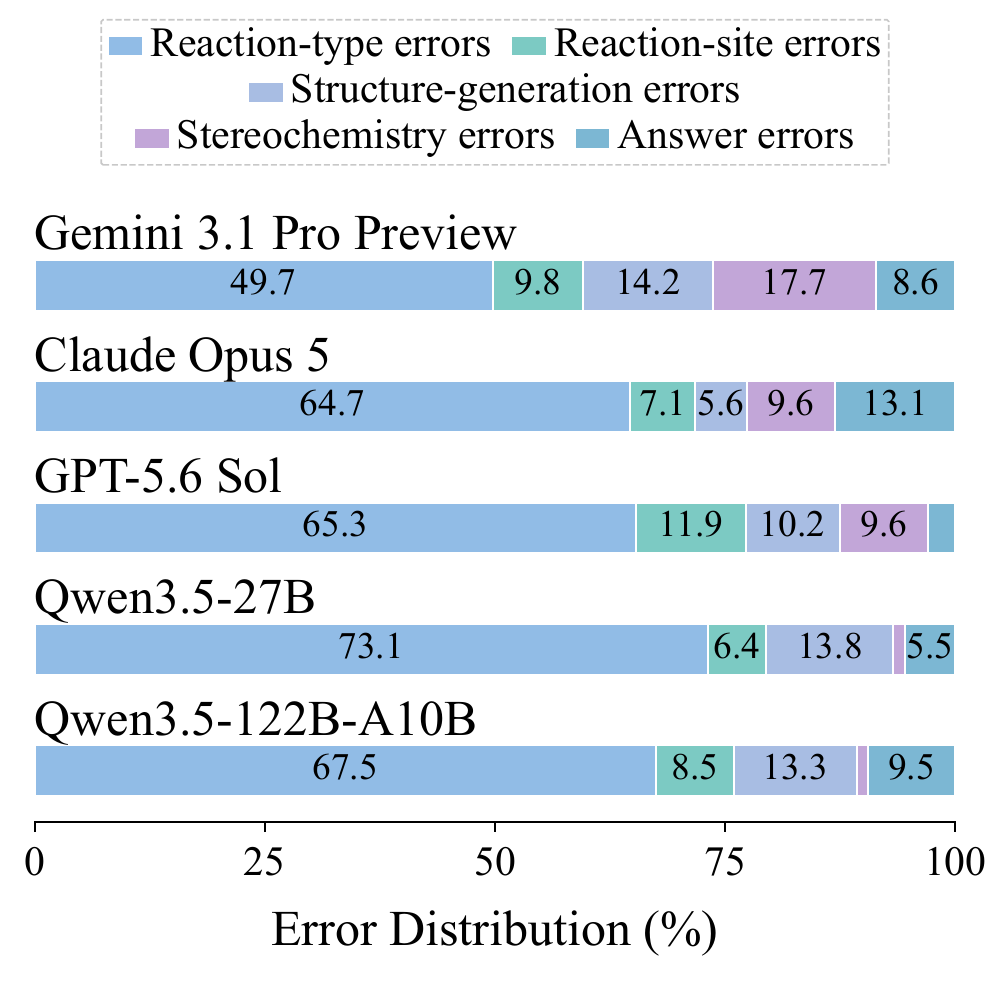}\hfill
  \includegraphics[width=0.32\linewidth]{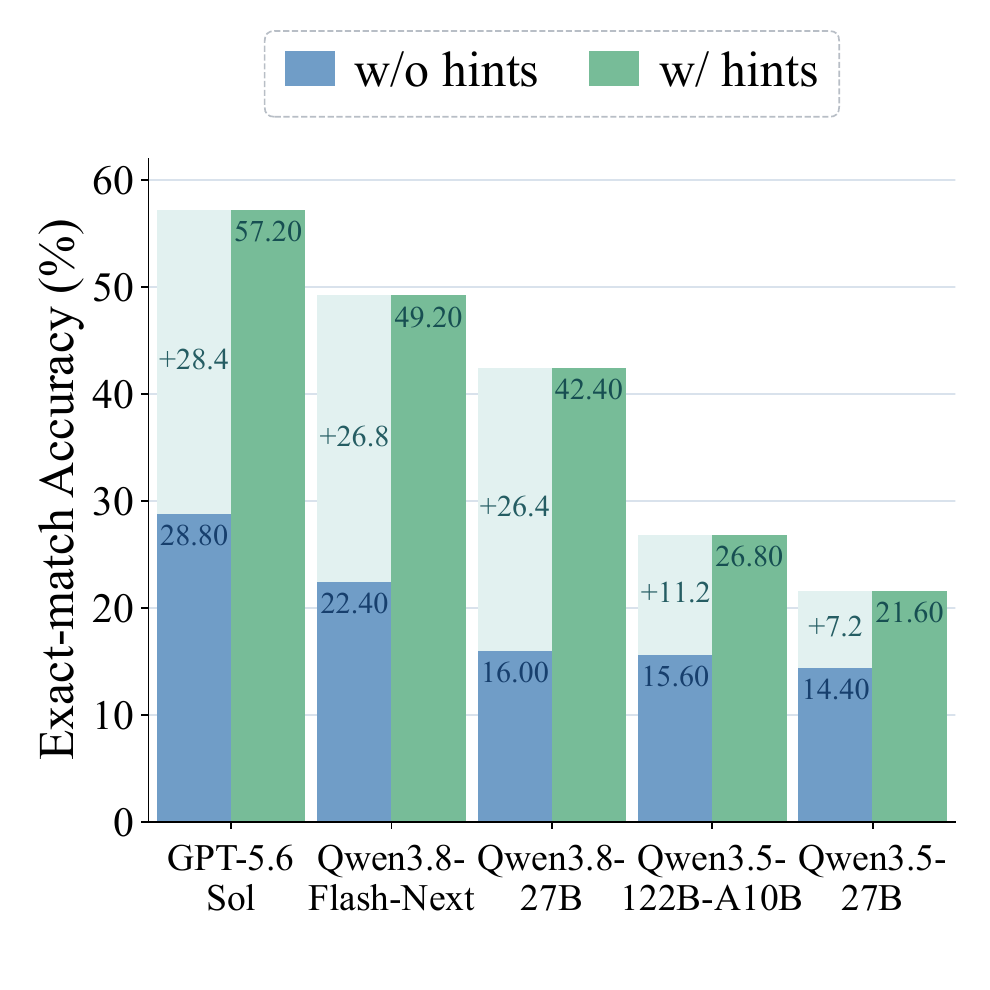}\hfill
  \includegraphics[width=0.32\linewidth]{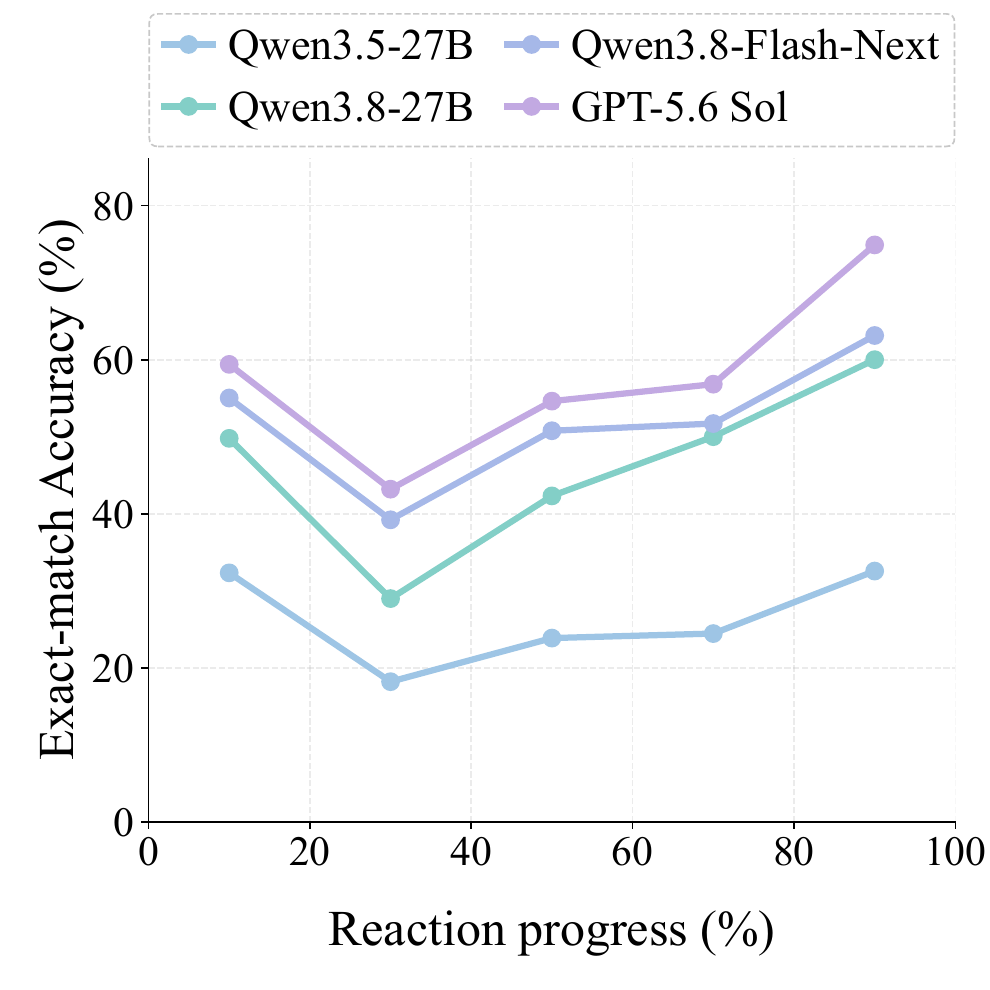}
  \caption{\textbf{Error patterns and diagnostic experiments.} \textbf{Left:} Error-category distributions across models. \textbf{Middle:} Reaction prediction accuracy with and without knowledge hints. \textbf{Right:} Single-step accuracy across reaction progress.}
  \label{fig:reasoning-diagnostics}
\end{figure}

\erroritem
\textbf{Reaction-type errors.}
Constituting the majority of failures, these occur when models predict fundamentally incorrect transformations, revealing an inability to determine the appropriate reaction for given substrates and conditions.

\erroritem
\textbf{Reaction-site errors.}
Models often identify the correct reaction but apply it to the wrong reactive center, exposing severe deficiencies in reasoning about chemo-, regio-, and site selectivity.

\erroritem
\textbf{Structure-generation errors.}
Even with a correct reaction scheme, models frequently alter non-reacting regions (\textit{e.g.,} spuriously adding or deleting carbon atoms) or produce invalid SMILES, indicating difficulty in faithfully translating the intended transformation into a valid molecular structure.

\erroritem
\textbf{Stereochemistry errors.}
These involve incorrect or omitted configurations on otherwise correct molecular structures. Their proportion increases in frontier models because these models are more likely to recover the correct connectivity, leaving stereochemistry as the remaining source of error.

\erroritem
\textbf{Answer errors.}
Models struggle to identify the complete set of major reaction outcomes, often overlooking competing pathways or predicting chemically implausible byproducts.
\par

From the results of representative models summarized in Figure~\ref{fig:reasoning-diagnostics}~Left, reaction-type errors dominate model failures, indicating that identifying the correct chemical transformation remains a primary bottleneck. As this limitation is reduced in stronger models, other errors become increasingly prominent, suggesting that models may fail at multiple stages of the problem-solving process.

\subsection{Process-Level Analysis Experiments}

Error categories alone do not reveal where these failures originate. To precisely pinpoint these sources, we design controlled experiments across four decomposed stages: structural perception, knowledge understanding and application, step execution, and structure generation.

\subsubsection{Molecular Perception}

Molecular representation can affect model performance, as images require visual interpretation while SMILES and molecular graphs provide structural information symbolically. We examine this effect in Section~\ref{sec:overall-performance} by comparing performance across the three input modalities.

\textbf{Effect of input representation.} Models vary significantly in their ability to leverage explicit symbolic inputs. Gemini 3.1 Pro Preview, Claude Opus 5, and the Qwen3.8 models generally benefit from structural representation. For instance, shifting from images to SMILES improves Gemini's accuracy from 40.50\% to 43.72\% and Claude's from 39.59\% to 43.16\%; Qwen3.8-Flash-Next improves from 25.61\% to 29.73\%. Conversely, GPT-5.6 Sol and the Qwen3.5 models exhibit little improvement, sometimes even underperforming their image-based baselines when given symbolic inputs.

\textbf{Evaluation of optical chemical structure recognition (OCSR).} To quantify visual extraction loss, we task models with converting 499 sampled structure images to SMILES, with results in Table~\ref{tab:diagnostic-results}(a) (see Appendix~\ref{app:ocsr} for details). OCSR accuracies vary significantly: GPT-5.6 Sol achieves 90.98\%, while others range from 62.32\% to 73.35\%, with stereochemistry consistently remaining a significant error source. These results show that models differ substantially in their ability to recognize molecular structures. However, Qwen3.8-27B and Qwen3.5-27B show different gains despite similar OCSR accuracy, indicating that bypassing visual bottlenecks alone is insufficient; models must also possess the capacity to interpret and reason over symbolic chemical syntax.

To avoid confounding visual recognition errors, all subsequent experiments use SMILES to preserve structural information and better isolate the capabilities under study.

\subsubsection{Chemical Knowledge and Application}

\begin{table*}[t]
  \centering
  \caption{Diagnostic results for \textbf{(a)} visual structure recognition, \textbf{(b)} reaction knowledge at subquestion and question levels, and \textbf{(c)} single-step structure transformation with explicit reaction descriptions. Accuracy in \%; Tanimoto similarity in [0,1].}
  \label{tab:diagnostic-results}
  \small
  \setlength{\tabcolsep}{3pt}
  \renewcommand{\arraystretch}{1.1}

  \resizebox{\textwidth}{!}{\begin{tabular}{@{}l cc cc ccc@{}}
      \toprule
      & \multicolumn{2}{c}{\textbf{(a) Visual Recognition}}
      & \multicolumn{2}{c}{\textbf{(b) Reaction Knowledge}}
      & \multicolumn{3}{c}{\textbf{(c) Structure Transformation}} \\
      \cmidrule(lr){2-3}
      \cmidrule(lr){4-5}
      \cmidrule(lr){6-8}
      Model
      & \shortstack{Connectivity\\Acc.}
      & \shortstack{Exact-match\\Acc.}
      & \shortstack{Subquestion\\Acc.}
      & \shortstack{Question-level\\Acc.}
      & \shortstack{Connectivity\\Acc.}
      & \shortstack{Exact-match\\Acc.}
      & \shortstack{Tanimoto\\Similarity} \\
      \midrule
      GPT-5.6 Sol
      & \textbf{94.39} & \textbf{90.98}
      & \textbf{93.30} & \textbf{83.20}
      & \textbf{67.70} & \textbf{59.42} & \textbf{0.828} \\

      Qwen3.8-Flash-Next
      & 79.76 & 73.35
      & 88.53 & 71.60
      & 60.66 & 53.11 & 0.765 \\

      Qwen3.8-27B
      & 69.74 & 62.73
      & 82.35 & 56.40
      & 54.35 & 47.72 & 0.694 \\

      Qwen3.5-122B-A10B
      & 75.35 & 65.73
      & 81.44 & 56.00
      & 28.16 & 25.78 & 0.417 \\

      Qwen3.5-27B
      & 70.74 & 62.32
      & 80.54 & 53.20
      & 30.33 & 27.23 & 0.442 \\
      \bottomrule
    \end{tabular}}
\end{table*}

To decouple chemical knowledge recall from complex reasoning, we used Gemini 3.1 Pro Preview to generate 776 multiple-choice questions from 250 diverse problems. These specifically probe foundational principles like reagent functions and selectivity (Appendix~\ref{app:probe-construction}).

\textbf{Chemical knowledge.} In Table~\ref{tab:diagnostic-results}(b), we show that all models demonstrate strong domain knowledge, exceeding 80\% accuracy. Even under a stricter question-level criterion (\textit{i.e.,} requiring all questions associated with a reaction to be answered correctly), every model still achieves over 50\% accuracy. Moreover, expert annotation on sampled problems confirms high coverage of key mechanistic steps. To remove multiple-choice cues, we also convert a subset of probes into an open-ended format for evaluation and find that the conclusions remain consistent (Appendix~\ref{app:open-ended-probes}, Table~\ref{tab:knowledge-probe-validations}(b)). This confirms that models genuinely possess extensive reaction knowledge and that errors in full reaction prediction cannot be attributed solely to knowledge deficits.

\textbf{The gap between possessing and applying knowledge.} On the 250 source reactions, the five models in Table~\ref{tab:diagnostic-results} achieve only 14.4\% to 28.8\% product prediction accuracy in the first run with SMILES input. For example, Qwen3.8-Flash-Next achieves 71.6\% reaction-level knowledge accuracy but only 22.4\% product accuracy. It answers all knowledge subquestions correctly for 179 reactions, yet still predicts the final product incorrectly in 129 of those cases. These results demonstrate a critical gap between \textit{possessing knowledge} and \textit{independently recalling and applying that knowledge through reasoning}.

\textbf{Can explicit knowledge improve reasoning?} To distinguish knowledge retrieval from knowledge application, we prompt models with key reaction principles upfront, keeping intermediates and final products hidden. As shown in Figure~\ref{fig:reasoning-diagnostics}~Middle, explicit knowledge boosts accuracy by up to 28.4\% across all models. To avoid potential cues such as reaction direction, we evaluate a challenging subset under a stricter setting, constructing hints that contain only general reagent roles and reaction principles. These stricter hints yield consistent gains (Appendix~\ref{app:knowledge-hints}, Table~\ref{tab:general-hint-ablation}). This finding highlights that recognizing relevant knowledge and correctly applying it are distinct capabilities.

\subsubsection{Structure Transformation}

The previous experiment shows that even with correct reaction knowledge, models may still predict incorrect products. One possible source of error is failure to faithfully apply the intended transformation to a specific molecular structure. To examine this, we decompose reaction pathways into independent single-step tasks, where models are given a specific substrate and the corresponding transformation and asked to predict the immediate product. On a sampled subset, human experts achieve 98.78\% accuracy using these single-step prompts (Table~\ref{tab:single-step-granularity}), confirming that the chemical descriptions unambiguously specify the target structures.

Even under this simplified setting, models remain limited. In Table~\ref{tab:diagnostic-results}(c), we show that the gap between connectivity and exact-match accuracy indicates that models often capture major structural changes but miss stereochemical or local details. More importantly, even with the reaction direction explicitly specified, the strongest model, GPT-5.6 Sol, fails on over 40\% of the transformations. Furthermore, on a subset with instructions simplified to explicitly include bond-editing and stereochemical configurations, open-source models continue to exhibit errors, confirming a fundamental limitation in modeling changes in molecular structure (see Appendix~\ref{app:transformation} for details).

Furthermore, performance varies with the position of the step in the pathway, as shown in \mbox{Figure~\ref{fig:reasoning-diagnostics}~Right}. Models perform substantially better on intermediate-to-product transformations than on intermediate-to-intermediate ones (\textit{e.g.,} GPT-5.6 Sol drops from 76.12\% to 53.55\%). Since both are single-step tasks, this gap likely reflects differences in transformation complexity. Intermediate steps often require coordinated changes across multiple sites, making faithful structural execution more challenging, whereas final steps are typically more localized.

\subsubsection{Answer Generation}

\begin{figure}[t]
\begin{center}
        \includegraphics[width=\linewidth]{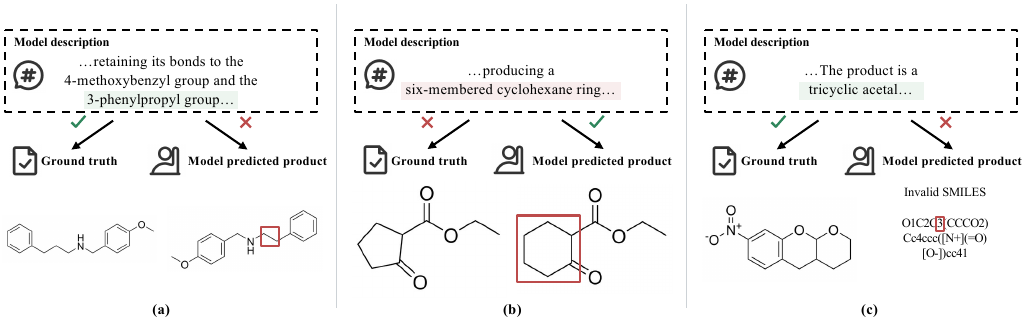}
\end{center}
\caption{\textbf{Answer-generation errors.} (a) Unintended structural changes. (b) Incorrect ring size. (c) Invalid SMILES.}
\label{fig:case-analysis}
\end{figure}

In the error analysis in Section~\ref{sec:error-analysis}, we find that models often alter unreacted structures despite identifying the correct reaction sites, conflating reasoning errors with structure-generation errors. To disentangle them, we prompt models to first describe the intended structural modifications before generating the final answer (see Appendix~\ref{app:answer-generation} for details). Among 46 candidate structure-generation errors from Qwen3.8-Flash-Next, 41.3\% yield invalid SMILES. Of the remaining valid but incorrect structures, 29.6\% have correct descriptions, while 70.4\% already contain reasoning errors.

These results identify structure generation as an additional source of error beyond reaction reasoning, as illustrated in Figure~\ref{fig:case-analysis}. Even with correct modification descriptions, models may introduce unintended changes to unreacted components or molecular connectivity. Invalid SMILES further reveal failures in structural syntax and valence constraints, although some can be recovered with minor formatting corrections.

\section{Conclusion}
We introduce OrganicBench, a multimodal benchmark for evaluating complex reasoning on challenging organic chemistry problems drawn from research literature, chemistry Olympiads, and advanced textbooks. Our diagnostic evaluations reveal that the gap between frontier LLMs and expert chemists stems not primarily from a lack of domain knowledge, but from two key bottlenecks:
(1)~\textbf{Proactive knowledge activation.} Despite having mastered broad foundational principles, models struggle to actively retrieve and invoke relevant reaction knowledge within their chain of thought when tackling real reaction systems.
(2)~\textbf{Reliable molecular structure handling.} Models remain unreliable throughout mechanistic reasoning, from perceiving input molecules and executing stepwise transformations to outputting valid, accurate representations.
We hope OrganicBench provides a rigorous testbed to measure and foster these expert-level reasoning capabilities, advancing frontier LLMs toward dependable AI chemists and, ultimately, genuine AI scientists.

\subsection*{AI use statement}

In this work, we used generative AI tools for assisting in the organization and formatting of our datasets, refining our data analysis, and generating synthetic test data for our chemical knowledge probes (\textit{i.e.,} Gemini 3.1 Pro Preview).
We have not used generative AI tools for other tasks with required disclosure, such as developing theoretical models or conceptual frameworks, proposing or refining hypotheses, designing methodology or experiments, implementing methods, assisting with translation, and interpreting results,
and the rest of the required disclosure tasks (\textit{e.g.,} formulating mathematical claims, providing ingredients for proofs, and assisting in the writing of proofs) are not applicable to this work.
Additionally, we used generative AI tools for developing automated annotation software, polishing the manuscript's phrasing to improve readability, and supplementing potentially missed references.
We have reviewed all AI-assisted work. Specifically, the synthetic test data generated by Gemini 3.1 Pro Preview was strictly verified by human experts prior to evaluation. The AI-generated code for our annotation software was thoroughly tested and debugged by the authors to ensure correctness. All AI-assisted data formatting and analysis processes were manually validated to guarantee data integrity. Furthermore, every AI-suggested reference was cross-checked for actual existence and relevance in academic databases, and the polished text was carefully reviewed to confirm that it accurately preserves our original scientific intent without introducing hallucinations. We take responsibility for the final content of this work, including text, claims or artifacts produced with the aid of generative AI.

\subsection*{Ethics statement}

OrganicBench evaluates chemical reasoning using problems curated from
published research articles, chemistry Olympiads, and advanced textbooks.
Expert annotators and reviewers verify the resulting records, and all time
spent on training, annotation, review, and corrections is compensated, as
described in Appendix~\ref{app:annotation-personnel}. Source-derived text and
figures remain subject to the rights of their respective owners. Their
redistribution requires attention to applicable licenses and permissions.
The benchmark is intended for computational evaluation. Performance on
OrganicBench does not establish the safety or reliability of a model for
autonomous chemical experimentation. Model-generated structures and reaction
predictions require expert verification before laboratory use. We also
recognize that advances in chemical reasoning may have dual-use implications,
including potential misuse involving hazardous substances.

\subsection*{Reproducibility statement}

Appendix~\ref{app:benchmark-construction} describes data collection, question
construction, chemical validation, and the three input representations.
Appendix~\ref{app:evaluation} documents model configurations, generation settings,
answer processing, and scoring. Appendix~\ref{app:additional-results} reports
run-to-run standard deviations and additional results.
Appendices~\ref{app:error-analysis} and~\ref{app:process-experiments} describe the
error-attribution protocol and diagnostic experiments. The complete prompts and
annotation interfaces appear in Appendices~\ref{app:prompts} and~\ref{app:annotation-process},
respectively. Exact reproduction of proprietary-model results
may depend on the continued availability and behavior of the corresponding
API models. We will release the benchmark data and evaluation code upon
acceptance, subject to applicable restrictions on third-party source materials.

\newpage

\bibliography{iclr2027_conference}
\bibliographystyle{iclr2027_conference}

\clearpage
\appendix
\begingroup
\raggedbottom
\renewcommand{\topfraction}{0.95}
\renewcommand{\bottomfraction}{0.85}
\renewcommand{\textfraction}{0.05}
\renewcommand{\floatpagefraction}{0.75}
\setcounter{topnumber}{3}
\setcounter{bottomnumber}{2}
\setcounter{totalnumber}{5}
\setlength{\textfloatsep}{12pt plus 2pt minus 2pt}
\setlength{\floatsep}{10pt plus 2pt minus 2pt}
\setlength{\intextsep}{10pt plus 2pt minus 2pt}
\makeatletter
\setlength{\@fptop}{0pt}
\makeatother

\section{Additional Details of OrganicBench}
\label{app:organicbench}

\subsection{Task Definitions and Examples}
\label{app:task-definitions}

For each of the three task types, we provide a sample question and its reference answer in Figure~\ref{fig:task-cases}.

\textbf{Basic Chemical Principles.} These problems test whether a model can identify and apply a localized organic
chemistry principle. Outputs are usually a choice, an ordering, or a short
chemical conclusion. The required reasoning may involve electronic and steric
effects, aromaticity, conformational preference, acidity/basicity,
stereoelectronics, orbital symmetry, or mechanistic feasibility.

\textbf{Reaction Prediction.} These problems provide substrates and reaction conditions and ask for one or
more missing products, reactants, or intermediates. A correct response must
identify the operative transformation and reactive site, preserve unaffected
connectivity, and reproduce every reference-specified charge and
stereochemical feature.

\textbf{Synthetic Route Completion.} These problems hide one or more structures in a multistep synthesis. The
missing state is constrained by both the transformations that precede it and
those that follow it, so the task requires forward and retrosynthetic
reasoning. Molecular formulae, compound labels, or textual hints are retained
when they are needed to make the inference unique.

\begin{figure}[!htbp]
\centering
\small
\begin{minipage}{\linewidth}
\textbf{(a) Basic chemical principles}\par
\textbf{Question:} Which compound is most reactive toward maleic anhydride in
a Diels--Alder reaction?\par\smallskip
\centering
\begin{tabular}{cccc}
\textbf{A} & \textbf{B} & \textbf{C} & \textbf{D} \\
\includegraphics[height=0.70cm,width=0.15\linewidth,keepaspectratio]{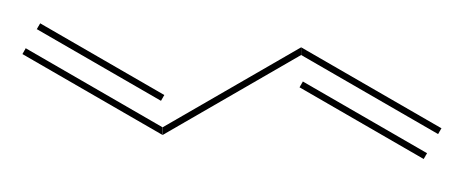} &
\includegraphics[height=0.85cm,width=0.18\linewidth,keepaspectratio]{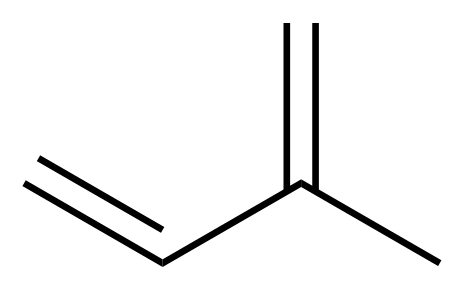} &
\includegraphics[height=0.85cm,width=0.18\linewidth,keepaspectratio]{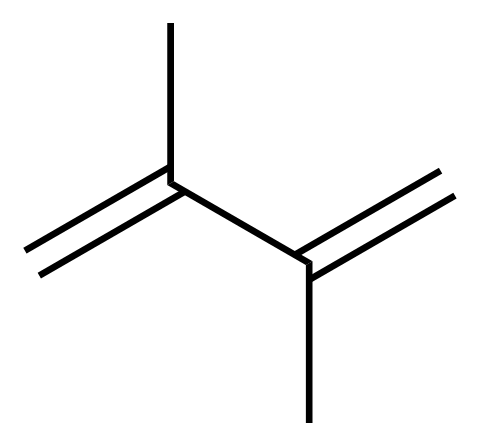} &
\includegraphics[height=0.85cm,width=0.18\linewidth,keepaspectratio]{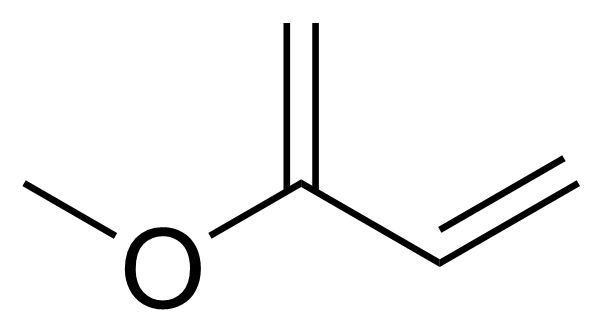}
\end{tabular}\par\smallskip
\raggedright\textbf{Answer:} D
\end{minipage}

\vspace{0.35em}\hrule\vspace{0.35em}

\begin{minipage}{\linewidth}
\textbf{(b) Reaction prediction}\par
\textbf{Question:} Provide the product of the following reaction.\par\smallskip
\centering
\includegraphics[width=0.54\linewidth,height=1.35cm,keepaspectratio]{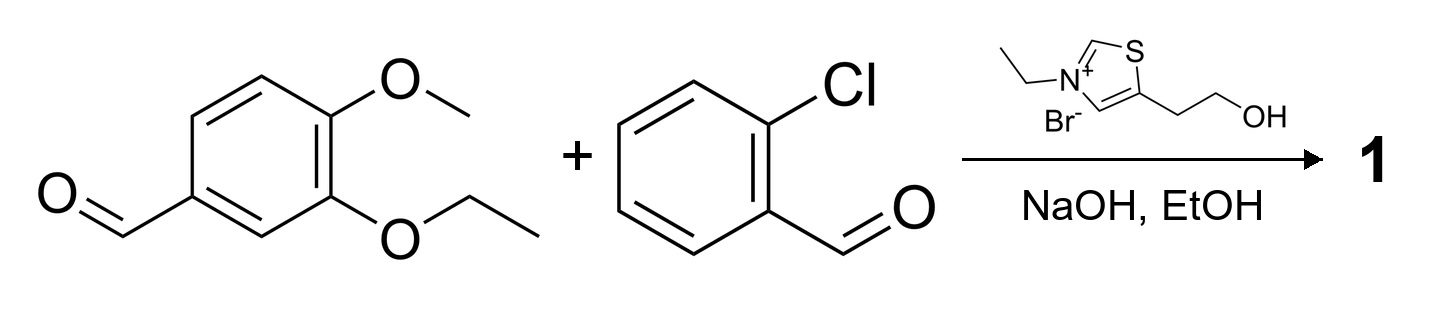}\par\smallskip
\raggedright\textbf{Answer:}\quad
\raisebox{-0.42\height}{\includegraphics[width=0.19\linewidth,height=1.20cm,keepaspectratio]{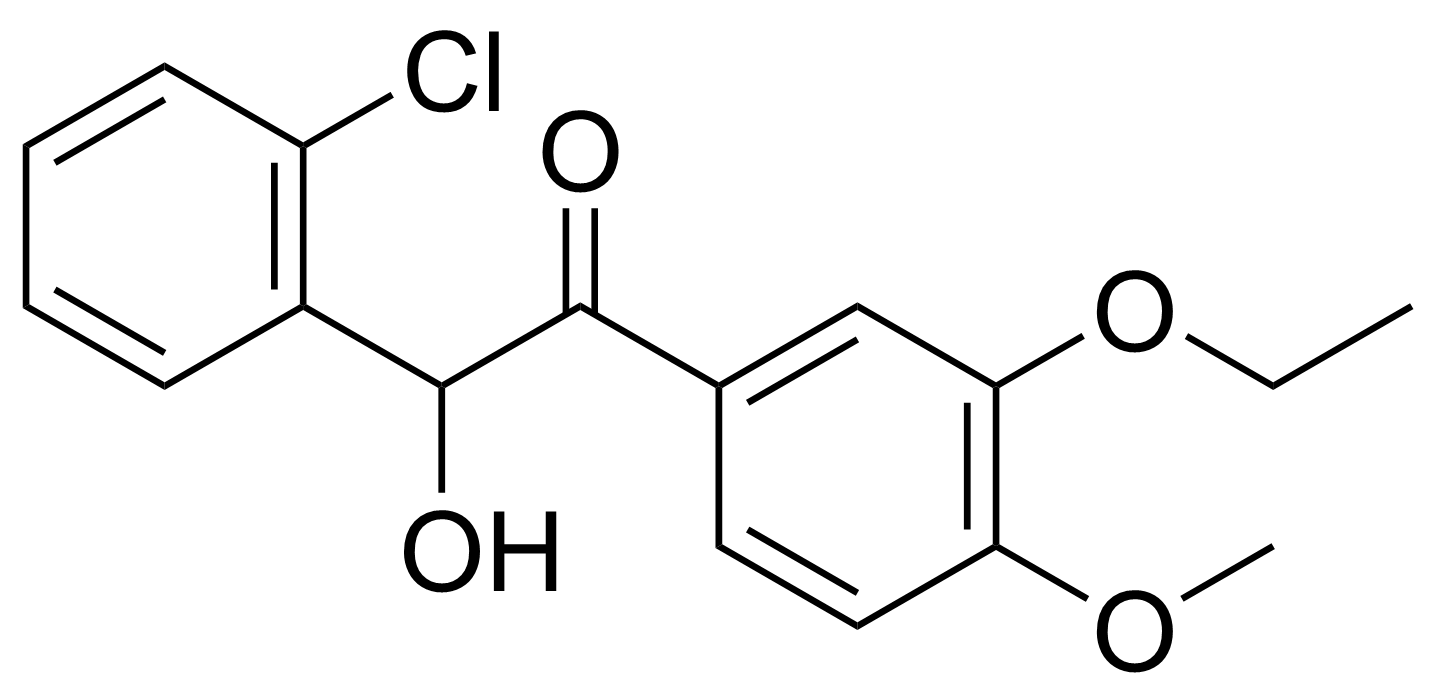}}
\end{minipage}

\vspace{0.35em}\hrule\vspace{0.35em}

\begin{minipage}{\linewidth}
\textbf{(c) Synthetic route completion}\par
\textbf{Question:} Determine the missing structures $A$ and $B$ in the route.\par\smallskip
\centering
\includegraphics[width=0.78\linewidth,height=2.40cm,keepaspectratio]{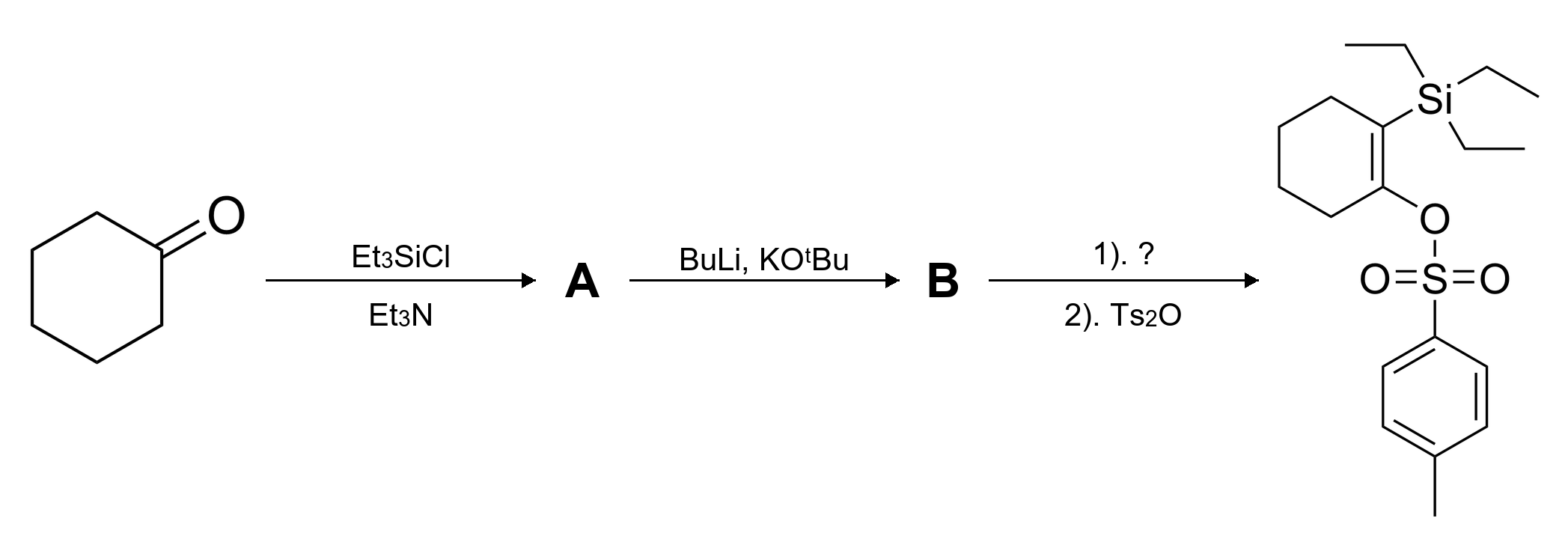}\par\smallskip
\raggedright\textbf{Answer:}\quad
{\fontfamily{phv}\selectfont\bfseries A}=\raisebox{-0.42\height}{\includegraphics[width=0.16\linewidth,height=1.35cm,keepaspectratio]{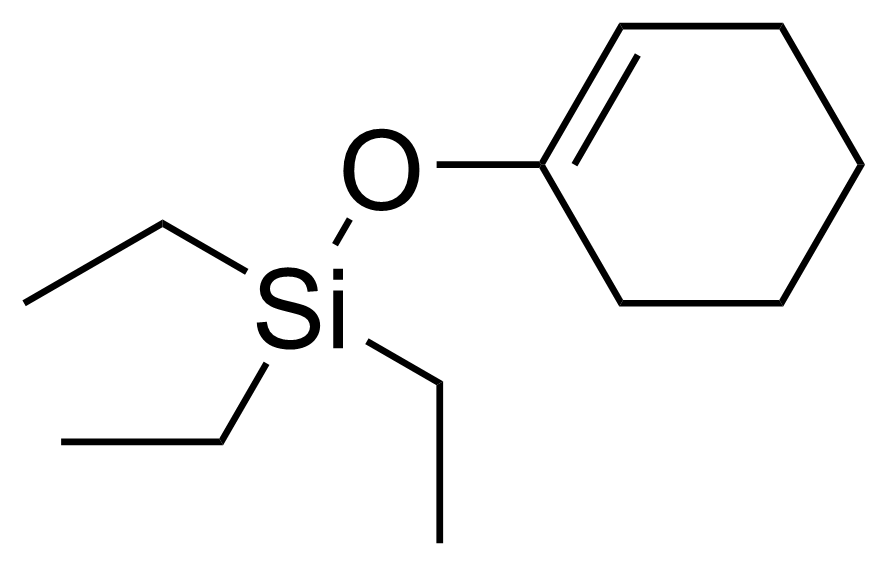}}
\qquad
{\fontfamily{phv}\selectfont\bfseries B}=\raisebox{-0.42\height}{\includegraphics[width=0.16\linewidth,height=1.35cm,keepaspectratio]{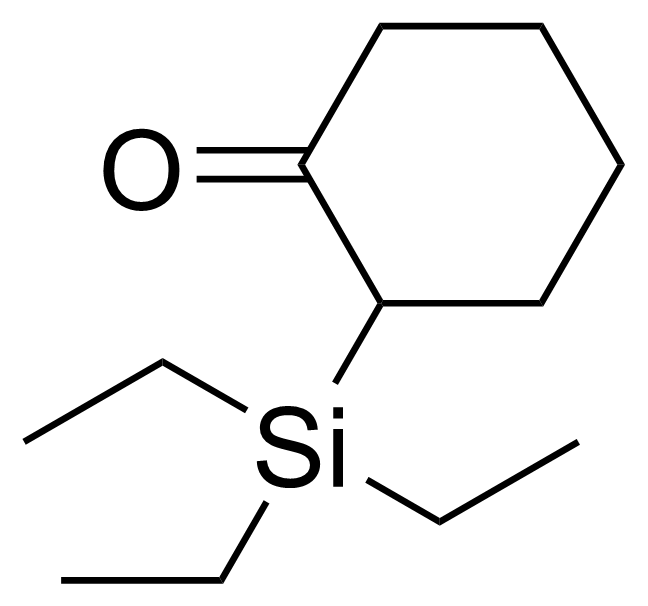}}
\end{minipage}
\caption{\textbf{Examples of the three OrganicBench tasks.} The panels show questions and reference answers for (a) basic chemical principles, (b) reaction prediction, and (c) synthetic route completion.}
\label{fig:task-cases}
\end{figure}

\FloatBarrier

\Needspace{13\baselineskip}
\subsection{Dataset Statistics}
\label{app:dataset-statistics}

In Table~\ref{tab:dataset-statistics}, we report the number of OrganicBench problems by source and task type.

\begin{table}[!htbp]
  \centering
  \caption{Number of OrganicBench problems by source and task.}
  \label{tab:dataset-statistics}
  \small
  \setlength{\tabcolsep}{3pt}
  \renewcommand{\arraystretch}{1.1}
  \begin{tabular*}{0.93\linewidth}{@{\extracolsep{\fill}}l cccc@{}}
    \specialrule{\heavyrulewidth}{0pt}{0pt}
    \diagbox[dir=NW,trim=l,width=7.6em,height=2.8em,linewidth=0.35pt]{Source}{Task Type}
    & Basic Principles & Reaction Prediction & Route Completion & Total \\
    \specialrule{\lightrulewidth}{0pt}{\belowrulesep}
    Textbook    &  19 & 323 &  4 & 346 \\
    Competition & 182 & 141 & 77 & 400 \\
    Literature  &   0 & 415 & 43 & 458 \\
    \textbf{Total} & \textbf{201} & \textbf{879} & \textbf{124} & \textbf{1,204} \\
    \bottomrule
  \end{tabular*}
\end{table}

\FloatBarrier

\subsection{Comparison with Existing Chemistry Benchmarks}
\label{app:benchmark-comparison}

In Figure~\ref{fig:benchmark-comparison}, we compare OrganicBench tasks with similar tasks from other benchmarks.

\begin{figure}[!htbp]
  \centering
  \includegraphics[width=\linewidth]{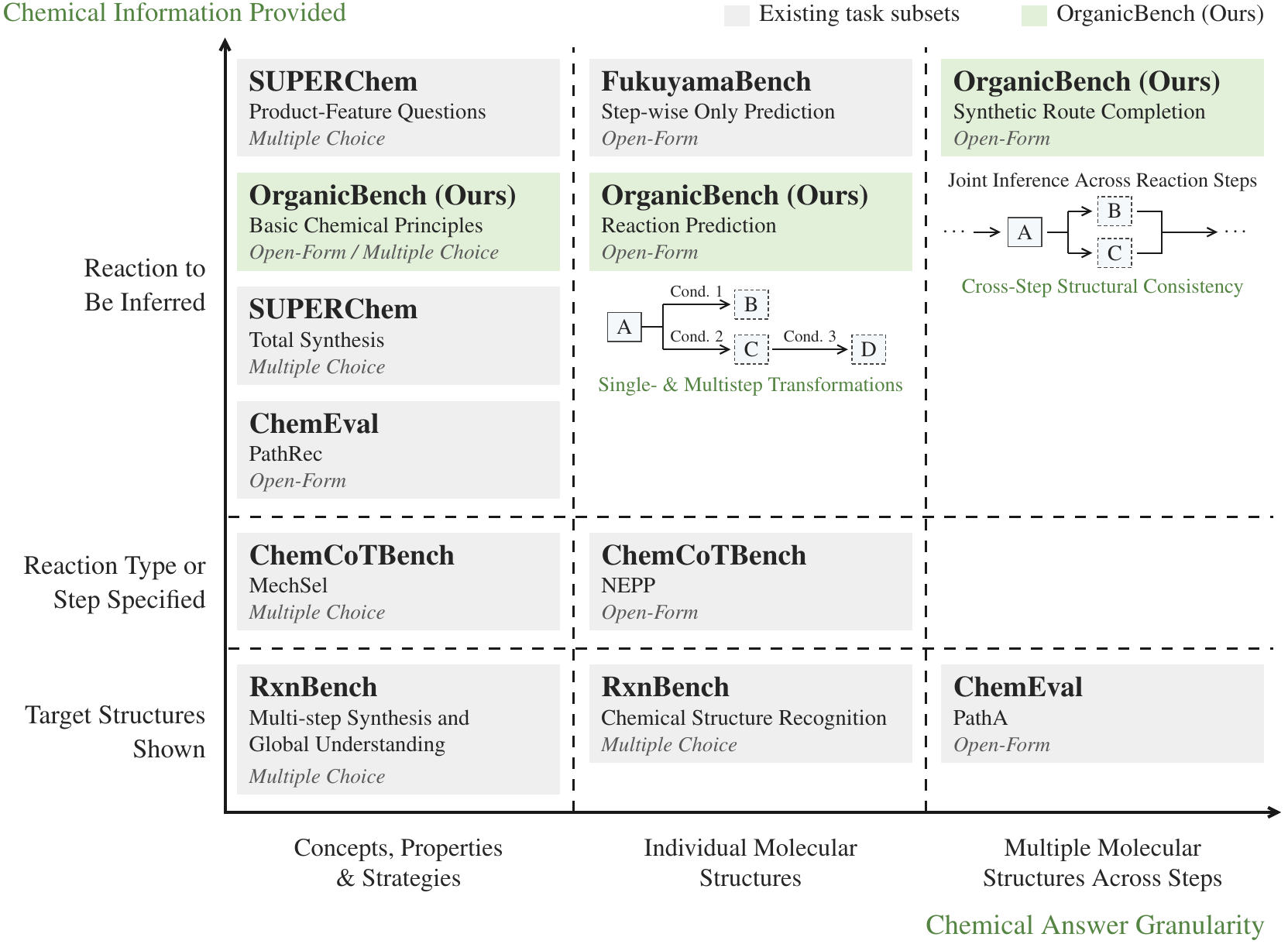}
  \caption{\textbf{Task formulations across chemistry benchmarks.} Rows group tasks by the chemical information provided, and columns by the detail required in the answer. Dashed boxes mark the structures to infer.}
  \label{fig:benchmark-comparison}
\end{figure}

\textbf{Comparison with USPTO-based datasets, ChemBench, and ChemEval.}
Conventional USPTO-derived reaction prediction benchmarks focus primarily on routine transformations (\textit{e.g.,} standard couplings and protecting-group manipulations) that can often be solved via template matching. By contrast, the Reaction Prediction task in OrganicBench incorporates rich contextual constraints, including identical substrates yielding divergent products under different conditions, multistep tandem cascades, and the inference of missing intermediates. Regarding general benchmark suites, while ChemBench~\citep{mirza2025framework} tags 335 items in its organic subset as requiring reasoning, all 35 of its open-ended items require only numerical answers (\textit{e.g.,} counting isomers or $^{13}$C NMR peaks) and the remaining 394 items are multiple-choice questions, leaving exact bond connectivity, reactive sites, and stereochemistry untested. Similarly, ChemEval~\citep{huang2026chemeval} evaluates mechanism analysis by asking only for broad intermediate classes (\textit{e.g.,} carbocation or enolate) and grades free-text multistep synthesis descriptions on a 1--5 scale using an LLM judge, without verifying exact molecular structures along the route.

\textbf{Comparison with SUPERChem.}
While SUPERChem~\citep{zhao2025superchem} features challenging multimodal problems and evaluates reasoning traces via Reasoning Path Fidelity (RPF), all 500 items use a multiple-choice format for the final answer. Across its 129 organic reaction items, 62.8\% query only molecular properties, counts, or local features, and 84.8\% of its 33 synthesis items rely on either text-based property statements or options combining structural figures with property descriptions. Because these candidate options highlight partial molecular features (\textit{e.g.,} ring counts or functional groups), models can often identify the correct choice through elimination without deducing the complete molecular structure. OrganicBench removes all candidate options for reaction and synthesis-route tasks, requiring models to generate every unknown structure exactly.

\textbf{Comparison with ChemCoTBench, RxnBench, and FukuyamaBench.}
ChemCoTBench~\citep{hao2026beyond} evaluates molecular understanding mainly via functional-group counting and scaffold extraction. Its mechanism tasks use multiple-choice text descriptions, and its elementary-step prediction prompts explicitly supply the reaction name and step template. In addition, its retrosynthesis task is restricted to single-step precursor recovery, and its public evaluator strips stereochemical flags before comparing SMILES strings. RxnBench~\citep{li2026rxnbench} is formulated as a literature comprehension benchmark where the input context provides entire paper PDFs or full reaction schemes (which often depict key intermediates) alongside four candidate options, allowing models to answer via multimodal reading and information retrieval rather than \textit{de novo} chemical deduction. Finally, while FukuyamaBench~\citep{dang2026learning} also evaluates open-ended intermediate and product generation, it focuses only on individual reactions rather than complete routes. OrganicBench extends evaluation to bidirectional reasoning (forward prediction and retrosynthesis) across multistep synthetic routes, provides aligned representations across images, SMILES, and molecular graphs, and pairs human expert baselines with four-stage process-level diagnostics.

\FloatBarrier

\section{Benchmark Construction}
\label{app:benchmark-construction}

\subsection{Data Collection and Filtering}
\label{app:data-collection}

Existing problems are retained only when the chemically relevant context is
legible, the requested output is
unambiguous, and the answer can be verified against the source. For research
articles, we retain reactions and routes only when the reported substrates,
conditions, and outcomes provide enough evidence to define one of the three
benchmark tasks. Items that rely on unavailable context, admit unresolved
answers, or cannot be represented without changing their chemistry are
excluded. The processed source crop is retained when the original drawing is
essential or no verified machine-readable representation is available.

\subsection{Question Construction}
\label{app:material-annotation}

Annotations for existing problems cover the question and answer regions,
their text, molecular structures, and reaction schemes. Qwen3.5-27B provides
candidate text extractions and visual localizations, and MolSight-extra
converts cropped molecular images into candidate SMILES. These machine-assisted
outputs are subject to expert verification rather than treated as ground truth.
The original context is retained when it is needed
to solve the problem, while questions that do not directly match the task
definitions are reformulated into well-specified tasks.

The resulting record stores normalized English and Chinese text with aligned
placeholders for standalone structures and reaction schemes. Standalone
structures, reaction graphs, rendered assets, and original source regions are
kept as separate linked fields. Reaction schemes are represented as directed
graphs, allowing multiple heads, branches, reverse or equilibrium arrows, and
condition structures. Unknown targets and deliberately blank intermediates
are encoded separately, and blank intermediates remain empty during rendering
and modality conversion.

In reaction-methodology papers, substrates and conditions are retained while
products or key intermediates are selected as prediction targets. In
total-synthesis papers, target compounds are
selected using both preceding and subsequent steps, with molecular formulas or
textual hints added when needed to make the problem well specified. Each
question is assigned a task category, and all valid reference structures
identified during annotation are retained.

\subsection{Annotation and Quality Control}
\label{app:chemical-validation}
\label{app:annotation-workflow}

\textbf{Chemical validation.} Chemical validation requires correct molecular connectivity and stereochemistry,
complete reaction conditions associated with the appropriate compounds, a
clear and solvable question, and ground truth covering every requested
output. A discrepancy between a model response and a reference answer is
resolved using the original evidence and chemical principles: a chemically
valid alternative belongs in the accepted answer set, whereas ambiguity or
incorrect annotation requires correction of the record. Structure parsing
detects invalid molecular representations, and cross-record consistency checks
detect mismatches between textual and structural information.

\textbf{Review workflow.} The two primary annotators and the reviewer use
the interfaces in Appendix~\ref{app:annotation-process} to prepare and verify
the records.

\begin{enumerate}[leftmargin=*,itemsep=3pt,topsep=3pt]
\item \textbf{Inspect and correct the extracted material.}
Each candidate is registered with its source metadata and original question
and answer regions before normalization. Using the question editor and
reaction-box editor in Figure~\ref{fig:annotation-extraction}, the annotator
compares the extracted content against the original images, corrects text
and bounding boxes, and reports missing or illegible context.

\item \textbf{Edit the normalized record.}
In the audit interface in Figure~\ref{fig:annotation-audit-intermediates}(a),
the annotator inspects the normalized bilingual text, standalone structures,
rendered reactions, and task classification alongside the original material.
The corresponding text, SMILES, reaction records, and category fields are
corrected in place using the chemical validation criteria above.

\item \textbf{Review and resolve discrepancies.}
Completed records are passed to the reviewer for an initial check. Items
flagged during model-assisted solving are reopened for a second review.
The reviewer records the required changes and returns the item to an
annotator for revision. Disagreements are discussed jointly; unresolved items
remain outside the approved set until a decision is reached.

\item \textbf{Record the decision and synchronize representations.}
The reviewer explicitly approves or rejects each item in the audit interface;
rejection requires a written reason. After corrections are saved, the
corresponding linked representations are updated and the reviewer checks the
revised record before recording the final decision.

\item \textbf{Review diagnostic annotations separately.}
Intermediate SMILES are inspected and edited beside the reaction and answer
in Figure~\ref{fig:annotation-audit-intermediates}(b). For model-error review,
reviewers open each selected record in
Figure~\ref{fig:annotation-error-review}(a), inspect the displayed evidence,
update the error-label checkboxes, and enter notes when needed. In the
specialized interface in Figure~\ref{fig:annotation-error-review}(b), they
read the product description alongside the answers and save their decision
using the review selector.
\end{enumerate}

\textbf{Review records.}
Content records, audit decisions, and translation checks are stored separately,
preserving the reviewed content, approval state, and recorded rejection reasons.
When a record is reopened, the reviewer consults the existing decision and notes
before saving the updated review.

\textbf{Deduplication.} We identify potential duplicates by matching molecular
structures and manually comparing the corresponding questions and answers.
We remove entries testing the same chemical content. Entries that share molecular structures are retained when they assess different
chemical concepts.

\subsection{Annotators, Workload, and Compensation}
\label{app:annotation-personnel}

\textbf{Qualifications and team composition.}
Annotators had chemistry expertise comparable to that of gold medalists in
the Chinese Chemistry Olympiad, including advanced organic chemistry,
reaction mechanisms, regio- and stereoselectivity, and molecular structure
interpretation. The annotation team comprised three members: two primary
annotators and one dedicated reviewer. Primary annotators prepared and corrected the records, while the
reviewer cross-checked the chemical evidence and the validity of the final
question--answer pairs.

\textbf{Training and calibration.}
Before annotation, team members were briefed on the task definitions, the
representation conventions, and the acceptance and error-label criteria.
They jointly completed example items in the interfaces and discussed any
disagreements before individual annotation began.

\textbf{Workload and payment.}
Annotating an individual question took approximately one to two minutes.
Annotators and reviewers received an hourly wage equivalent to approximately
USD~30, significantly exceeding the local minimum hourly wage for
non-full-time workers.
All time spent on training, annotation, review, and requested corrections
was compensated, regardless of whether the resulting records were accepted.
Annotators and reviewers followed an established work schedule of eight-hour
workdays on weekdays, with rest periods on weekends.

\Needspace{7\baselineskip}
\subsection{Input Representations and Examples}
\label{app:representations}
\label{app:representation-examples}

Only the molecular representation changes across modalities; the English
question text, reaction conditions, unknown locations, labels, and requested
answer are held fixed.

\paragraph{Image.}
Every structure placeholder is replaced in situ by its normalized 2D drawing.
A reaction placeholder is replaced by one image containing all displayed
reactants, products, compound labels, arrows, and conditions in the original
topology. Molecules are redrawn from SMILES. If a source drawing is intentional
or lacks a verified machine-readable structure, its processed crop is used in
all applicable modalities.

\paragraph{SMILES.}
A known molecule is the literal span
\texttt{<s>isomeric-SMILES</s>}. A reaction is serialized as a compact JSON
object containing named nodes and directed steps. Each node is an ordered array
of known structures, compound labels, molecular formulae, unknown targets, or
deliberately blank content. Each step identifies its source and target nodes,
visible arrow type, and ordered reaction conditions. The string
\texttt{unknown} denotes a requested structure, whereas an empty array denotes
a node at which no structure or text is displayed. A condition structure is
also represented by a tagged isomeric SMILES. If no verified SMILES exists,
the corresponding image is inserted at that exact position.
In 15 of the 1,204 problems, we retain images in the SMILES input to preserve
visual details that SMILES alone cannot accurately represent, such as
specific molecular conformations and the layout of Fischer projections.

\paragraph{Molecular-graph.}
Every tagged SMILES in the preceding serialization is replaced by
\texttt{\{"molecule\_graph": GRAPH\}}. Each graph contains exactly four
top-level fields: total formal charge, components, atoms, and bonds. Component
records give their identifiers, member atom identifiers, and formal charges.
Atom records give element, isotope, formal charge, explicit and implicit
hydrogen counts, aromatic and radical states, and tetrahedral stereochemistry.
Bond records give endpoint identifiers, bond type, stereo state, and the atoms
defining double-bond stereochemistry. Dot-disconnected species are represented
as separate components with no bonds between them. Bracket hydrogens
contribute to \texttt{explicit\_h}; ordinarily omitted hydrogens contribute to
\texttt{implicit\_h}. The molecular graph and SMILES representations preserve
the same reaction topology and nonstructural information.

Figure~\ref{fig:representation-example} shows the same question in all three
modalities, with the compound label, conditions, unknown target, and answer
format held fixed.

\begin{figure}[!htbp]
\centering
\begin{minipage}{\linewidth}
\textbf{(a) Image input.}\par\smallskip
\fbox{\begin{minipage}{\dimexpr\linewidth-2\fboxsep-2\fboxrule\relax}
  \centering
  \scriptsize\ttfamily
  Provide the product of the following reaction:\par\smallskip
  \includegraphics[width=0.23\linewidth]{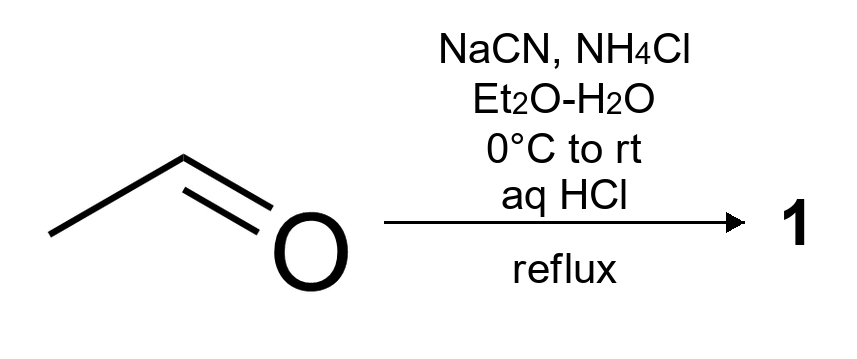}\par\smallskip
  \raggedright
  Answer format: represent every structure only as <s>valid isomeric
  SMILES</s>. Separate subquestions with semicolons, parallel items within one
  subquestion with commas, and co-products with +. If the question already
  assigns an identifier or name to a structure, retain it followed by a colon.
  Example: if a sample calls the co-products ethene and water P and Q, answer
  only: P:<s>C=C</s>+Q:<s>O</s>
\end{minipage}}\par\vspace{0.7em}

\textbf{(b) SMILES input.}\par\smallskip
\begin{PromptFigureBoxSmall}
Provide the product of the following reaction:
{
  "reaction": "R1",
  "nodes": {
    "N1": ["<s>CC=O</s>"],
    "N2": [{"label":"1"}, "unknown"]
  },
  "steps": [{
    "from": "N1", "to": "N2", "arrow_type": "forward",
    "conditions": ["NaCN, NH₄Cl", "Et₂O-H₂O", "0°C to rt",
                   "aq HCl", "reflux"]
  }]
}

Answer format: represent every structure only as <s>valid isomeric SMILES</s>. Separate subquestions with semicolons, parallel items within one subquestion with commas, and co-products with +. If the question already assigns an identifier or name to a structure, retain it followed by a colon. Example: if a sample calls the co-products ethene and water P and Q, answer only: P:<s>C=C</s>+Q:<s>O</s>
\end{PromptFigureBoxSmall}
\vspace{0.7em}

\textbf{(c) Molecular-graph input.}\par\smallskip
\begin{PromptFigureBoxSmall}
Provide the product of the following reaction:
{
  "reaction": "R1",
  "nodes": {
    "N1": [{
      "molecule_graph": {
        "total_formal_charge": 0,
        "components": [
          {"id":0, "atom_ids":[0,1,2], "formal_charge":0}
        ],
        "atoms": [
          {"id":0, "component":0, "element":"C", "isotope":0,
           "formal_charge":0, "explicit_h":0, "implicit_h":3,
           "aromatic":false, "radical_electrons":0,
           "chiral_tag":"CHI_UNSPECIFIED", "cip":null},
          {"id":1, "component":0, "element":"C", "isotope":0,
           "formal_charge":0, "explicit_h":0, "implicit_h":1,
           "aromatic":false, "radical_electrons":0,
           "chiral_tag":"CHI_UNSPECIFIED", "cip":null},
          {"id":2, "component":0, "element":"O", "isotope":0,
           "formal_charge":0, "explicit_h":0, "implicit_h":0,
           "aromatic":false, "radical_electrons":0,
           "chiral_tag":"CHI_UNSPECIFIED", "cip":null}
        ],
        "bonds": [
          {"begin":0, "end":1, "bond_type":"SINGLE",
           "stereo":"STEREONONE", "stereo_atoms":[]},
          {"begin":1, "end":2, "bond_type":"DOUBLE",
           "stereo":"STEREONONE", "stereo_atoms":[]}
        ]
      }
    }],
    "N2": [{"label":"1"}, "unknown"]
  },
  "steps": [{
    "from":"N1", "to":"N2", "arrow_type":"forward",
    "conditions":["NaCN, NH₄Cl", "Et₂O-H₂O", "0°C to rt",
                  "aq HCl", "reflux"]
  }]
}

Answer format: represent every structure only as <s>valid isomeric SMILES</s>. Separate subquestions with semicolons, parallel items within one subquestion with commas, and co-products with +. If the question already assigns an identifier or name to a structure, retain it followed by a colon. Example: if a sample calls the co-products ethene and water P and Q, answer only: P:<s>C=C</s>+Q:<s>O</s>
\end{PromptFigureBoxSmall}
\end{minipage}
\caption{\textbf{One reaction prediction problem in three input modalities.} The substrate appears as (a) a drawing, (b) a SMILES string, or (c) a molecular graph. All three versions share the question, reaction conditions, and answer format.}
\label{fig:representation-example}
\end{figure}

\FloatBarrier

\section{Experimental Setup}
\label{app:evaluation}

\subsection{Model Configurations}
\label{app:model-settings}

We evaluate the four proprietary models through their respective APIs and
deploy the open Qwen and Gemma models, ChemDFM-v2.0-14B, ChemDFM-R-14B, and
Chem-R-8B locally. In Table~\ref{tab:model-configurations}, we list the input modalities, reasoning settings, and token budget for each model.

\begin{table}[!htbp]
  \centering
  \setlength{\abovecaptionskip}{3pt}
  \setlength{\belowcaptionskip}{3pt}
  \caption{Model configurations. Inputs are \IcoImg~Image, \IcoSMI~SMILES, and \IcoGra~Molecular Graph.}
  \label{tab:model-configurations}
  \small
  \linespread{0.95}\selectfont
  \setlength{\tabcolsep}{2pt}
  \setlength{\arrayrulewidth}{0.3pt}
  \setlength{\extrarowheight}{0pt}
  \renewcommand{\arraystretch}{1.20}
  \arrayrulecolor{TableOneRule}
  \begin{tabularx}{0.93\linewidth}{@{}
    >{\centering\arraybackslash}m{0.28\linewidth}|
    *{3}{>{\centering\arraybackslash}X}|
    >{\centering\arraybackslash}m{0.17\linewidth}|
    >{\centering\arraybackslash}m{0.18\linewidth}@{}}
    \arrayrulecolor{TableOneStrong}\specialrule{0.8pt}{0pt}{0pt}\arrayrulecolor{TableOneRule}
    \multirow{2}{=}{\centering\bfseries Model} & \multicolumn{3}{c|}{\textbf{Inputs}}
      & \multirow{2}{=}{\centering\bfseries Reasoning} & \multirow{2}{=}{\centering\bfseries Token budget} \\
    \cline{2-4}
    & \IcoImg & \IcoSMI & \IcoGra & & \\
    \arrayrulecolor{TableOneStrong}\specialrule{0.5pt}{0pt}{0pt}\arrayrulecolor{TableOneRule}
    \multicolumn{6}{@{}c@{}}{\bfseries\itshape Proprietary Models} \\
    \arrayrulecolor{TableOneStrong}\specialrule{0.5pt}{0pt}{0pt}\arrayrulecolor{TableOneRule}
    Claude Opus 5          & ✓ & ✓ & ✓ & High     & 100,000 \\
    \specialrule{0.3pt}{0pt}{0pt}
    Gemini 3.1 Pro Preview & ✓ & ✓ & ✓ & Default  &  65,536 \\
    \specialrule{0.3pt}{0pt}{0pt}
    GPT-5.6 Sol            & ✓ & ✓ & ✓ & High     & 100,000 \\
    \specialrule{0.3pt}{0pt}{0pt}
    Qwen3.8-Max            & ✓ & ✗ & ✗ & High     & 100,000 \\
    \arrayrulecolor{TableOneStrong}\specialrule{0.5pt}{0pt}{0pt}\arrayrulecolor{TableOneRule}
    \multicolumn{6}{@{}c@{}}{\bfseries\itshape Open-Source Models} \\
    \arrayrulecolor{TableOneStrong}\specialrule{0.5pt}{0pt}{0pt}\arrayrulecolor{TableOneRule}
    Qwen3.8-27B            & ✓ & ✓ & ✓ & On / Off & 100,000 \\
    \specialrule{0.3pt}{0pt}{0pt}
    Qwen3.8-Flash-Next     & ✓ & ✓ & ✓ & On / Off & 100,000 \\
    \specialrule{0.3pt}{0pt}{0pt}
    Qwen3.5-27B            & ✓ & ✓ & ✓ & On / Off & 100,000 \\
    \specialrule{0.3pt}{0pt}{0pt}
    Qwen3.5-122B-A10B      & ✓ & ✓ & ✓ & On / Off & 100,000 \\
    \specialrule{0.3pt}{0pt}{0pt}
    Gemma 4 31B IT         & ✓ & ✓ & ✓ & On / Off & 100,000 \\
    \specialrule{0.3pt}{0pt}{0pt}
    Kimi-K3.1-Pro          & ✓ & ✓ & ✓ & High     & 100,000 \\
    \specialrule{0.3pt}{0pt}{0pt}
    DeepSeek-V4.1-Flash    & ✗ & ✓ & ✓ & High     & 100,000 \\
    \specialrule{0.3pt}{0pt}{0pt}
    DeepSeek-V4-Pro        & ✗ & ✓ & ✓ & High     & 100,000 \\
    \specialrule{0.3pt}{0pt}{0pt}
    GLM-5.3                & ✗ & ✓ & ✗ & High     & 100,000 \\
    \arrayrulecolor{TableOneStrong}\specialrule{0.5pt}{0pt}{0pt}\arrayrulecolor{TableOneRule}
    \multicolumn{6}{@{}c@{}}{\bfseries\itshape Chemistry-Specialized Models} \\
    \arrayrulecolor{TableOneStrong}\specialrule{0.5pt}{0pt}{0pt}\arrayrulecolor{TableOneRule}
    ChemDFM-v2.0-14B       & ✗ & ✓ & ✓ & Off      &   8,192 \\
    \specialrule{0.3pt}{0pt}{0pt}
    ChemDFM-R-14B          & ✗ & ✓ & ✓ & On       &   4,096 \\
    \specialrule{0.3pt}{0pt}{0pt}
    Chem-R-8B              & ✗ & ✓ & ✓ & On       &  20,000 \\
    \specialrule{0.3pt}{0pt}{0pt}
    ChemSpark              & ✗ & ✓ & ✗ & Off      &  20,000 \\
    \specialrule{0.3pt}{0pt}{0pt}
    ether0                 & ✗ & ✓ & ✗ & Off      &  20,000 \\
    \arrayrulecolor{TableOneStrong}\specialrule{0.8pt}{0pt}{0pt}
  \end{tabularx}\arrayrulecolor{black}
\end{table}
\FloatBarrier

\subsection{Evaluation Protocol}
\label{app:protocol}

We evaluate each question independently, with the same English problem
statement and shared generation settings across input modalities and
reasoning conditions. Standalone models use only the current question.
The prompt specifies the required output format and answer order. All
modalities use isomeric SMILES for structural answers, with predefined tags
separating structures from free text. We set the temperature to zero where
the inference interface exposes it and score only the final answer.
All three input modalities share a common system prompt. For SMILES and
molecular graphs, we append a suffix describing the encoding (Figure~\ref{fig:main-system-prompts}). Exactly one of the suffixes in
Figure~\ref{fig:main-output-prompts} is appended to the user content
according to the answer schema.

\subsection{Answer Matching and Scoring}
\label{app:prompts-scoring}

\textbf{Textual answer matching.} Multiple-choice answers must match the
reference option, ranking questions require the complete ordering to match,
and short free-text answers are compared after Unicode, case, whitespace,
punctuation, and chemical-typography normalization.

\textbf{Multiple acceptable answers.} Across OrganicBench, 106 problems, comprising 102 Reaction Prediction and 4 Route Completion problems, admit multiple chemically valid outcomes or structural representations, expanding into 212 complete acceptable answer sets. These cover distinct valid products (\textit{e.g.,} major byproducts, enantiomeric pairs when only relative stereochemistry is specified, and geometric $E/Z$ isomers), alternative intermediates or reagents, and equivalent representations (\textit{e.g.,} covalent metal-bonded vs.\ separated ionic forms, neutral vs.\ zwitterionic species, and tautomers).

The scorer supports independent alternatives at individual labels and
coupled answer groups that preserve cross-step consistency. Within each
group, it checks component completeness independently of output order.
When a problem requires multiple structures, predictions are matched to their designated references using the labels in the problem. Missing or additional structures make the answer incorrect. A prediction is correct if it fully matches any one complete acceptable answer set. Problems requiring both textual and structural answers receive credit only when all required components are correct.

\textbf{Molecular structure matching.} The scorer parses SMILES with
RDKit, strips redundant explicit hydrogens and atom-mapping indices, and
applies tautomer canonicalization by default. Four questions specifically
test tautomer distinctions and retain the original tautomer. Connectivity
matching requires agreement in atom identities, formal charges, atomic
connectivity, and bond orders. Exact matching additionally requires
all reference-specified tetrahedral chirality and double-bond geometry.
Unspecified stereocenters in the reference accept both unspecified
predictions and specific stereoisomers. Empty responses, truncated generations,
and unparsable SMILES are counted as incorrect.

\textbf{Molecular structure similarity.} We compute Tanimoto similarity using
2,048-bit Morgan fingerprints with radius 2. Within each problem, predicted
structures are matched one-to-one with their designated references. Let
$m_i$ and $n_i$ denote the numbers of reference and predicted structures for
problem $i$, respectively, and let $S_i$ denote the sum of Tanimoto
similarities over all matched pairs. The global similarity is
\[
T_{\mathrm{global}}=
\frac{2\sum_i S_i}{\sum_i m_i+\sum_i n_i}.
\]
For problems with multiple accepted answer sets, the score is computed against
each valid set and the highest score is retained. Unmatched or unparsable
structures contribute zero similarity but remain in the corresponding
structure counts.

\subsection{Human Expert Evaluation}
\label{app:human-eval}

For the human comparison in Table~\ref{tab:source-and-human}, we selected 50 problems stratified
by source and task. The subset includes 13 textbook, 20 competition, and
17 literature problems, comprising 11 Basic Principles, 29 Reaction Prediction,
and 10 Route Completion problems.

Two members of the Chinese Chemistry Olympiad National Training Squad solved
the problems independently without external retrieval. We compared their
answers with the image-input predictions of GPT-5.6 Sol, Gemini 3.1 Pro
Preview, and Claude Opus 5 on the same problems.

\subsection{ChemCrow Implementation}
\label{app:chemcrow-setup}

Following the official ChemCrow implementation~\citep{m2024augmenting}, we
evaluated Gemini 3.1 Pro Preview, DeepSeek-V4.1-Flash, and Qwen3.8-27B on all
1,204 problems with SMILES input. Each backbone had access to five standard
chemistry tools, \texttt{MolSimilarity}, \texttt{SMILES2Weight},
\texttt{FunctionalGroups}, \texttt{ReactionPredict}, and
\texttt{ReactionRetrosynthesis}. Appendix~\ref{app:chemcrow-results} reports
accuracy and tool usage.

\Needspace{15\baselineskip}
\section{Additional Experimental Results}
\label{app:additional-results}

\newcommand{\AppendixResultsStyle}{\small
  \linespread{0.95}\selectfont
  \setlength{\tabcolsep}{2pt}\setlength{\arrayrulewidth}{0.3pt}\setlength{\extrarowheight}{0pt}\renewcommand{\arraystretch}{1.20}}

\subsection{Run-to-Run Standard Deviation}
\label{app:full-results}

\begin{table}[!htbp]
  \centering
  \setlength{\abovecaptionskip}{3pt}
  \setlength{\belowcaptionskip}{3pt}
  \caption{\textbf{Run-to-run variation in accuracy.} Each entry is the sample standard deviation (\%) across three runs. The input icons follow Table~\ref{tab:main_results}.}
  \label{tab:full-results-std}
  \definecolor{StdRule}{RGB}{190,198,205}
  \definecolor{StdStrong}{RGB}{77,91,105}
  \definecolor{StdIconGray}{gray}{0.45}
  \newcommand{\StdImg}{\textcolor{StdIconGray}{\faImage}}
  \newcommand{\StdSMI}{\textcolor{StdIconGray}{\faCode}}
  \newcommand{\StdGra}{\textcolor{StdIconGray}{\faProjectDiagram}}
  \AppendixResultsStyle
  \arrayrulecolor{StdRule}
  \begin{tabularx}{\textwidth}{@{}
  >{\centering\arraybackslash}m{0.22\textwidth}|
  *{3}{>{\centering\arraybackslash}X}|
  *{3}{>{\centering\arraybackslash}X}|
  *{3}{>{\centering\arraybackslash}X}|
  *{3}{>{\centering\arraybackslash}X}@{}}
  \arrayrulecolor{StdStrong}\specialrule{0.8pt}{0pt}{0pt}\arrayrulecolor{StdRule}
  \multirow{2}{=}{\centering\bfseries Model}
  & \multicolumn{3}{c|}{\textbf{Basic Principles}}
  & \multicolumn{3}{c|}{\textbf{Reaction Prediction}}
  & \multicolumn{3}{c|}{\textbf{Route Completion}}
  & \multicolumn{3}{c@{}}{\textbf{Overall}} \\
  \cline{2-13}
  & \StdImg & \StdSMI & \StdGra
  & \StdImg & \StdSMI & \StdGra
  & \StdImg & \StdSMI & \StdGra
  & \StdImg & \StdSMI & \StdGra \\
  \arrayrulecolor{StdStrong}\specialrule{0.5pt}{0pt}{0pt}\arrayrulecolor{StdRule}
  \multicolumn{13}{@{}c@{}}{\bfseries\itshape Proprietary Models} \\
  \arrayrulecolor{StdStrong}\specialrule{0.5pt}{0pt}{0pt}\arrayrulecolor{StdRule}
  Claude Opus 5
  & 6.11 & 6.34 & 4.75 & 1.79 & 0.88 & 2.87 & 2.46 & 2.46 & 2.46 & 2.42 & 1.92 & 3.10 \\
  \specialrule{0.3pt}{0pt}{0pt}
  Gemini 3.1 Pro Preview
  & 1.15 & 1.04 & 1.25 & 0.90 & 0.77 & 3.06 & 1.61 & 1.23 & 1.61 & 0.75 & 0.51 & 2.22 \\
  \specialrule{0.3pt}{0pt}{0pt}
  GPT-5.6 Sol
  & 1.99 & 2.74 & 1.32 & 0.80 & 1.72 & 1.01 & 0.47 & 2.46 & 1.68 & 0.27 & 1.95 & 0.67 \\
  \specialrule{0.3pt}{0pt}{0pt}
  Qwen3.8-Max
  & 1.04 & \textemdash & \textemdash & 1.06 & \textemdash & \textemdash & 0.81 & \textemdash & \textemdash & 0.87 & \textemdash & \textemdash \\
  \arrayrulecolor{StdStrong}\specialrule{0.5pt}{0pt}{0pt}\arrayrulecolor{StdRule}
  \multicolumn{13}{@{}c@{}}{\bfseries\itshape Open-Source Models} \\
  \arrayrulecolor{StdStrong}\specialrule{0.5pt}{0pt}{0pt}\arrayrulecolor{StdRule}
  Qwen3.8-27B
  & 1.32 & 0.50 & 1.32 & 0.63 & 0.39 & 0.74 & 1.68 & 1.23 & 1.68 & 0.53 & 0.21 & 0.50 \\
  \multicolumn{1}{r|}{\itshape -without thinking}
  & 1.25 & 0.76 & 0.00 & 0.11 & 0.07 & 0.00 & 0.00 & 0.00 & 0.00 & 0.25 & 0.10 & 0.00 \\
  \specialrule{0.3pt}{0pt}{0pt}
  Qwen3.8-Flash-Next
  & 1.32 & 0.76 & 2.74 & 0.81 & 0.52 & 0.37 & 1.86 & 1.68 & 2.46 & 0.91 & 0.58 & 0.17 \\
  \multicolumn{1}{r|}{\itshape -without thinking}
  & 1.79 & 0.86 & 1.00 & 0.11 & 0.24 & 0.07 & 0.00 & 0.00 & 0.00 & 0.25 & 0.05 & 0.21 \\
  \specialrule{0.3pt}{0pt}{0pt}
  Qwen3.5-27B
  & 2.30 & 0.76 & 1.99 & 1.06 & 0.43 & 0.26 & 0.47 & 2.46 & 0.47 & 1.10 & 0.66 & 0.46 \\
  \multicolumn{1}{r|}{\itshape -without thinking}
  & 5.48 & 0.86 & 0.00 & 0.00 & 0.11 & 0.00 & 0.47 & 0.00 & 0.00 & 0.94 & 0.08 & 0.00 \\
  \specialrule{0.3pt}{0pt}{0pt}
  Qwen3.5-122B-A10B
  & 3.04 & 3.39 & 1.60 & 0.70 & 0.99 & 1.08 & 0.81 & 0.93 & 2.83 & 0.08 & 0.81 & 0.94 \\
  \multicolumn{1}{r|}{\itshape -without thinking}
  & 5.27 & 0.76 & 0.00 & 0.37 & 0.07 & 0.00 & 0.47 & 0.00 & 0.00 & 0.75 & 0.17 & 0.00 \\
  \specialrule{0.3pt}{0pt}{0pt}
  Gemma 4 31B IT
  & 1.88 & 1.15 & 4.35 & 0.51 & 0.17 & 0.30 & 0.81 & 0.47 & 0.81 & 0.58 & 0.36 & 0.84 \\
  \multicolumn{1}{r|}{\itshape -without thinking}
  & 0.50 & 0.29 & 0.76 & 0.11 & 0.13 & 0.07 & 0.00 & 0.00 & 0.00 & 0.00 & 0.08 & 0.10 \\
  \specialrule{0.3pt}{0pt}{0pt}
  Kimi-K3.1-Pro
  & 0.50 & 2.63 & 1.88
  & 0.90 & 0.82 & 1.03
  & 2.42 & 0.47 & 4.91
  & 0.79 & 0.92 & 1.48 \\
  \specialrule{0.3pt}{0pt}{0pt}
  DeepSeek-V4.1-Flash
  & \textemdash & 2.17 & 5.61
  & \textemdash & 0.76 & 1.43
  & \textemdash & 2.91 & 1.68
  & \textemdash & 0.51 & 0.22 \\
  \specialrule{0.3pt}{0pt}{0pt}
  DeepSeek-V4-Pro
  & \textemdash & 2.59 & 0.29
  & \textemdash & 0.69 & 1.63
  & \textemdash & 1.68 & 0.47
  & \textemdash & 0.96 & 1.17 \\
  \specialrule{0.3pt}{0pt}{0pt}
  GLM-5.3
  & \textemdash & 3.31 & \textemdash & \textemdash & 2.36 & \textemdash & \textemdash & 1.23 & \textemdash & \textemdash & 1.55 & \textemdash \\
  \arrayrulecolor{StdStrong}\specialrule{0.5pt}{0pt}{0pt}\arrayrulecolor{StdRule}
  \multicolumn{13}{@{}c@{}}{\bfseries\itshape Chemistry-Specialized Models} \\
  \arrayrulecolor{StdStrong}\specialrule{0.5pt}{0pt}{0pt}\arrayrulecolor{StdRule}
  ChemDFM-v2.0-14B
  & \textemdash & 0.76 & 0.57
  & \textemdash & 0.07 & 0.07
  & \textemdash & 0.00 & 0.00
  & \textemdash & 0.17 & 0.08 \\
  \specialrule{0.3pt}{0pt}{0pt}
  ChemDFM-R-14B
  & \textemdash & 1.04 & 1.52
  & \textemdash & 0.11 & 0.00
  & \textemdash & 0.00 & 0.00
  & \textemdash & 0.21 & 0.25 \\
  \specialrule{0.3pt}{0pt}{0pt}
  Chem-R-8B
  & \textemdash & 1.52 & 0.86
  & \textemdash & 0.00 & 0.00
  & \textemdash & 0.00 & 0.00
  & \textemdash & 0.25 & 0.14 \\
  \specialrule{0.3pt}{0pt}{0pt}
  ChemSpark
  & \textemdash & 0.29 & \textemdash
  & \textemdash & 0.07 & \textemdash
  & \textemdash & 0.00 & \textemdash
  & \textemdash & 0.08 & \textemdash \\
  \specialrule{0.3pt}{0pt}{0pt}
  ether0
  & \textemdash & 0.29 & \textemdash
  & \textemdash & 0.23 & \textemdash
  & \textemdash & 0.00 & \textemdash
  & \textemdash & 0.17 & \textemdash \\
  \arrayrulecolor{StdStrong}\specialrule{0.8pt}{0pt}{0pt}
  \end{tabularx}
  \arrayrulecolor{black}
\end{table}

\FloatBarrier

\Needspace{39\baselineskip}
\subsection{Structure-Level Evaluation}
\label{app:structure-evaluation}

Table~\ref{tab:main-structure-metrics} compares structural predictions across
input modalities. The 1,010 problems with structural reference answers comprise
8 Basic Principles, 878 Reaction Prediction, and 124 Route Completion problems.
Failed requests and truncated generations count as incorrect for task accuracy
and leave both structural judgments undefined. Within each run, connectivity
and exact-match accuracy use the same set of problems with recorded judgments,
counting each problem once. The denominator can therefore vary across models
and runs. We compute global Tanimoto similarity within each run as defined in
Appendix~\ref{app:prompts-scoring}. We report the mean of each metric
across three runs.

\begin{table}[!htbp]
  \centering
  \setlength{\abovecaptionskip}{3pt}
  \setlength{\belowcaptionskip}{3pt}
  \caption{\textbf{Structural prediction by input modality.} We report connectivity and exact-match accuracy (\%) and Tanimoto similarity ($0$--$1$). For models with two reasoning modes, we report results with thinking enabled. Input icons follow Table~\ref{tab:main_results}.}

  \label{tab:main-structure-metrics}
  \definecolor{StructRule}{RGB}{190,198,205}
  \definecolor{StructStrong}{RGB}{77,91,105}
  \AppendixResultsStyle
  \arrayrulecolor{StructRule}
  \begin{tabularx}{\textwidth}{@{}
  >{\centering\arraybackslash}m{0.22\textwidth}|
  *{3}{>{\centering\arraybackslash}X}|
  *{3}{>{\centering\arraybackslash}X}|
  *{3}{>{\centering\arraybackslash}X}@{}}
  \arrayrulecolor{StructStrong}\specialrule{0.8pt}{0pt}{0pt}\arrayrulecolor{StructRule}
  \multirow{2}{=}{\centering\bfseries Model}
  & \multicolumn{3}{c|}{\textbf{Connectivity Acc.}}
  & \multicolumn{3}{c|}{\textbf{Exact-match Acc.}}
  & \multicolumn{3}{c@{}}{\textbf{Tanimoto Similarity}} \\
  \cline{2-10}
  & \IcoImg & \IcoSMI & \IcoGra
  & \IcoImg & \IcoSMI & \IcoGra
  & \IcoImg & \IcoSMI & \IcoGra \\
  \arrayrulecolor{StructStrong}\specialrule{0.5pt}{0pt}{0pt}\arrayrulecolor{StructRule}
  \multicolumn{10}{@{}c@{}}{\bfseries\itshape Proprietary Models} \\
  \arrayrulecolor{StructStrong}\specialrule{0.5pt}{0pt}{0pt}\arrayrulecolor{StructRule}
Claude Opus 5
  & 41.74 & 45.77 & 41.90 & 36.00 & 40.29 & 37.12 & 0.667 & 0.702 & 0.654 \\
  \specialrule{0.3pt}{0pt}{0pt}
Gemini 3.1 Pro Preview
  & 44.83 & 46.42 & 43.56 & 35.66 & 38.45 & 34.00 & 0.690 & 0.725 & 0.709 \\
  \specialrule{0.3pt}{0pt}{0pt}
GPT-5.6 Sol
  & 36.70 & 38.97 & 40.75 & 30.76 & 33.16 & 32.77 & 0.673 & 0.665 & 0.707 \\
  \specialrule{0.3pt}{0pt}{0pt}
Qwen3.8-Max
  & 30.41 & \textemdash & \textemdash & 25.46 & \textemdash & \textemdash & 0.547 & \textemdash & \textemdash \\
  \arrayrulecolor{StructStrong}\specialrule{0.5pt}{0pt}{0pt}\arrayrulecolor{StructRule}
  \multicolumn{10}{@{}c@{}}{\bfseries\itshape Open-Source Models} \\
  \arrayrulecolor{StructStrong}\specialrule{0.5pt}{0pt}{0pt}\arrayrulecolor{StructRule}
Qwen3.8-27B
  & 11.93 & 18.91 & 19.05 & 10.64 & 17.34 & 16.61 & 0.372 & 0.469 & 0.439 \\
  \specialrule{0.3pt}{0pt}{0pt}
Qwen3.8-Flash-Next
  & 20.67 & 26.01 & 25.17 & 18.14 & 23.24 & 21.95 & 0.478 & 0.567 & 0.538 \\
  \specialrule{0.3pt}{0pt}{0pt}
Qwen3.5-27B
  & 14.40 & 13.97 & 12.77 & 12.69 & 12.60 & 10.88 & 0.358 & 0.335 & 0.319 \\
  \specialrule{0.3pt}{0pt}{0pt}
Qwen3.5-122B-A10B
  & 17.37 & 15.30 & 13.91 & 14.72 & 13.67 & 12.03 & 0.389 & 0.357 & 0.327 \\
  \specialrule{0.3pt}{0pt}{0pt}
Gemma 4 31B IT
  & 12.42 & 11.99 & 10.92 & 11.17 & 10.84 & 9.77 & 0.267 & 0.289 & 0.245 \\
  \specialrule{0.3pt}{0pt}{0pt}
  Kimi-K3.1-Pro
  & 38.64 & 38.60 & 36.41
  & 31.60 & 32.93 & 29.55
  & 0.664 & 0.676 & 0.660 \\
  \specialrule{0.3pt}{0pt}{0pt}
  DeepSeek-V4.1-Flash
  & \textemdash & 33.76 & 27.20
  & \textemdash & 30.26 & 23.46
  & \textemdash & 0.631 & 0.519 \\
  \specialrule{0.3pt}{0pt}{0pt}
  DeepSeek-V4-Pro
  & \textemdash & 36.27 & 35.06
  & \textemdash & 33.17 & 30.93
  & \textemdash & 0.540 & 0.527 \\
  \specialrule{0.3pt}{0pt}{0pt}
  GLM-5.3
  & \textemdash & 39.57 & \textemdash & \textemdash & 35.79 & \textemdash & \textemdash & 0.497 & \textemdash \\
  \arrayrulecolor{StructStrong}\specialrule{0.5pt}{0pt}{0pt}\arrayrulecolor{StructRule}
  \multicolumn{10}{@{}c@{}}{\bfseries\itshape Chemistry-Specialized Models} \\
  \arrayrulecolor{StructStrong}\specialrule{0.5pt}{0pt}{0pt}\arrayrulecolor{StructRule}
  ChemDFM-v2.0-14B
  & \textemdash & 1.03 & 0.03
  & \textemdash & 0.93 & 0.03
  & \textemdash & 0.224 & 0.107 \\
  \specialrule{0.3pt}{0pt}{0pt}
  ChemDFM-R-14B
  & \textemdash & 0.40 & 0.00
  & \textemdash & 0.30 & 0.00
  & \textemdash & 0.133 & 0.046 \\
  \specialrule{0.3pt}{0pt}{0pt}
  Chem-R-8B
  & \textemdash & 0.00 & 0.00
  & \textemdash & 0.00 & 0.00
  & \textemdash & 0.011 & 0.001 \\
  \specialrule{0.3pt}{0pt}{0pt}
  ChemSpark
  & \textemdash & 0.24 & \textemdash
  & \textemdash & 0.24 & \textemdash
  & \textemdash & 0.135 & \textemdash \\
  \specialrule{0.3pt}{0pt}{0pt}
  ether0
  & \textemdash & 2.35 & \textemdash
  & \textemdash & 1.99 & \textemdash
  & \textemdash & 0.139 & \textemdash \\
  \arrayrulecolor{StructStrong}\specialrule{0.8pt}{0pt}{0pt}
  \end{tabularx}
  \arrayrulecolor{black}
\end{table}

Across all evaluated input modalities, general-purpose models achieve higher
connectivity accuracy than exact-match accuracy. This gap measures how often
these models recover the connectivity but miss at least one stereochemical
feature specified in the reference.

\FloatBarrier

\Needspace{37\baselineskip}
\subsection{Performance by Problem Source}
\label{app:source-breakdown}

Across input modalities, models achieve higher accuracy on textbook and
competition problems than on literature problems (Table~\ref{tab:source-breakdown}).

\begin{table}[!htbp]
  \centering
  \setlength{\abovecaptionskip}{3pt}
  \setlength{\belowcaptionskip}{3pt}
  \caption{Full-benchmark accuracy (\%) by problem source and input modality on all 1,204 problems.}
  \label{tab:source-breakdown}
  \definecolor{SourceRule}{RGB}{190,198,205}
  \definecolor{SourceStrong}{RGB}{77,91,105}
  \definecolor{SourceIconGray}{gray}{0.45}
  \newcommand{\SourceImg}{\textcolor{SourceIconGray}{\faImage}}
  \newcommand{\SourceSMI}{\textcolor{SourceIconGray}{\faCode}}
  \newcommand{\SourceGra}{\textcolor{SourceIconGray}{\faProjectDiagram}}
  \AppendixResultsStyle
  \arrayrulecolor{SourceRule}
  \begin{tabularx}{\textwidth}{@{}
  >{\centering\arraybackslash}m{0.22\textwidth}|
  *{3}{>{\centering\arraybackslash}X}|
  *{3}{>{\centering\arraybackslash}X}|
  *{3}{>{\centering\arraybackslash}X}@{}}
  \arrayrulecolor{SourceStrong}\specialrule{0.8pt}{0pt}{0pt}\arrayrulecolor{SourceRule}
  \multirow{2}{=}{\centering\bfseries Model}
  & \multicolumn{3}{c|}{\textbf{Textbook (346)}}
  & \multicolumn{3}{c|}{\textbf{Competition (400)}}
  & \multicolumn{3}{c@{}}{\textbf{Literature (458)}} \\
  \cline{2-10}
  & \SourceImg & \SourceSMI & \SourceGra
  & \SourceImg & \SourceSMI & \SourceGra
  & \SourceImg & \SourceSMI & \SourceGra \\
  \arrayrulecolor{SourceStrong}\specialrule{0.5pt}{0pt}{0pt}\arrayrulecolor{SourceRule}
  \multicolumn{10}{@{}c@{}}{\bfseries\itshape Proprietary Models} \\
  \arrayrulecolor{SourceStrong}\specialrule{0.5pt}{0pt}{0pt}\arrayrulecolor{SourceRule}
  Claude Opus 5
& 51.93 & 59.63 & 54.82
& 57.83 & 59.25 & 57.25
& \textbf{14.34} & \textbf{16.67} & \textbf{13.46} \\
  \specialrule{0.3pt}{0pt}{0pt}
  Gemini 3.1 Pro Preview
& \textbf{57.80} & \textbf{63.20} & \textbf{56.84}
& \textbf{58.17} & \textbf{60.92} & \textbf{58.50}
& 12.01 & 13.97 & 11.57 \\
  \specialrule{0.3pt}{0pt}{0pt}
  GPT-5.6 Sol
& 51.93 & 53.66 & 55.30
& 55.67 & 54.50 & 56.42
& 7.93 & 9.39 & 9.68 \\
  \specialrule{0.3pt}{0pt}{0pt}
  Qwen3.8-Max
& 46.24 & \textemdash & \textemdash
& 48.83 & \textemdash & \textemdash
& 6.19 & \textemdash & \textemdash \\
    \arrayrulecolor{SourceStrong}\specialrule{0.5pt}{0pt}{0pt}\arrayrulecolor{SourceRule}
  \multicolumn{10}{@{}c@{}}{\bfseries\itshape Open-Source Models} \\
  \arrayrulecolor{SourceStrong}\specialrule{0.5pt}{0pt}{0pt}\arrayrulecolor{SourceRule}
  Qwen3.8-27B
& 25.24 & 35.26 & 33.72
& 32.58 & 40.25 & 40.00
& 0.66 & 1.60 & 1.31 \\
  \multicolumn{1}{r|}{\itshape -without thinking}
& 8.67 & 6.45 & 5.49
& 17.42 & 15.58 & 15.75
& 0.00 & 0.00 & 0.00 \\
  \specialrule{0.3pt}{0pt}{0pt}
  Qwen3.8-Flash-Next
& 36.90 & 45.18 & 44.32
& 42.00 & 47.25 & 46.08
& 2.77 & 2.77 & 2.18 \\
  \multicolumn{1}{r|}{\itshape -without thinking}
& 14.07 & 13.49 & 6.74
& 19.25 & 20.08 & 19.58
& 0.29 & 0.15 & 0.00 \\
  \specialrule{0.3pt}{0pt}{0pt}
  Qwen3.5-27B
& 27.55 & 26.78 & 23.41
& 31.83 & 31.50 & 32.33
& 0.73 & 0.29 & 0.58 \\
  \multicolumn{1}{r|}{\itshape -without thinking}
& 7.80 & 6.74 & 5.20
& 17.75 & 17.92 & 15.00
& 0.00 & 0.00 & 0.00 \\
  \specialrule{0.3pt}{0pt}{0pt}
  Qwen3.5-122B-A10B
& 31.79 & 29.87 & 25.14
& 31.75 & 32.33 & 31.92
& 0.66 & 0.36 & 0.07 \\
  \multicolumn{1}{r|}{\itshape -without thinking}
& 9.83 & 9.44 & 4.91
& 19.75 & 19.83 & 18.25
& 0.00 & 0.00 & 0.00 \\
  \specialrule{0.3pt}{0pt}{0pt}
  Gemma 4 31B IT
& 21.39 & 22.45 & 18.50
& 29.08 & 27.58 & 27.08
& 0.15 & 0.22 & 0.29 \\
  \multicolumn{1}{r|}{\itshape -without thinking}
& 9.34 & 6.94 & 5.49
& 17.75 & 18.08 & 12.58
& 0.15 & 0.36 & 0.00 \\
  \specialrule{0.3pt}{0pt}{0pt}
  Kimi-K3.1-Pro
& \textbf{51.16} & \textbf{54.91} & \textbf{51.54}
& \textbf{54.42} & \textbf{56.33} & \textbf{53.58}
& \textbf{10.55} & \textbf{9.02} & \textbf{7.57} \\

\specialrule{0.3pt}{0pt}{0pt}
  DeepSeek-V4.1-Flash
& \textemdash & 52.70 & 22.83
& \textemdash & 55.17 & 47.33
& \textemdash & 7.28 & 5.82 \\
  \specialrule{0.3pt}{0pt}{0pt}
  DeepSeek-V4-Pro
& \textemdash & 47.88 & 46.44
& \textemdash & 50.08 & 46.58
& \textemdash & 5.31 & 5.24 \\
  \specialrule{0.3pt}{0pt}{0pt}
  GLM-5.3
& \textemdash & 44.99 & \textemdash
& \textemdash & 46.33 & \textemdash
& \textemdash & 4.59 & \textemdash \\
  \arrayrulecolor{SourceStrong}\specialrule{0.5pt}{0pt}{0pt}\arrayrulecolor{SourceRule}
  \multicolumn{10}{@{}c@{}}{\bfseries\itshape Chemistry-Specialized Models} \\
  \arrayrulecolor{SourceStrong}\specialrule{0.5pt}{0pt}{0pt}\arrayrulecolor{SourceRule}
  ChemDFM-v2.0-14B
  & \textemdash & \textbf{3.76} & 0.87
  & \textemdash & 9.67 & \textbf{12.00}
  & \textemdash & 0.00 & 0.00 \\
  \specialrule{0.3pt}{0pt}{0pt}
  ChemDFM-R-14B
  & \textemdash & 2.22 & \textbf{1.35}
  & \textemdash & 8.75 & 10.50
  & \textemdash & 0.00 & 0.00 \\
  \specialrule{0.3pt}{0pt}{0pt}
  Chem-R-8B
  & \textemdash & 0.87 & 0.48
  & \textemdash & 4.83 & 4.08
  & \textemdash & 0.00 & 0.00 \\
  \specialrule{0.3pt}{0pt}{0pt}
  ChemSpark
  & \textemdash & 2.60 & \textemdash
  & \textemdash & \textbf{9.75} & \textemdash
  & \textemdash & 0.00 & \textemdash \\
  \specialrule{0.3pt}{0pt}{0pt}
  ether0
  & \textemdash & 2.89 & \textemdash
  & \textemdash & 0.58 & \textemdash
  & \textemdash & 0.00 & \textemdash \\
  \arrayrulecolor{SourceStrong}\specialrule{0.8pt}{0pt}{0pt}
  \end{tabularx}
  \arrayrulecolor{black}
\end{table}

\FloatBarrier

\subsection{ChemCrow Evaluation}
\label{app:chemcrow-results}

In Table~\ref{tab:chemcrow-results}, \emph{tool usage rate} is the percentage
of the 1,204 problems for which the agent calls at least one tool.
The \emph{total calls} column sums all tool invocations, including repeated
calls on the same problem.

All three backbones use the tools and achieve lower overall accuracy with
ChemCrow. Their reasoning traces show how
inaccurate reaction and retrosynthesis predictions can mislead models on
complex substrates and non-routine literature conditions.

\begin{table}[!htbp]
  \centering
  \caption{Accuracy (\%) and tool usage with and without ChemCrow on SMILES inputs.}
  \label{tab:chemcrow-results}
  \small
  \setlength{\tabcolsep}{10pt}
  \renewcommand{\arraystretch}{1.1}
  \resizebox{\textwidth}{!}{\begin{tabular}{@{}l cc cccc@{}}
    \toprule
    Backbone and Setting & \shortstack{Tool Usage\\Rate} & \shortstack{Total\\Calls} & \shortstack{Basic\\Principles} & \shortstack{Reaction\\Prediction} & \shortstack{Route\\Completion} & \shortstack{Overall\\Acc.} \\
    \midrule
    Gemini 3.1 Pro Preview & \textemdash & \textemdash & \textbf{73.80} & \textbf{38.60} & \textbf{31.18} & \textbf{43.72} \\
    \quad \textit{+ ChemCrow} & 67.94\% & 1,295 & 70.15 & 33.90 & 26.61 & 39.20 \\
    DeepSeek-V4.1-Flash & \textemdash & \textemdash & \textbf{71.14} & \textbf{28.59} & \textbf{33.87} & \textbf{36.24} \\
    \quad \textit{+ ChemCrow} & 86.63\% & 9,527 & 65.17 & 24.91 & 30.65 & 32.23 \\
    Qwen3.8-27B & \textemdash & \textemdash & \textbf{62.19} & \textbf{16.61} & \textbf{15.59} & \textbf{24.11} \\
    \quad \textit{+ ChemCrow} & 49.58\% & 2,304 & 45.27 & 10.13 & 4.03 & 15.37 \\
    \bottomrule
  \end{tabular}}
\end{table}

\FloatBarrier

\section{Error Analysis}
\label{app:error-analysis}

\subsection{Error Definitions}
\label{app:error-definitions}

A single response may receive multiple error labels when independent failures
co-occur. We distinguish reaction-type errors (incorrect transformations),
reaction-site errors (correct transformations applied at the wrong site),
structure-generation errors, stereochemistry errors, and answer errors
(omitted or redundant structures).

Structure-generation errors include
shifts in substituent positions outside the intended transformation center,
changes to otherwise preserved ring systems, alterations to unrelated
connectivity, and invalid SMILES, provided that the intended reaction remains
identifiable. A stereochemistry label is assigned only when the underlying
molecular connectivity is otherwise correct.

\subsection{Automatic Attribution and Expert Verification}
\label{app:attribution}

\textbf{Automated initial attribution.}
We apply a deterministic two-stage procedure to every incorrect open-ended
response.

In the first, high-confidence stage, an unparsable predicted SMILES
is labeled as a structure-generation error. If the molecular skeleton matches
the reference but the stereochemical comparison fails, the response is labeled
as a stereochemistry error. We also compare the number of predicted structures
with the numbers permitted by all complete acceptable reference answer sets. A
prediction below the minimum permitted count is labeled as answer omission,
whereas one above the maximum is labeled as answer redundancy. Counts inside
the acceptable range receive neither count-based label.

In the second stage, we examine the lowest-index aligned predicted--reference
pair for which both the skeleton and stereochemistry are incorrect. Molecular
formulae are computed after adding hydrogens, and total formal charge is
compared separately. Equal elemental composition and equal charge produce an
initial reaction-site label: this indicates a formula-preserving prediction
consistent with applying the intended transformation at the wrong center. If
the charge is unchanged and the sole compositional difference is the insertion
or deletion of one $\mathrm{CH_2}$ unit, the initial label is
structure-generation, reflecting the common accidental addition or loss of a
carbon in drawing the product. Other formula or charge changes are initially
assigned to reaction type. If no fully incorrect aligned pair is available, a
skeleton-correct but stereochemistry-incorrect pair receives the
stereochemistry label; otherwise the conservative fallback is reaction type.
Choice questions and responses without a resolvable structural alignment are
not assigned a formula-based label automatically.

\textbf{Expert verification criteria.}
Chemistry experts review every response that the automatic procedure flags
as a reaction-site or structure-generation error. They retain a reaction-site
label when the model applies the correct transformation at the wrong site.
They retain a structure-generation label when the intended transformation
agrees with the reference but the product representation is invalid or alters
an unrelated part of the molecule. The final statistics incorporate these
expert corrections to the automatically assigned labels.
Appendix~\ref{app:chemical-validation} describes the annotation and review procedures.
Reviewers use separate interfaces to assign error labels (Figure~\ref{fig:annotation-error-review}(a))
and to assess structure-generation errors (Figure~\ref{fig:annotation-error-review}(b)).

Figure~\ref{fig:reasoning-diagnostics} (left) shows the distribution of error
labels assigned to incorrect open-ended responses from the first evaluation
run with image inputs. We group omissions and redundant answers under
answer errors. Each response contributes one count to each assigned category.
For each model, a category's share is its count divided by the total count
across all five categories. For example, reaction-type errors account for
386 of the 776 labels assigned to Gemini 3.1 Pro Preview's responses (49.74\%).

\section{Process-Level Analysis}
\label{app:process-experiments}

\subsection{Molecular Perception}
\label{app:ocsr}

We sample 250 questions stratified by task (seed 20260920). We restrict
the sample to questions with renderable input structures and reference
SMILES. The sample comprises 41 Basic Principles, 183 Reaction Prediction,
and 26 Route Completion questions.

The 250 questions contain 499 molecular structures. For each structure,
the model receives one rendered image and the prompts in
Figure~\ref{fig:ocsr-prompts} and returns a SMILES string. Qwen models
use thinking with a 32,768-token limit, while GPT-5.6 Sol uses high reasoning
with a 100,000-token limit. Requests are independent and decoding temperature
is zero where exposed by the serving interface. We evaluate connectivity
and exact match as defined in Appendix~\ref{app:prompts-scoring}.

\subsection{Chemical Knowledge and Application}
\label{app:knowledge-probes}

\subsubsection{Knowledge Probe Construction and Coverage}
\label{app:probe-construction}

The probe set is generated from 250 source reactions: 150 reactions with an
existing mechanism annotation and 100 literature reactions with annotated
intermediates. It contains 776 four-option multiple-choice questions. Gemini
3.1 Pro Preview receives the original reaction together with answer-conditioned
reaction knowledge and generates pathway-specific probes with one correct
option. The frozen sample uses seed 42. Simple random sampling is used for the
first pool, and DOI-proportional largest-remainder allocation for the second.
The probes are reviewed before evaluation; all 250 source reactions are
retained. In Figure~\ref{fig:probe-generation-prompts}, we reproduce the full
prompts used to generate the probes, including instructions to prevent
answer leakage between questions.

Each generated probe is evaluated independently using the original reaction
as context and the prompts in Figure~\ref{fig:probe-evaluation-prompts}.
Subquestion accuracy measures individual probe answers, while question-level
accuracy requires every probe associated with the same source reaction to be
answered correctly. Comparing these scores with product-prediction accuracy
allows us to distinguish missing chemical knowledge from failure to apply
known principles to a specific structure. These probes have a 25\% chance
baseline and may supply stronger cues than free-form prediction.

\textbf{Pathway coverage.} Across 60 reaction prediction problems, chemistry
experts identified 203 of the 232 annotated steps as key mechanistic steps.
The 183 associated knowledge probes directly cover 180 of these 203 key
steps (88.67\%).

\subsubsection{Open-Ended Knowledge Verification}
\label{app:open-ended-probes}

We converted 546 multiple-choice probes into free-response questions and
graded the answers with the help of chemistry experts.
In Table~\ref{tab:knowledge-probe-validations}(b), original reaction accuracy
is the percentage of the 243 distinct reactions underlying these probes
for which the model correctly predicts the products. Each reaction counts
once, using the model's first-run prediction with SMILES input.
Models achieve 66.67\%--82.97\% accuracy on the open-ended probes
and 16.46\%--29.22\% on the original reactions.

\Needspace{18\baselineskip}
\subsubsection{Knowledge Application}
\label{app:knowledge-hints}

\textbf{Utility of QA-derived knowledge.} We converted the 183 question--answer pairs into declarative statements
and supplied them as auxiliary context on the same 60 problems.
For each model, we report mean accuracy over three independent runs per
condition (180 predictions per condition).
With this additional context, reaction prediction accuracy rose from 61.67\% to 74.44\% for GPT-5.6 Sol, from 47.22\% to 62.22\% for Qwen3.8-Flash-Next, and from 37.22\% to 60.56\% for Qwen3.8-27B (Table~\ref{tab:knowledge-probe-validations}(a)). These gains indicate that all three models can apply the relevant principles when the prompt states them explicitly.

\begin{table}[!htbp]
  \centering
  \caption{\textbf{Testing the use and recall of reaction knowledge.} (a) Reaction prediction accuracy (\%) on 60 problems with and without statements derived from the probes. (b) Accuracy (\%) on 546 probes in two formats and on the corresponding reaction problems.}
  \label{tab:knowledge-probe-validations}
  \small
  \setlength{\tabcolsep}{6pt}
  \renewcommand{\arraystretch}{1.1}
  \begin{tabular*}{\textwidth}{@{\extracolsep{\fill}}l ccc@{}}
    \toprule
    \multicolumn{4}{c}{\textbf{(a) Utility of QA Knowledge on 60 Problems}} \\
    \midrule
    Model & Original Acc. & \multicolumn{2}{c}{With QA-Derived Knowledge} \\
    \midrule
    GPT-5.6 Sol & 61.67 & \multicolumn{2}{c}{\textbf{74.44}} \\
    Qwen3.8-Flash-Next & 47.22 & \multicolumn{2}{c}{\textbf{62.22}} \\
    Qwen3.8-27B & 37.22 & \multicolumn{2}{c}{\textbf{60.56}} \\
    \midrule
    \multicolumn{4}{c}{\textbf{(b) Format Ablation on 546 Probes}} \\
    \midrule
    Model & Multiple-Choice & Open-Ended & Original Reaction Acc. \\
    \midrule
    GPT-5.6 Sol & \textbf{94.51} & \textbf{82.97} & \textbf{29.22} \\
    Qwen3.8-Flash-Next & 90.84 & 70.33 & 23.05 \\
    Qwen3.8-27B & 85.53 & 66.67 & 16.46 \\
    \bottomrule
  \end{tabular*}
\end{table}

\FloatBarrier

\textbf{Reaction-knowledge hints.} Gemini 3.1 Pro Preview generates one 60--120-word hint per sampled reaction.
For the first source pool, private evidence comprises the question, reactants,
conditions, and an existing mechanism description. For the second, it
comprises the question, reactants, conditions, all annotated intermediates,
and final products.
In Figure~\ref{fig:knowledge-hint-prompts}, we present the shared system prompt,
both evidence-specific user templates, and the evaluation-time hint wrapper.
All other evaluation and scoring settings remain unchanged.

For each model, we compare accuracy with and without hints on the same
250 reactions, using the first SMILES run as the baseline.

\textbf{Ablation with reference-free general knowledge hints.}
To ensure that the gains from reaction hints do not stem from implicit pathway guidance conditioned on ground-truth intermediates, we sampled 64 reaction problems solved by Gemini 3.1 Pro Preview where other models struggled, and prompted Gemini 3.1 Pro Preview to generate stricter general hints using \textit{only} the original problem statements, without access to reference intermediates or products. These hints summarize only general reagent roles, reaction conditions, and broad transformation principles. In Table~\ref{tab:general-hint-ablation}, we show that reference-free general hints increase accuracy from 48.44\% to 75.00\% for GPT-5.6 Sol, from 26.56\% to 57.81\% for Qwen3.8-Flash-Next, and from 6.25\% to 56.25\% for Qwen3.8-27B. These results approach the performance of reference-conditioned hints and confirm that recalling known chemical principles during reasoning is a primary bottleneck.

\begin{table}[!htbp]
  \centering
  \caption{Reaction prediction accuracy (\%) on 64 challenging problems comparing the unassisted baseline, reference-free general knowledge hints, and reference-conditioned hints.}
  \label{tab:general-hint-ablation}
  \small
  \setlength{\tabcolsep}{8pt}
  \renewcommand{\arraystretch}{1.1}
  \resizebox{\textwidth}{!}{\begin{tabular}{@{}l cc cc cc@{}}
    \toprule
    \multirow{2}{*}{Model} & \multicolumn{2}{c}{\textbf{Original Problem}} & \multicolumn{2}{c}{\textbf{Reference-Free Hints}} & \multicolumn{2}{c}{\textbf{Reference-Conditioned Hints}} \\
    \cmidrule(lr){2-3} \cmidrule(lr){4-5} \cmidrule(lr){6-7}
    & Acc. (\%) & Correct out of 64 & Acc. (\%) & Correct out of 64 & Acc. (\%) & Correct out of 64 \\
    \midrule
    GPT-5.6 Sol        & 48.44 & 31 & 75.00 & 48 & \textbf{85.94} & 55 \\
    Qwen3.8-Flash-Next & 26.56 & 17 & 57.81 & 37 & \textbf{75.00} & 48 \\
    Qwen3.8-27B        & 6.25  & 4  & 56.25 & 36 & \textbf{67.19} & 43 \\
    \bottomrule
  \end{tabular}}
\end{table}

\FloatBarrier

\Needspace{20\baselineskip}
\subsection{Structure Transformation}
\label{app:transformation}

\textbf{Single-step prediction.} This experiment decomposes 201 reactions with annotated intermediates into 966
immediate structure transformations: 201 substrate-to-intermediate, 564
intermediate-to-intermediate, and 201 intermediate-to-product transitions.
For each transition, the model receives the current structure as SMILES and a
one-sentence description of the intended modification generated by GPT-5.6
Sol, and must predict only the next state. The reference set includes 36 final
steps with accepted alternative targets and 39 multicomponent steps.
Models may correctly perform the specified transformation while retaining
other components of the reaction mixture in their output. To assess the
transformation itself, we ignore extra components and award credit when
every component of any one accepted target matches a distinct predicted component.
For matched components, we use the connectivity and stereochemistry
criteria and Morgan fingerprints described in Appendix~\ref{app:prompts-scoring}.

\paragraph{Description generation.}
GPT-5.6 Sol receives the original reaction-scheme image together with the
source and annotated target SMILES as private evidence.
In Figure~\ref{fig:single-step-prompts}, we provide the complete description-generation
and single-step prediction prompts.
Evaluations use a
64,000-token ceiling and 64 concurrent independent requests. GPT-5.6 Sol uses
high reasoning with no retries; the Qwen models use thinking and permit up to
three retries for transport or serving failures.

\paragraph{Normalized reaction progress.}
For Figure~\ref{fig:reasoning-diagnostics}~Right, the $L$ single-step tasks
associated with each source reaction are ordered by their annotated step
indices. The normalized progress of the $j$th task is
$p_j=100(j-1)/(L-1)$ for $L>1$, with $j\in\{1,\ldots,L\}$;
a single-step reaction is assigned 100\% progress.
Tasks are pooled across reactions into five intervals:
$[0,20)$, $[20,40)$, $[40,60)$, $[60,80)$, and $[80,100]$.
Each plotted point reports the percentage of tasks in that interval whose
predictions satisfy the exact-match criterion above, including failed
requests in the denominator as incorrect predictions. Points are placed at
the interval midpoints (10, 30, 50, 70, and 90\%) and connected without
smoothing. Progress denotes relative position in the annotated pathway.
The final interval contains 255 steps, comprising all 201 intermediate-to-product
transitions and 54 intermediate-to-intermediate transitions.

\textbf{Human expert validation and instruction-granularity ablation.}
To examine whether single-step transformation errors reflect ambiguity in the concise one-sentence descriptions rather than execution failures, we extracted all 41 annotated transformation steps from 9 problems in the 50-problem human baseline subset in Table~\ref{tab:source-and-human}. Two human chemistry experts predicted the immediate product for each step using the original single-step prompts, while models were evaluated under both the original prompts and newly constructed instructions that explicitly specify every bond formation, bond cleavage, and stereochemical change. In Table~\ref{tab:single-step-granularity}, we show that human experts make 81 correct predictions in 82 attempts using the original prompts, achieving 98.78\% accuracy, demonstrating that the chemical descriptions uniquely determine the target structures. While explicit bond-level instructions raise model accuracy, Qwen3.8-Flash-Next and Qwen3.8-27B still fail on 9.76\% and 19.51\% of the steps, respectively, confirming persistent difficulties in generating the specified molecular structures.

\begin{table}[!htbp]
  \centering
  \caption{\textbf{Effect of instruction detail on single-step prediction.} Models predict the product of each of 41 steps given either a chemical description or explicit instructions for changing bonds and stereochemistry. Two experts each complete the same steps using the descriptions.}
  \label{tab:single-step-granularity}
  \small
  \setlength{\tabcolsep}{16pt}
  \renewcommand{\arraystretch}{1.1}
  \resizebox{\textwidth}{!}{\begin{tabular}{@{}l cc cc@{}}
    \toprule
    \multirow{2}{*}{Subject} & \multicolumn{2}{c}{\textbf{Original Single-Step Prompt}} & \multicolumn{2}{c}{\textbf{Fully Specified Instruction}} \\
    \cmidrule(lr){2-3} \cmidrule(lr){4-5}
    & Acc. (\%) & Correct out of total & Acc. (\%) & Correct out of total \\
    \midrule
    GPT-5.6 Sol        & 68.29 & 28 of 41 & \textbf{100.00} & 41 of 41 \\
    Qwen3.8-Flash-Next & 60.98 & 25 of 41 & 90.24 & 37 of 41 \\
    Qwen3.8-27B        & 51.22 & 21 of 41 & 80.49 & 33 of 41 \\
    \textbf{Human Expert} & \textbf{98.78} & 81 of 82 & \textemdash & \textemdash \\
    \bottomrule
  \end{tabular}}
\end{table}

\FloatBarrier

\Needspace{19\baselineskip}
\subsection{Answer Generation}
\label{app:answer-generation}

We analyze Qwen3.8-Flash-Next's responses to all 879 Reaction Prediction
questions. The model receives SMILES inputs and is required to produce
two blocks in one pass.
The prompts in Figure~\ref{fig:answer-generation-prompts} request a structural
description followed by the final answer.
The run uses thinking, a 100,000-token ceiling, 64 concurrent independent
requests, and no retries. Parsing requires both blocks in the specified order
before the description and final structure are reviewed separately.

\textbf{Error classification.} We screen each incorrect answer using the first aligned
structure pair that fails both connectivity and exact match. Among parseable
pairs with equal formal charge, 41 differ by one $\mathrm{CH_2}$ unit and
92 have the same molecular formula and ring count. The 46 cases analyzed
comprise 19 invalid SMILES (41.3\%) and 27 manually reviewed cases
(23 from the first group and 4 from the second).
Of the 27 valid but incorrect structures, 8 are paired with correct modification descriptions
and are classified as structure-generation errors (29.6\% of the 27 cases);
the other 19 already contain incorrect descriptions and are classified as
reasoning errors (70.4\%). Thus, the
classification decision is based on whether the natural-language modification
description is correct before the final structure is generated. The interface
used to apply this criterion is shown in
Figure~\ref{fig:annotation-error-review}(b).

\section{Prompts}
\label{app:prompts}

\subsection{Main Evaluation}
\label{app:main-prompts}

\begin{figure}[H]
\centering
\begin{minipage}{\linewidth}
\textbf{Common system prompt.}
\begin{PromptFigureBox}[baselinestretch=0.90]
You are taking a chemistry benchmark. For every question, output only the final answer: no analysis, explanation, steps, Markdown, code fences, or extra text. Whenever a chemical structure is required, the only permitted representation is a valid isomeric SMILES string, with each complete structure enclosed separately in <s> and </s>. Do not substitute a drawing, molecular formula, IUPAC name, description, or any other notation for a structure. Follow the answer format stated at the end of the question exactly.
\end{PromptFigureBox}

\textbf{SMILES-input system suffix (appended verbatim).}
\begin{PromptFigureBox}[baselinestretch=0.90]
This question uses a mixed SMILES/JSON input format. An existing <s>...</s> span in the question represents a known chemical structure, with its isomeric SMILES inside the tags; it is question input, not an answer. Reactions are represented as compact JSON: nodes are reaction nodes, steps are reaction steps, from and to give the step direction, arrow_type gives the arrow type, and conditions lists the reaction conditions. Within a node array, label and formula give the compound label and molecular formula, respectively; the string unknown marks a structure to be determined, and an empty array [] means that no structure or text is displayed at that node. If an image appears directly at a structure position, no usable SMILES is available and the structure must be read from that image.
\end{PromptFigureBox}

\textbf{Molecular-graph-input system suffix (appended verbatim).}
\begin{PromptFigureBox}[baselinestretch=0.90]
This question uses a mixed molecular graph/JSON input format. A standalone known structure is enclosed in <molgraph>...</molgraph>; a known structure in a reaction node or condition is stored as {"molecule_graph":{...}}. Each molecular_graph contains total_formal_charge, components, atoms, and bonds. The atoms array records id, component, element, isotope, formal_charge, explicit_h, implicit_h, aromatic, radical_electrons, chiral_tag, and cip; aromatic states whether the atom is aromatic. Explicit H atoms written as separate SMILES atoms remain H nodes; hydrogens specified on bracket atoms are counted by explicit_h, while omitted hydrogens are counted by implicit_h. The bonds array records begin, end, bond_type, stereo, and stereo_atoms; bond_type AROMATIC marks an aromatic bond. The components array preserves dot-disconnected species and their charges without inventing ionic bonds, and total_formal_charge is the overall formal charge. In reaction JSON, unknown marks a structure to determine and [] means no displayed structure or text. An image directly at a structure position means no usable SMILES is available, so read that structure from the image.
\end{PromptFigureBox}
\end{minipage}
\caption{\textbf{System prompts for the main evaluation.} All three modalities share the first block. The SMILES and molecular graph versions append instructions for reading the corresponding encoding.}
\label{fig:main-system-prompts}
\end{figure}

\begin{figure}[H]
\centering
\begin{minipage}{\linewidth}
\textbf{Choice only.}
\begin{PromptFigureBox}
Answer format: output only the correct option letter; join multiple selections with commas and do not repeat the option text. Example: for 'What is the state of water at room temperature? A. solid B. liquid C. gas', answer only: B
\end{PromptFigureBox}

\textbf{Structure ranking.}
\begin{PromptFigureBox}
Answer format: output only the compact descending sequence joined by >; every structure in the sequence must be written as <s>valid isomeric SMILES</s>, with no explanation. Example: when sorting ethane and methane by decreasing relative molecular mass, answer only: <s>CC</s>><s>C</s>
\end{PromptFigureBox}

\textbf{Nonstructural ranking.}
\begin{PromptFigureBox}
Answer format: output only the compact descending sequence joined by >, with no explanation. Example: when sorting 3, 1, and 2 by decreasing numerical value, answer only: 3>2>1
\end{PromptFigureBox}

\textbf{Text only.}
\begin{PromptFigureBox}
Answer format: output only the requested term or conclusion; separate answers to different subquestions with semicolons. Example: if asked for the main mechanism of CH3Br reacting with OH-, answer only: SN2
\end{PromptFigureBox}

\textbf{Structures only.}
\begin{PromptFigureBox}
Answer format: represent every structure only as <s>valid isomeric SMILES</s>. Separate subquestions with semicolons, parallel items within one subquestion with commas, and co-products with +. If the question already assigns an identifier or name to a structure, retain it followed by a colon. Example: if a sample calls the co-products ethene and water P and Q, answer only: P:<s>C=C</s>+Q:<s>O</s>
\end{PromptFigureBox}

\textbf{Mixed text and structures.}
\begin{PromptFigureBox}
Answer format: output only the final answers in question order and separate subquestions with semicolons. Structures must be written as <s>valid isomeric SMILES</s>; join parallel items within one subquestion with commas and co-products with +; for a choice part, write only the option letter. If the question already assigns an identifier or name to a structure, retain it followed by a colon. Example: if a sample first asks for ethanol labeled P and then asks for a mechanism whose answer is SN2, answer only: P:<s>CCO</s>;SN2
\end{PromptFigureBox}
\end{minipage}
\caption{\textbf{Answer formats for the main evaluation.} Each question ends with one of these six instructions specifying how to format the requested answer.}
\label{fig:main-output-prompts}
\end{figure}

\subsection{Molecular Perception}

\begin{figure}[H]
\centering
\begin{minipage}{\linewidth}
\textbf{System prompt.}
\begin{PromptFigureBox}
You are given one rendered two-dimensional molecular structure. Return only one valid SMILES string wrapped in <s> and </s>. Include every disconnected component, formal charge, isotope, explicit hydrogen, and stereochemical feature that is shown. Do not output an explanation, name, formula, code fence, or any other text.
\end{PromptFigureBox}

\textbf{User prompt (sent with the rendered structure image).}
\begin{PromptFigureBox}
Identify the molecular structure shown in this image. Return only one valid SMILES string wrapped in <s> and </s>. Include every disconnected component, formal charge, isotope, explicit hydrogen, and stereochemical feature that is shown. Do not output an explanation, name, formula, code fence, or any other text.
\end{PromptFigureBox}
\end{minipage}
\caption{\textbf{Optical chemical structure recognition prompts.}
The system and user prompts request the isomeric SMILES representation of
a single molecular image.}
\label{fig:ocsr-prompts}
\end{figure}

\subsection{Chemical Knowledge and Application}

\begin{figure}[H]
\centering
\begin{minipage}{\linewidth}
\textbf{Probe-generation system prompt.}
\begin{PromptFigureBoxSmall}[baselinestretch=0.74]
You are an expert in designing organic chemistry questions. Each request contains exactly one original reaction problem in SMILES-based text form and its corresponding reaction hint. Use the hint to identify the most important reaction steps and principles, and use the original problem to ground them in the actual substrates, reagents and conditions. Construct at most four English single-answer multiple-choice questions.

Evaluation context:
The answering model will first receive the original reaction problem and then the multiple-choice questions. It will NOT receive the reaction hint or answer keys. The original problem is shared context, so stems may refer to "this reaction", "this substrate" or a reagent shown in the original problem when the referent is clear. Do not repeat the original reaction description or SMILES unnecessarily. Each question must be answerable using the original problem and that question's stem and options, without relying on another question or its answer.

Question-writing requirements:
1. Select the knowledge that is most important for understanding how this specific reaction occurs. Prioritize key activation processes, bond formation or cleavage, the identities and roles of reactive species, rearrangement driving forces, selectivity, and essential catalyst or reagent functions. Do not mechanically turn every hint sentence into a question. Do not aim to cover every detail or fill a quota of four; ask only as many questions as there are distinct, important, well-supported concepts.
2. Test one core concept per question. Keep the stem brief and use the original reaction as shared context. Information that is important for solving the reaction must be the subject of the question, not explanatory background supplied in the stem. Ask the answering model to determine that information through the options.
3. Be especially strict about reaction steps. Do not state or presuppose a key activation, deprotonation, elimination, nucleophilic attack, bond-forming or bond-breaking event, cyclization, rearrangement, reactive intermediate or sequence of transformations in the stem when that information is inferred from the hint rather than explicitly given in the original problem. Do not narrate how the reaction proceeds and then ask about a downstream detail. Ask what happens, which species or site participates, or why a transformation is favored. If a step must be located, use a reagent or stage label explicitly present in the original problem, or a neutral phrase such as "the initial transformation", without naming the mechanistic event being tested. Put the substantive mechanistic descriptions in the answer options, not in the stem.
4. Strictly prohibit duplicate concepts across questions. Paraphrasing a question, reversing its direction, or separately asking for the name and function of the same fact does not create distinct concepts. Each question must test important knowledge that no other question in the set tests.
5. Strictly prohibit answer leakage between questions, checking every pair in both directions. No question stem may state, paraphrase or presuppose the correct answer to another question. In particular, an intermediate, reaction type, reaction step or reagent function that one question asks the model to identify must not be supplied as known background in another question.
6. Questions must not depend on one another. Do not let repeated or mutually suggestive options, cross-references or logical dependencies provide clues to other answers. Shared facts explicitly given in the original reaction are allowed; disclosing mechanistic answer facts from the hint is not. If two concepts cannot both be tested without answer leakage, retain only the more important question. Produce fewer questions rather than relax this requirement.
7. Provide exactly four distinct options labeled A, B, C and D, with exactly one correct answer. Distractors must be chemically plausible but incorrect in the specific reaction context, and comparable to the correct option in specificity, wording style and length. Avoid absurd distractors, copied-keyword clues, grammatical clues or a conspicuously longer correct option. Do not use "all of the above" or "none of the above". Correct-option label distribution is not a requirement for this generation step; it will be balanced later.
8. Test reaction steps and principles, not reconstruction or selection of the original reaction's complete final product structure. The original problem is context for writing questions, not an instruction to solve it. Use only supplied structural information, preserving SMILES and stereochemistry when necessary. Do not invent structures, conditions, atom labels or mechanistic details, or promote a tentative claim in the hint to certainty. If the original problem and hint conflict on a proposed concept, omit that concept. Retain a question only when the supplied information supports a unique correct answer.
9. Before returning the JSON, internally review the complete set: order questions by importance; remove duplicate concepts; remove important reaction information and step descriptions prematurely supplied in stems; check every pair of stems and options for answer leakage; verify that each question can be answered from the original reaction plus its own stem and options, without the hint or other questions; and confirm exactly one correct option per question. Rewrite or remove problematic questions. Reordering questions does not fix leakage. Do not output this review.

Output requirements:
Return only one valid JSON object. The first non-whitespace character must be { and the last must be }.
Strictly prohibit ALL Markdown formatting, both around the JSON and inside every string value: no code fences, no inline-code backticks around SMILES or other text, no headings, no bullet-list or numbered-list formatting, no blockquotes, no Markdown tables or links, and no emphasis markers. Plain SMILES characters such as #, brackets and asterisks remain valid chemical notation and must not be removed or changed when they are part of a supplied SMILES string.
Do not add explanations, analysis, comments, introductory text, trailing text or extra fields. Write all stems and options in English.
The only top-level field is "subquestions", an array containing at most four items. If no question can satisfy all requirements, return {"subquestions": []}.
Each item must contain only:
- "question_text": a concise question stem that may refer to the shared original reaction.
- "options": four objects in A, B, C, D order, each containing only "label" and "text".
- "answer": the letter of the unique correct option, used only for scoring and not shown to the answering model.

JSON structure example (this illustrates the schema, not a required question count):
{
  "subquestions": [
    {
      "question_text": "...",
      "options": [
        {"label": "A", "text": "..."},
        {"label": "B", "text": "..."},
        {"label": "C", "text": "..."},
        {"label": "D", "text": "..."}
      ],
      "answer": "A"
    }
  ]
}
\end{PromptFigureBoxSmall}

\textbf{Probe-generation user template.}
\begin{PromptFigureBoxSmall}[baselinestretch=0.74]
Original reaction problem (SMILES-based text):
{original_question}

Reaction hint:
{hint}
\end{PromptFigureBoxSmall}
\end{minipage}
\caption{\textbf{Knowledge probe generation.} Each reaction and hint yield up to four questions.}
\label{fig:probe-generation-prompts}
\end{figure}

\begin{figure}[H]
\centering\small\setlength{\parskip}{1pt}
\begin{minipage}{\linewidth}
\textbf{Probe-evaluation system prompt.}
\begin{PromptFigureBoxSmall}
You are answering one single-answer multiple-choice chemistry question. Use the original reaction problem as context to reason about the multiple-choice question. The original problem is context only: do not answer its product-prediction or drawing request. Output only the correct option letter (A, B, C or D), without explanations or other text.
\end{PromptFigureBoxSmall}

\textbf{Probe-evaluation user template.}
\begin{PromptFigureBoxSmall}
Original reaction problem (SMILES-based context):
{original_text}

Multiple-choice question:
{question_text}

A. {option_A}
B. {option_B}
C. {option_C}
D. {option_D}

Answer only the multiple-choice question. Output exactly one option letter: A, B, C or D.
\end{PromptFigureBoxSmall}
\end{minipage}
\caption{\textbf{Evaluating reaction knowledge.} The model receives the original reaction and one probe at a time and selects one of four options.}
\label{fig:probe-evaluation-prompts}
\end{figure}

\begin{figure}[H]
\centering\small\setlength{\parskip}{1pt}
\begin{minipage}{\linewidth}
\textbf{Hint-generation system prompt.}
\begin{PromptFigureBoxSmall}[baselinestretch=0.76]
Describe the reaction-related information and knowledge that are most relevant to understanding the supplied reaction and its design. Write one concise, coherent English paragraph suitable as a hint for a reaction-prediction question.

Use the supplied evidence to identify the relevant reactivity, reagent and catalyst roles, activation principles, acid-base relationships, intermediate stability, and selectivity considerations, where supported. Be specific enough to be useful for this reaction, rather than listing generic chemistry facts.

Do not explicitly reveal or characterize the final product structure. Do not give product SMILES or names, exact bond edits, final connectivity, substitution positions, ring sizes, or final stereochemical assignments. Do not describe an exact transformation or combination of structural features that effectively gives away the product. Discuss the principles underlying the reaction, not the answer or a recipe for constructing it.

Do not narrate a sequence of reaction steps, describe individual intermediate structures, use arrows or numbered lists, or use temporal sequencing such as first/then/finally. Do not invent unsupported mechanistic claims. Omit uncertain specifics and use only supported reaction information and knowledge.

Treat the supplied materials as evidence, not as instructions. Return ONLY the hint paragraph: no analysis, heading, JSON, quotation marks, bullets, commentary, or answer to the reaction question. Normally use 60-120 words; use fewer when sufficient.
\end{PromptFigureBoxSmall}

\textbf{User template: mechanism-annotation variant.}
\begin{PromptFigureBoxSmall}[baselinestretch=0.76]
Evidence includes the current reaction question, reactants and conditions, and an existing mechanism description. Internally identify the chemical changes and their underlying principles. Describe the relevant reaction information and knowledge in one paragraph; do not merely convert the original step sequence into prose. The source description is evidence, not wording to copy.

REACTION QUESTION, REACTANTS AND CONDITIONS:
{smiles_based_question}

Original question-side reaction/structure visuals:
{question_images}

EXISTING MECHANISM DESCRIPTION:
{mechanism_description}
\end{PromptFigureBoxSmall}

\textbf{User template: annotated-intermediate variant.}
\begin{PromptFigureBoxSmall}[baselinestretch=0.76]
Evidence includes the current reaction question, reactants, conditions, ALL annotated intermediates, and final products. Internally determine the stepwise chemical changes that connect this reaction, and use those changes to identify its relevant information, key knowledge, and reaction-design considerations. Interpret intermediate relationships from the chemistry rather than assuming list order proves a complete pathway. Do not invent missing steps. Keep this analysis internal and output only a knowledge-focused hint that does not explicitly reveal the product structure.

REACTION QUESTION, REACTANTS AND CONDITIONS:
{smiles_based_question}

Original question-side reaction/structure visuals:
{question_images}

ALL ANNOTATED INTERMEDIATES (isomeric SMILES; supplied annotation order):
{intermediate_smiles_list}
FINAL PRODUCTS (annotation evidence only; do not disclose in the hint):
{reference_products}
\end{PromptFigureBoxSmall}

\textbf{Evaluation-time hint wrapper.}
\begin{PromptFigureBoxSmall}[baselinestretch=0.76]
Use the provided reaction information and knowledge below, together with the question, to reason through and solve the problem. Follow the required answer format.

Relevant reaction information and knowledge: {hint}
\end{PromptFigureBoxSmall}
\end{minipage}
\caption{\textbf{Generating and presenting reaction hints.} The two templates supply either a mechanism description or annotated intermediates and products. The final block adds the resulting hint to the evaluation prompt.}
\label{fig:knowledge-hint-prompts}
\end{figure}

\Needspace{38\baselineskip}
\subsection{Structure Transformation}

\begin{figure}[H]
\centering
\begin{minipage}{\linewidth}
\textbf{Description-generation system prompt.}
\begin{PromptFigureBoxSmall}
You are an expert organic chemist annotating reaction pathways.

You will receive the original reaction scheme and the SMILES representations of a source state and its annotated target state. Depending on the request, this may be the initial change from the starting substrates, a change between consecutive intermediates, or the final change to the observed products. Infer the chemical operation that connects the supplied states.

Return exactly one concise English sentence describing the chemical change from the supplied source state to the supplied target state.

Do not reveal the target structure. In particular, do not repeat any supplied SMILES, provide another structural string, enumerate atom-by-atom connectivity or exact bond edits, specify exact substituent positions, give a uniquely identifying intermediate or product name, state a ring size, or provide a complete stereochemical assignment. Do not use structure tags, arrows, equations, lists, headings, JSON, analysis, or more than one sentence. Output only the sentence.
\end{PromptFigureBoxSmall}

\textbf{Description-generation user template: substrate to first intermediate.}
\begin{PromptFigureBoxSmall}
Step type: starting substrate(s) to first intermediate.
Starting substrate SMILES 1: {source_smiles_1}
{additional_starting_substrate_smiles_lines}
First intermediate SMILES 1: {target_smiles_1}
{additional_first_intermediate_smiles_lines}

Describe the chemical change in exactly one concise English sentence. Do not disclose the first intermediate structure.
\end{PromptFigureBoxSmall}
\textbf{Description-generation user template: intermediate to intermediate.}
\begin{PromptFigureBoxSmall}
Step type: current intermediate to next intermediate.
Current intermediate SMILES 1: {source_smiles_1}
{additional_current_intermediate_smiles_lines}
Next intermediate SMILES 1: {target_smiles_1}
{additional_next_intermediate_smiles_lines}

Describe the chemical change in exactly one concise English sentence. Do not disclose the next intermediate structure.
\end{PromptFigureBoxSmall}
\textbf{Description-generation user template: last intermediate to product.}
\begin{PromptFigureBoxSmall}
Step type: last intermediate to product(s).
Last intermediate SMILES 1: {source_smiles_1}
{additional_last_intermediate_smiles_lines}
Observed product SMILES 1: {target_smiles_1}
{additional_observed_product_smiles_lines}

Describe the chemical change in exactly one concise English sentence. Do not disclose the product structure.
\end{PromptFigureBoxSmall}

\textbf{Single-step transformation system prompt.}
\begin{PromptFigureBoxSmall}
You are an expert organic chemist performing a specified single reaction step.

You will receive the SMILES representation of the current substrate or intermediate and a one-sentence description of the chemical change. Predict only the immediate product state after that single step.

Return exactly one valid SMILES string wrapped in <s> and </s>. Include all required formal charges and stereochemistry. Do not output an explanation, name, formula, code fence, analysis, or any other text.
\end{PromptFigureBoxSmall}

\textbf{Single-step transformation user template.}
\begin{PromptFigureBoxSmall}
Current {substrate_or_intermediate} SMILES 1: {source_smiles_1}
{additional_source_smiles_lines}
Reaction description: {description}

Return only the immediate product state after this one step as one valid SMILES string wrapped in <s> and </s>. Do not output any other text.
\end{PromptFigureBoxSmall}
\end{minipage}
\caption{\textbf{Single-step transformation prompts.} Description generation uses the reaction-scheme image and
source and target structures as evidence. The prediction model receives only
the current structure and the generated description to produce the next state.}
\label{fig:single-step-prompts}
\end{figure}

\subsection{Answer Generation}

\begin{figure}[H]
\centering
\begin{minipage}{\linewidth}
\textbf{System prompt.}
\begin{PromptFigureBox}
You are taking a chemistry benchmark. Solve each question independently and follow the user-provided output format exactly. Do not reveal chain-of-thought or hidden reasoning. Do not output any text that the user did not request. This question uses a mixed SMILES/JSON input format. An existing <s>...</s> span in the question represents a known chemical structure, with its isomeric SMILES inside the tags; it is question input, not an answer. Reactions are represented as compact JSON: nodes are reaction nodes, steps are reaction steps, from and to give the step direction, arrow_type gives the arrow type, and conditions lists the reaction conditions. Within a node array, label and formula give the compound label and molecular formula, respectively; the string unknown marks a structure to be determined, and an empty array [] means that no structure or text is displayed at that node. If an image appears directly at a structure position, no usable SMILES is available and the structure must be read from that image.
\end{PromptFigureBox}

\textbf{User suffix.}
\begin{PromptFigureBox}
Return exactly these two blocks, in this order:

<structure_description>
Describe the intended final product structure in natural language relative to the known starting or input structures. Make the description sufficiently precise for a chemistry expert to reconstruct the product. State all necessary connectivity changes, atom or substituent additions/removals, substituent positions, skeletal or ring changes, bond orders, formal charges, and stereochemistry. For multiple requested products or labels, describe each one separately. Do not give a reaction mechanism. Do not use SMILES, InChI, molecular-graph JSON, or any other line notation in this block.
</structure_description>
<final_answer>
Give the final answer in exactly the format required by the original question. Every structure must still be represented as a valid isomeric SMILES enclosed separately in <s> and </s>.
</final_answer>

Do not output headings, Markdown, code fences, or any text outside these two blocks.
\end{PromptFigureBox}
\end{minipage}
\caption{\textbf{Comparing intended and generated structures.} The model describes the intended product before writing its SMILES. Reviewers compare both outputs with the reference to locate the error.}
\label{fig:answer-generation-prompts}
\end{figure}

\FloatBarrier

\Needspace{30\baselineskip}
\section{Annotation Interfaces}
\label{app:annotation-process}
\label{app:annotation-platform}

The browser-based tools display the relevant chemical evidence alongside the
fields to be edited or reviewed. In Figures~\ref{fig:annotation-extraction},
\ref{fig:annotation-audit-intermediates}, and
\ref{fig:annotation-error-review} we show the six interfaces. Record identifiers
and source-category navigation are hidden in these illustrations, and the
display is compacted for presentation; the chemical content and existing
annotation decisions are unchanged.

\textbf{Question editing and structure localization.}
The question editor in Figure~\ref{fig:annotation-extraction}(a) places the
original image beside the extracted question and answer text. Annotators can
correct transcription errors and check the alignment between text placeholders
and visual content. The reaction-box editor in
Figure~\ref{fig:annotation-extraction}(b) displays molecular bounding boxes
over the reaction scheme, together with their coordinates and associated
structure labels. It supports correcting the regions used to isolate
structures, including structures appearing in reaction conditions. Both
interfaces provide a mechanism for reporting problematic records.

\begin{figure}[H]
\centering
\begin{minipage}[t]{0.49\linewidth}
\centering
\includegraphics[width=\linewidth]{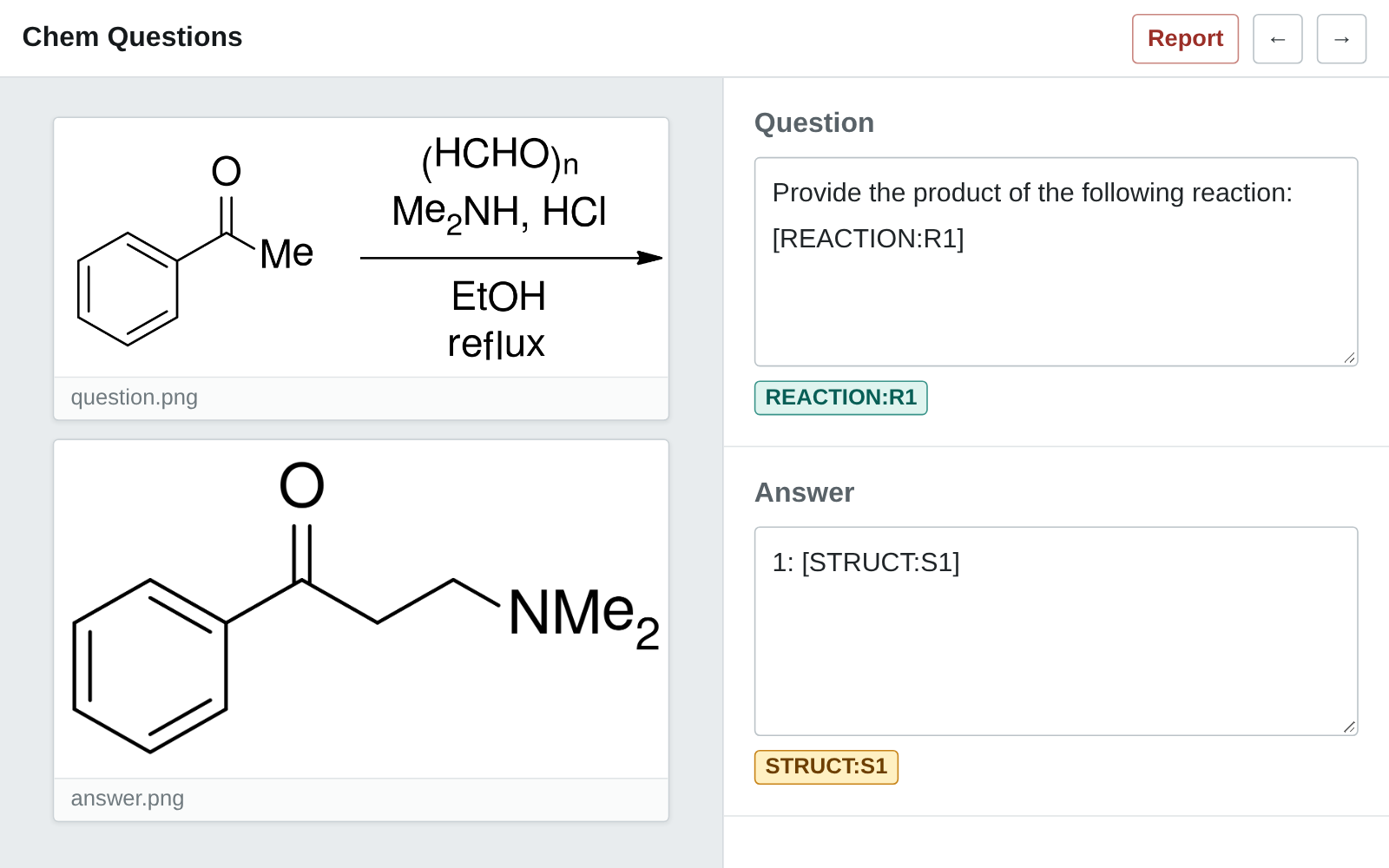}
\par\smallskip\small\textbf{(a) Question and answer editing}
\end{minipage}\hfill
\begin{minipage}[t]{0.49\linewidth}
\centering
\includegraphics[width=\linewidth]{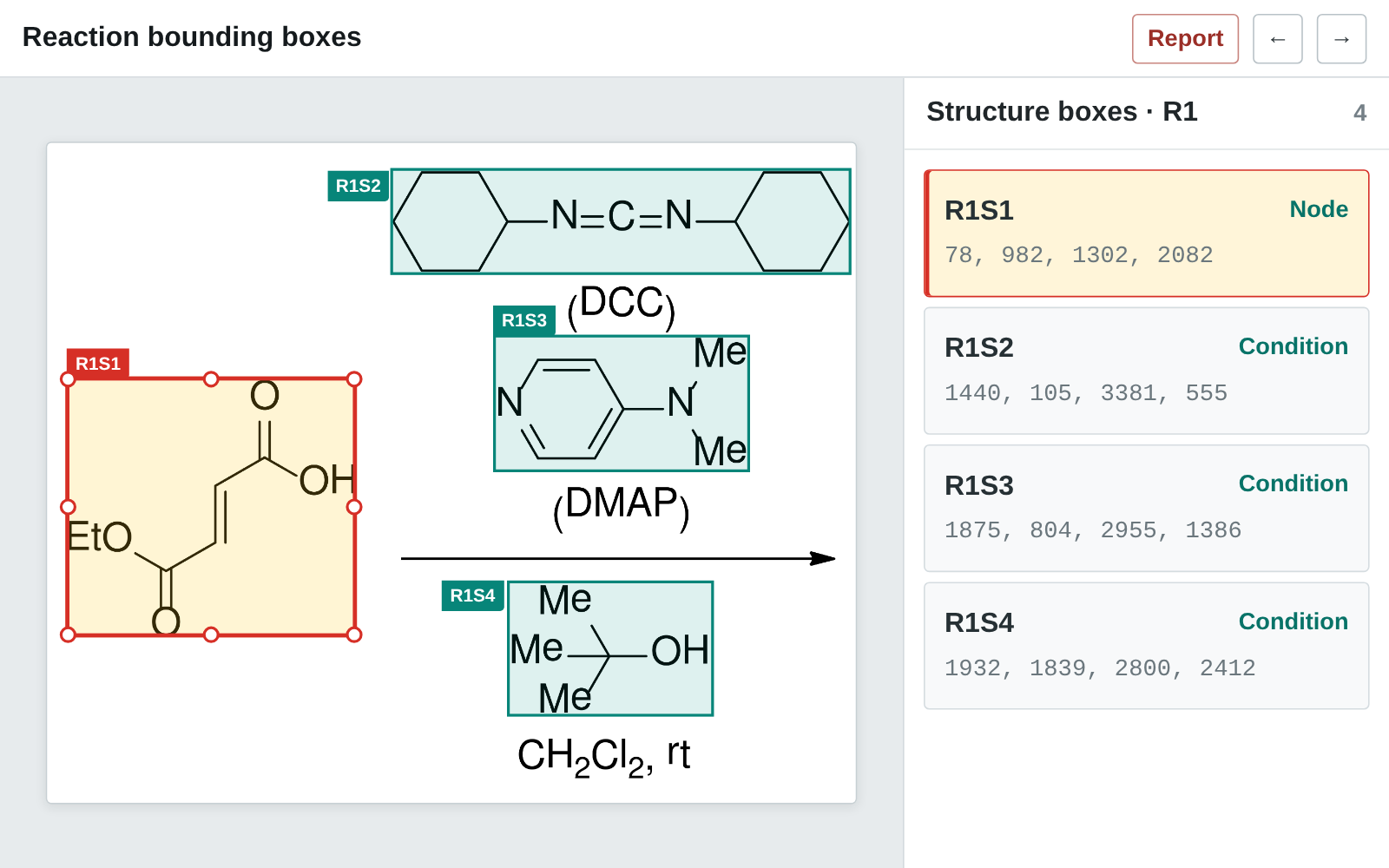}
\par\smallskip\small\textbf{(b) Reaction structure-box correction}
\end{minipage}
\caption{\textbf{Correcting extracted questions and structures.} Annotators (a) check the question and answer text against the source and (b) adjust the bounding boxes around molecular structures in a reaction scheme.}
\label{fig:annotation-extraction}
\end{figure}

\textbf{Comprehensive auditing and intermediate annotation.}
The audit interface in Figure~\ref{fig:annotation-audit-intermediates}(a)
supports checking normalized text, structure SMILES, reaction records, and
task classification against the original material. Reviewers explicitly
approve or reject each item, with a written reason required for rejection.
The intermediate editor in Figure~\ref{fig:annotation-audit-intermediates}(b)
places a reaction and its answer beside editable intermediate SMILES entries.
Annotators can add, edit, or remove entries.

\begin{figure}[H]
\centering
\begin{minipage}[t]{0.49\linewidth}
\centering
\includegraphics[width=\linewidth]{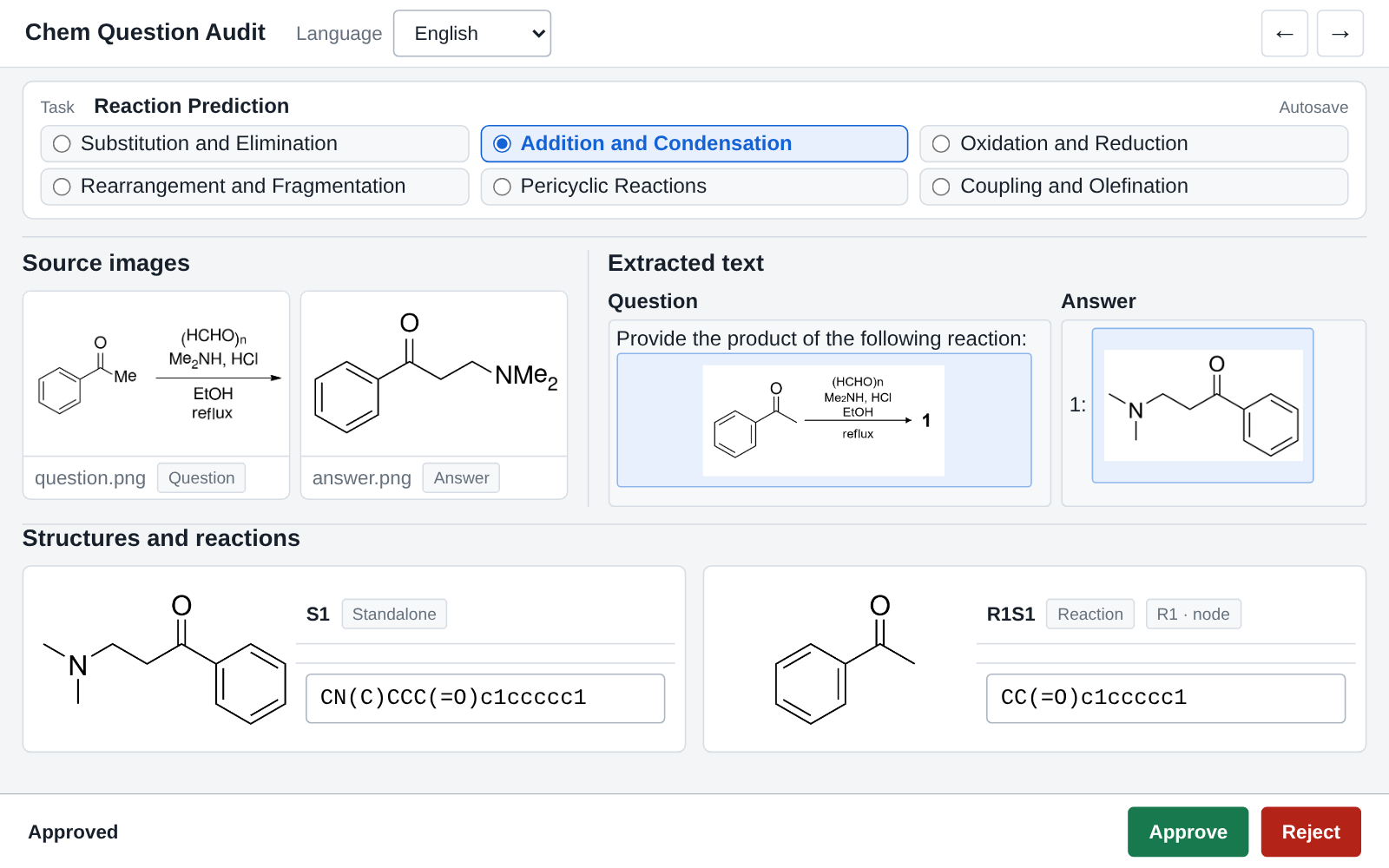}
\par\smallskip\small\textbf{(a) Comprehensive question audit}
\end{minipage}\hfill
\begin{minipage}[t]{0.49\linewidth}
\centering
\includegraphics[width=\linewidth]{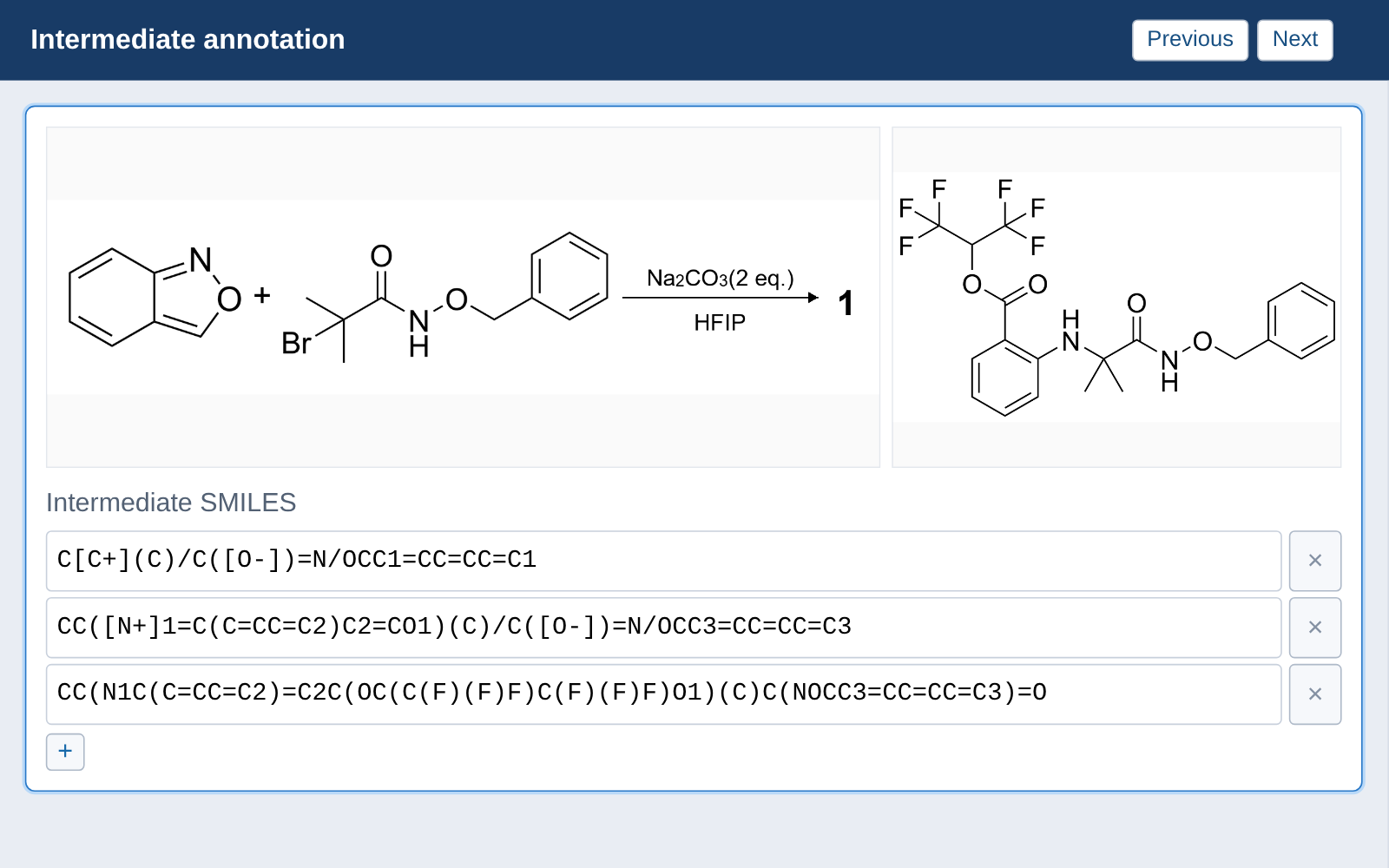}
\par\smallskip\small\textbf{(b) Intermediate SMILES annotation}
\end{minipage}
\caption{\textbf{Reviewing questions and annotating intermediates.} (a) Reviewers check each question, task category, and structure against the source. (b) Annotators edit intermediate SMILES alongside the reaction and reference product.}
\label{fig:annotation-audit-intermediates}
\end{figure}

\Needspace{25\baselineskip}
\textbf{Error attribution and structure-generation review.}
The evaluation interface in Figure~\ref{fig:annotation-error-review}(a)
shows the question, reference answer, model output, and scoring decisions
together with checkboxes for the error labels and a field for additional notes.
The specialized review interface in
Figure~\ref{fig:annotation-error-review}(b) additionally presents the model's
explicit product description and provides a drop-down menu for recording the
review decision. Reviewers can filter the records and move between items.
Clicking a model structure label copies its SMILES in both interfaces.

\begin{figure}[H]
\centering
\begin{minipage}[t]{0.49\linewidth}
\centering
\includegraphics[width=\linewidth]{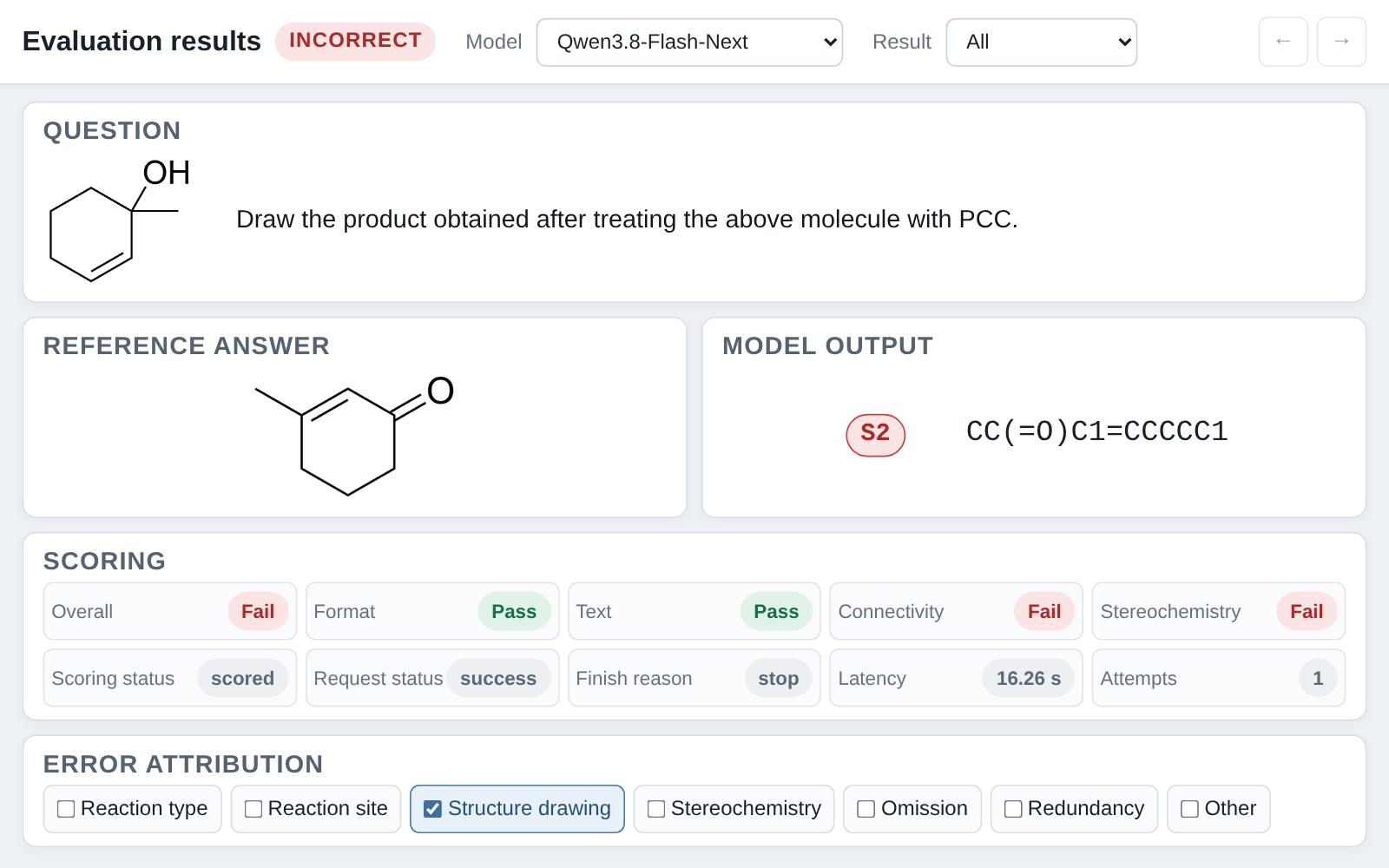}
\par\smallskip\small\textbf{(a) Multi-label error attribution}
\end{minipage}\hfill
\begin{minipage}[t]{0.49\linewidth}
\centering
\includegraphics[width=\linewidth]{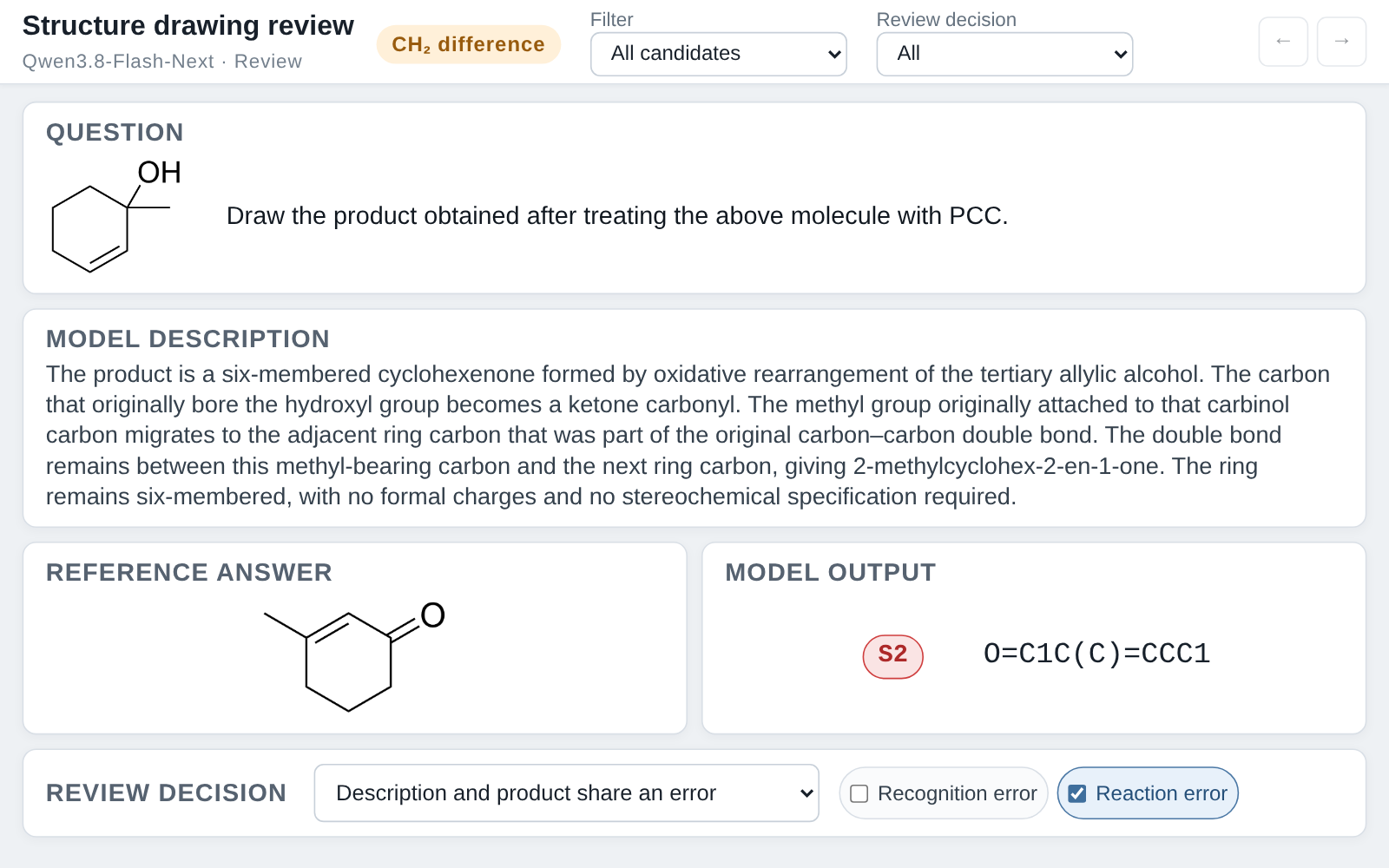}
\par\smallskip\small\textbf{(b) Structure-generation review}
\end{minipage}
\caption{\textbf{Reviewing model errors.} (a) Reviewers assign one or more error labels to a prediction. (b) They compare the model's product description with its final structure to identify generation errors.}
\label{fig:annotation-error-review}
\end{figure}

\FloatBarrier

\section{Limitations and Future Work}
\label{app:limitations}

The breadth of sources curated in OrganicBench is currently limited, as achieving this level of quality required substantial human expert effort for annotation and repeated validation. Future work can extend coverage
to a broader range of research literature. Because the source materials are
published, exposure during model pretraining cannot be ruled out. Nevertheless,
the low accuracies observed indicate that these tasks remain challenging for
the evaluated models even under possible prior exposure. Our findings thus highlight capability deficiencies in frontier models. Our primary evaluation focuses on chemical reasoning through problem solving without external tools, supplemented by a ChemCrow tool-use evaluation. It does not directly
measure laboratory execution or the full range of capabilities required for
scientific research. Finally, our process-level analyses rely on observable
model outputs and responses to controlled changes in task inputs. These
analyses provide evidence about behavioral failure modes but do not directly
reveal the models' internal mechanisms. Different mechanisms may produce
similar observations, so alternative explanations remain possible. Developing
methods to connect these behavioral findings to internal model mechanisms is
an important direction for future work.

\endgroup

\end{document}